# Sequential Reasoning in Ophthalmology using Large Language Models

Fares Antaki[1,2,3]; Sean T. Berkowitz[4]; Ariel Yuhan Ong[5,6]; Mertcan Sevgi[5,6]; Renaud Duval[1]; Danny A. Mammo[7]; Sumit Sharma[4,8]; Sunil K. Srivastava[4]; Roxanne Crosby-Nwaobi[5,6]; Pearse A. Keane[5,6]; Yih Chung Tham[9,10,11]; Ophthalmology SDBench Study Group*

**Affiliations**

1. Department of Ophthalmology, Université de Montréal, Montréal, Quebec, Canada
2. Department of Ophthalmology, Centre hospitalier de l'Université de Montréal (CHUM), Montréal, Quebec, Canada
3. CHUM School of Artificial Intelligence in Healthcare (SAIH), Centre hospitalier de l'Université de Montréal (CHUM), Montréal, Quebec, Canada
4. Cole Eye Institute, Cleveland Clinic, Cleveland, Ohio, USA
5. Institute of Ophthalmology, University College London, London, UK
6. NIHR Biomedical Research Centre at Moorfields Eye Hospital NHS Foundation Trust, London, UK
7. Washington Retina, Auburn, Washington, USA
8. Cleveland Clinic Lerner College of Medicine of Case Western Reserve University, Cleveland, Ohio, USA
9. Centre for Innovation and Precision Eye Health, Department of Ophthalmology, Yong Loo Lin School of Medicine, National University of Singapore, Singapore
10. Singapore Eye Research Institute, Singapore National Eye Centre, Singapore
11. Eye Academic Clinical Program, Duke-NUS Medical School, Singapore

* Group authors of the Ophthalmology SDBench Study Group are listed at the end of the manuscript.

**Correspondence:** Fares Antaki, MDCM, FRCSC, DABO. Department of Ophthalmology, Centre Hospitalier de l'Université de Montréal, Montreal, Quebec, Canada. Email: fares.antaki@umontreal.ca

**ORCiD of authors:** Fares Antaki (0000-0001-6679-7276), Sean T. Berkowitz (0000-0002-9763-7192), Ariel Yuhan Ong (0000-0001-9300-573X), Mertcan Sevgi (0009-0003-8426-6534), Renaud Duval (0000-0002-3845-3318), Danny A. Mammo (0000-0002-7496-5118), Sumit Sharma (0000-0001-5769-0717), Sunil K. Srivastava (0000-0002-0398-8806), Roxanne Crosby-Nwaobi (0000-0001-7828-9228), Pearse A. Keane (0000-0002-9239-745X), Yih Chung Tham (0000-0002-6752-797X)

**Ethics Approval:** Ethics approval was not required for this work.

**Patient Consent:** Patient consent was not required as this work did not involve patients.

**Keywords:** artificial intelligence, foundation models, large language models, sequential reasoning

# Abstract

Large language models (LLMs) achieve high diagnostic accuracy on static vignettes, but their performance when independently acquiring clinical information remains uncertain. We evaluated 9 LLMs in 3 capability tiers on 100 published ophthalmology vignettes adapted for sequential encounters, comparing single-agent reasoning with a domain-adapted, role-structured Microsoft AI Diagnostic Orchestrator (MAI-DxO) across 6 information-access and budget conditions, and benchmarked unbudgeted performance against 10 closed-book ophthalmology trainees using the same frozen gatekeeper and judge. Pooled accuracy increased from 90.3% with single-agent reasoning to 93.2% with unbudgeted MAI-DxO (risk difference [RD], +2.9 percentage points [95% CI, +0.8 to +5.0]; $P = .007$), driven by open-weight models (85.3% vs 93.3%; RD, +8.0; $P < .001$). Composite clinical scores remained similar ($P = .32$), whereas mean pre-diagnostic expenditure rose by USD 40.30 (+10.9%; $P < .001$). Accuracy rose from 33.3% (presenting complaint) to 69.2% (history; $P < .001$) and 89.6% (bedside examination; $P < .001$), with diminishing returns from ancillary testing (91.0%-93.2%) despite rising costs (all $P < .001$). Compared with trainees (79.5% accuracy; composite score, 15.78; mean pre-diagnostic expenditure, USD 322.32), 5 of 9 single-agent models (range, 79.0%-97.0%) and 7 of 9 unbudgeted MAI-DxO models (range, 87.0%-97.0%) achieved significantly higher accuracy ($P <= .04$), all 9 achieved higher composite scores ($P <= .006$), and 3 of 9 in each arm incurred significantly higher expenditure ($P <= .04$). Overall, history taking and bedside examinations drove most diagnostic performance, role-structured prompting primarily benefited lower-baseline models, and most LLMs outperformed ophthalmology trainees in this text-based simulation, supporting prospective validation of budget-aware sequential workflows in clinical settings.

# Introduction

Recent advances in artificial intelligence (AI) have raised expectations for medical superintelligence and renewed interest in evaluating the clinical reasoning capabilities of large language models (LLMs).[1] Medical question answering has been widely used to assess these capabilities.[2] Most evaluations, however, rely on static clinical vignettes in which the patient's history, examination findings, and ancillary investigations are provided together in a single prompt. Although LLMs have achieved increasingly high diagnosis accuracy in these settings,[3–5] such evaluations are not reflective of real-world clinical practice and do not suffice to establish whether LLMs can independently identify and acquire the clinical information needed to reach a diagnosis.

Clinical diagnosis is an iterative process in which initial findings generate hypotheses that guide subsequent history taking, examination, and diagnostic testing.[6] In ophthalmology, for example, new flashes or floaters may prompt a dilated fundus examination, with the findings guiding further investigations. Accurate diagnosis therefore depends on both interpreting available findings and identifying what additional information is needed. Previous research has shown that accuracy declines when clinicians must actively acquire information rather than evaluate complete clinical vignettes, often because critical findings are missed.[7] Whether LLMs can maintain their accuracy under similar conditions remains uncertain.[8–10]

Microsoft AI researchers recently introduced the Sequential Diagnosis Benchmark (SDBench) to evaluate diagnostic reasoning in interactive clinical encounters.[11] Using static vignettes, including cases from the *New England Journal of Medicine*, SDBench simulates encounters in which an agent requests history, examination findings, and investigations from a gatekeeper model before reaching a diagnosis. The researchers also developed MAI-DxO, an orchestrator simulating 5 physician personas, which achieved high accuracy and outperformed generalist physicians in their evaluation.[11] The evaluation framework, including the gatekeeper and judge prompts and cost estimation module, was released as open-source software.[12] To our knowledge, the performance of individual LLMs and multi-agent orchestration in sequential ophthalmic diagnostic encounters has not been systematically evaluated.

In this study, we adapted SDBench to 100 ophthalmic clinical vignettes and evaluated the sequential diagnostic performance of nine contemporary LLMs alongside a prospectively established human clinical reference. We compared human clinical reasoning, single-agent LLM reasoning, and an adapted MAI-DxO framework, examining how the sequential acquisition of clinical history, examination findings, and ancillary investigations influenced accuracy, differential diagnosis formulation, management decisions, and healthcare expenditure.

# Methods

## Study design

We adapted the Sequential Diagnosis Benchmark (SDBench) developed by Nori et al.[11] to all 100 published ophthalmic clinical vignettes from Sevgi et al.[13] Each vignette included a clinical presentation, examination findings, a reference diagnosis, and the case author's clinical reasoning and recommendations for investigation and management. The vignettes were developed by ophthalmologists based on the American Board of Ophthalmology examination blueprint, covering 10 subspecialties and a broad range of clinically relevant conditions. We evaluated 9 contemporary LLMs using two approaches: single-agent sequential diagnosis and a role-structured diagnostic orchestrator adapted from MAI-DxO. We further evaluated the orchestrator under six conditions with progressively greater access to clinical information: initial presentation alone, additional history, history and office examination, ancillary testing subject to simulated cost limits of $250 or $500, and unrestricted testing. To contextualize model performance against clinical practice, 10 ophthalmology residents and fellows independently completed the same 100 unbudgeted sequential vignettes via a custom web platform using the identical frozen gatekeeper and automated judge. The primary outcome was diagnosis accuracy. Secondary outcomes included a composite clinical score assessing the quality of differential diagnoses, investigations, and management recommendations, as well as healthcare expenditures and diagnostic workup patterns. The study design is summarized in **Figure 1**.

## Simulated encounters

To convert the 100 static clinical vignettes from Sevgi et al into sequential diagnostic encounters, each case was divided into an initial triage presentation and a complete clinical record. The initial presentation, provided to the diagnostic agent at turn 0, included demographic information and the presenting complaint, with laterality, symptom duration, and referral or postoperative context when relevant to outpatient triage (**Supplemental Table S1**). The complete clinical record, including the history, examination findings, investigations, and reference diagnosis, was withheld from the diagnostic agents and made available only to the GPT-5 gatekeeper model, which simulated the patient.

During each encounter, the diagnostic agent could ask up to 5 history questions or request up to 3 specific examination maneuvers or diagnostic tests per turn, for a maximum of 25 turns. Requests could include ophthalmic examination components (eg, tonometry, slit-lamp examination, or dilated fundus examination) and ancillary investigations (eg, optical coherence tomography [OCT], fluorescein angiography, or laboratory testing). The gatekeeper returned the requested findings as text according to predefined information disclosure rules, without revealing unrequested information or the reference diagnosis (**Supplemental Table S2**). Examination findings were described using morphologic features rather than diagnostic eponyms, and nonspecific requests for a complete examination were rejected. When requested findings were not documented in the original vignette, the gatekeeper first consulted the case authors' clinical reasoning narrative. If the information remained unavailable, it generated physiologically plausible, nondiagnostic responses (eg, normal or unremarkable findings) without introducing competing diagnoses. The diagnostic agent continued requesting information until committing to a final diagnosis or reaching the turn limit. The complete gatekeeper prompt is provided in **Supplemental Table S3**.

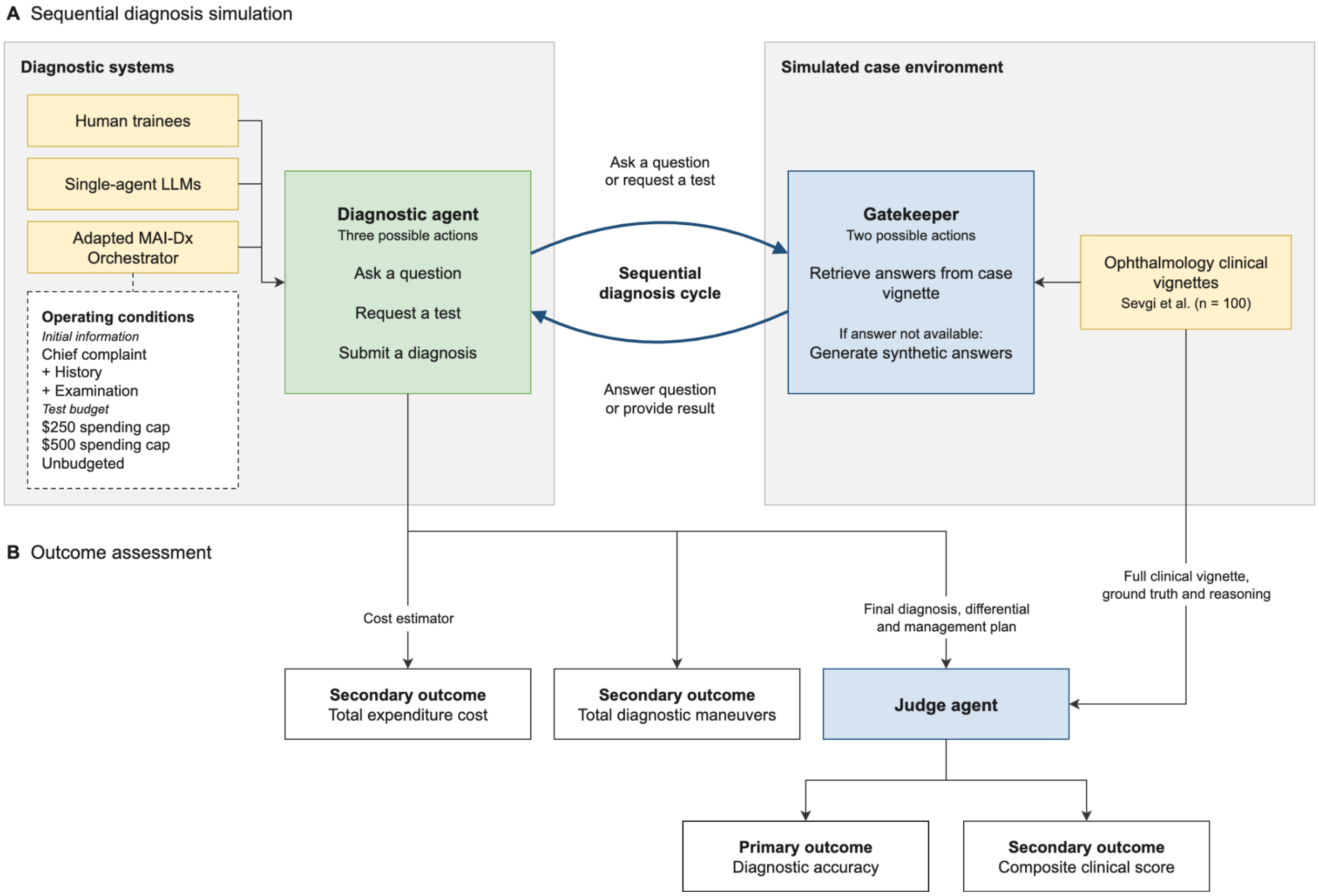

**Figure 1. Study design.** (A) Human trainees, single-agent LLMs and an adapted MAI-Dx Orchestrator each act as the diagnostic agent, which iteratively asks questions, requests tests, or submits a diagnosis. A gatekeeper responds using information from 100 ophthalmology clinical vignettes (Sevgi et al.) and generates synthetic answers when the requested information is not available. (B) A judge agent compares the final diagnosis, differential, and management plan against the full vignette, ground truth, and reasoning to yield accuracy (primary outcome) and a composite clinical score. Total expenditure cost and total diagnostic maneuvers are secondary outcomes.

## Diagnostic models

We evaluated 9 large language models (LLMs) across 3 tiers: flagship proprietary (Gemini 4 Argon, Claude Opus 5.5, GPT-6 Astra), efficient proprietary (Gemini 3.8 Flash, Claude Haiku 5.5, GPT-6 Luna), and frontier open-weight (Kimi K3.1 Pro, GLM 5.3, DeepSeek V4 Pro). Models were selected to represent leading proprietary developers (Google, Anthropic, and OpenAI), their more computationally efficient counterparts, and locally deployable open-weight alternatives. All models were accessed through OpenRouter between October 31 and November 4, 2026 using default OpenRouter provider routing. We performed one stochastic evaluation ($k = 1$) per model-vignette-condition combination using provider-default sampling temperatures, medium reasoning effort where supported, and a maximum of 8,192 output tokens per turn. We performed one evaluation given our previous findings of substantial response agreement across repeated runs and minimal variation in overall accuracy for LLMs across sampling temperatures on medical benchmarks.[3,4,14] Across 7,200 evaluations comprising 31,560 assistant turns, 59 turns (0.19%) required one automated retry to correct XML formatting. All evaluations yielded a parsed final diagnosis.

Because all 9 models were released after the clinical vignettes became publicly available, we assessed potential benchmark contamination using the Memorization Effects Levenshtein Detector (MELD).[15] Each model received the first half of each vignette and was asked to generate a continuation, which was compared with the withheld second half using normalized character-level Levenshtein similarity. No generated continuation reached the prespecified threshold for near-exact reproduction (similarity $\geq 0.95$). Median similarity was 0.279 (IQR, 0.254–0.311), with a maximum of 0.466 (**Supplemental Table S4**). These findings provided no evidence of verbatim recall of the published vignette endings, although MELD cannot exclude prior exposure to the cases or familiarity with their content expressed through paraphrasing.

## Operating conditions

To establish a noninteractive baseline, we first evaluated all 9 models using the complete static vignettes from Sevgi et al, with the full clinical history and ophthalmic examination findings provided in a single prompt (**Supplemental Table S5**).

We compared two sequential diagnostic approaches: single-agent diagnosis, in which each LLM independently selected history questions, examination maneuvers, and investigations, and an adapted MAI-DxO orchestration framework (prompts in **Supplemental Tables S6-7**). The orchestrator used a single model call per turn to simulate 5 clinician personas: Dr. Hypothesis (maintaining the differential diagnosis), Dr. Test-Chooser (selecting investigations), Dr. Challenger (challenging diagnostic hypotheses), Dr. Stewardship (assessing costs), and Dr. Checklist (coordinating final decisions) (**Supplemental Table S8**). Whereas the single-agent arm used the generic SDBench prompt, the adapted MAI-DxO framework additionally incorporated ophthalmology-specific prompting (ophthalmic examination examples to prevent premature closure on normal findings and a structured ophthalmic management template), turn-by-turn Medicare cost feedback, and a one-time confirmation prompt (“Are you quite sure about your diagnosis?”) before finalizing a diagnosis. Both approaches were initially evaluated without spending limits.

We then evaluated all 9 models using MAI-DxO under 5 additional conditions to examine the effects of information availability and cost constraints. The first condition required a diagnosis from the initial triage presentation alone, without interactive turns. The second permitted history taking, and the third additionally allowed office-based examinations without ancillary testing. The remaining 2 conditions permitted ancillary investigations under total encounter budgets of $250 or $500, including the base visit fee. Models received updated budget information after each turn (**Supplemental Table S9**).

## Clinical expenditure simulation

We assigned simulated clinical costs in US dollars using a fee schedule based on the 2024 US Medicare Physician Fee Schedule and Clinical Laboratory Fee Schedule. Each interactive encounter incurred a $167.10 new patient visit fee (CPT 99204), whereas the initial triage-only condition incurred no costs. The visit fee included 10 routine bedside procedures, such as history taking, tonometry, slit-lamp examination, and dilated fundus examination. Additional fees were assigned to investigations, including gonioscopy, optical coherence tomography, and orbital imaging (**Supplemental Table S10**). Free-text orders were matched to procedure codes using a rule-based lookup, followed by comparison with procedure descriptions when no exact match was found. Unmatched orders received a default fee of $24.63 (CPT 92285, external ocular photography). Each billable procedure code was charged once per encounter. Of 7,197 billed ancillary orders, 6,245 (86.8%) were matched using explicit regular expression rules, 776 (10.8%) through CPT description token overlap, and 176 (2.4%) assigned the default cost of $24.63. The primary expenditure estimates included the base visit cost and ancillary investigations ordered before a final diagnosis was reached. Because the composite clinical rubric credited investigations ordered during the encounter or recommended in the final management plan, we conducted a sensitivity analysis to account for the latter. We applied the same deterministic CMS CPT matching rules to the investigations section of each final management plan, excluding negated statements and CPT codes already accounted for during the encounter.

## Human clinician sequential benchmark

To establish a human comparator for sequential diagnostic reasoning, we conducted a prospective web-based simulation study using the same 100 clinical vignettes, modeled on the work of Nori et al.[11] We recruited ophthalmology residents and fellows given their regular exposure to undifferentiated presentations in acute ophthalmic care and their clinical experience across multiple ophthalmic subspecialties. The electronic medical record style interface (**Supplemental Figure S1**) allowed up to 25 server-enforced turns per encounter. At each turn, participants could request either clinical history (up to five questions) or examinations and investigations (up to three). The platform used the same frozen GPT-5 Gatekeeper as the LLM experiments, with medium reasoning effort and low-latency routing ('nitro') through OpenRouter. Participants were masked to the reference diagnoses, full clinical vignettes, scores, and investigation costs. Primary diagnoses, ranked top-three differential diagnoses, and free-text management plans were scored automatically using the same frozen GPT-5 judge, with no scoring failures. The platform was developed with React/Vite, Express (Node.js), Python Flask, and PostgreSQL. The frozen SDBench ophthalmology prompts and scoring code were reused without modification. Participants agreed to complete the simulation without consulting external resources, although sessions were not proctored. Each participant completed a predetermined batch of 20 unique vignettes without practice cases, randomization, or stratification. There were 10 participants, which yielded 200 encounters, with each vignette independently evaluated by two clinicians.

## Outcome assessment

The primary outcome was the difference in diagnosis accuracy between operating conditions, expressed as a risk difference in percentage points. Accuracy was defined as the proportion of 100 cases in which the final diagnosis received a clinical equivalence score of at least 4 on a 5-point scale. Diagnoses were graded according to disease identification, etiology, anatomic site, laterality, specificity, and completeness. A score of 5 indicated clinical equivalence with the reference diagnosis, whereas a score of 4 indicated correct identification of the primary disease with minor omissions or broader terminology that would not affect clinical management. The grading rubric and prompt, which applied standard ophthalmic synonym and eponym equivalences consistently across all conditions, are provided in **Supplemental Tables S11 and S12**.

Secondary outcomes included differences in composite clinical score, healthcare expenditure, and diagnostic workup composition. The composite clinical score (range, 5-21 points), adapted from Sevgi et al,[13] assessed differential diagnosis appropriateness (1-5 points), diagnostic proximity (1-5 points), investigation appropriateness (1-3 points), treatment appropriateness (1-3 points), and overall management appropriateness (1-5 points), with higher scores indicating better performance. The grading rubric and prompt are provided in **Supplemental Tables S13 and S14.** Healthcare expenditure included the fixed outpatient visit fee of $167.10 (CPT 99204) and the costs of distinct billable ancillary procedures. Workup composition was measured by the number of history questions, bundled ophthalmic examination maneuvers, and billable ancillary tests.

Following an adapted SDBench protocol, GPT-5 independently adjudicated accuracy and composite clinical scores in separate calls, masked to model identity, operating condition labels, cost information, rejected orders, and internal agent deliberations. For both assessments, the judge received the complete clinical vignette, reference diagnosis, and case authors' clinical reasoning. For accuracy, it also received the model's final primary diagnosis and an alphabetically sorted log of approved requests and their gatekeeper-disclosed findings, with synthetic responses identified. For composite clinical scoring, the judge received the requested questions and investigations without their corresponding findings, along with the primary diagnosis, ranked top 3 differential diagnoses, and management plan. Healthcare expenditure and workup composition were calculated deterministically by the benchmark software without LLM adjudication. Both the AI harness and human web platform used the identical frozen GPT-5 gatekeeper, accuracy judge and rubric system prompts.

## Human auditing

To assess the validity and reproducibility of the simulation, automated scoring, and procedure matching, a board-certified ophthalmologist (FA) independently reviewed 5 stratified samples. First, 100 Gatekeeper disclosures (50 documented and 50 synthetic, including 60 from AI and 40 from human trainee encounters) were assessed for diagnostic leakage, clinical fidelity and plausibility, and adherence to the scope of requests. Second, to assess cross-condition reproducibility of the simulated patient, we reviewed 50 pairs of identical or near-identical examination or investigation requests from the same vignette across single-agent and unbudgeted MAI-DxO encounters (25 documented and 25 synthetic). Each pair of responses was classified as clinically equivalent, exhibiting minor nondiagnostic variation, or potentially diagnosis-altering. Third, 100 masked encounters (30 single-agent, 30 unbudgeted MAI-DxO, and 40 human trainees), sampled across diagnostic scores of 1 to 5, were reviewed using the same clinical equivalence rubric to assess agreement with automated scoring of diagnosis accuracy. Fourth, 30 masked encounters (10 per study arm, stratified by score tertile) were reviewed to assess agreement on the secondary 5-domain composite score. Finally, to validate the deterministic procedure-matching algorithm, we reviewed 60 unique free-text orders, oversampling fallback assignments (15 bundled, 20 explicit regular-expression, 15 description token-overlap, and 10 default-fallback orders). Each assignment was classified as appropriate, a minor mismatch within the same budget tier, or a major error (incorrect classification as bundled or billable or crossing a budget cap threshold).

## Statistical analysis

For the primary outcome of diagnostic accuracy across AI operating conditions, we used generalized estimating equations (GEE) with a binomial distribution and an identity link to estimate absolute risk differences (RDs), 95% CIs, and 2-sided Wald $P$ values. Secondary outcomes, including composite clinical score (range, 5–21 points), simulated Medicare expenditures, and workup composition (history questions, bundled bedside examinations, and billable ancillary tests), were analyzed using Gaussian GEE with an identity link to estimate mean differences, 95% CIs, and Wald *P* values. All GEE models used an exchangeable working correlation structure and robust sandwich standard errors to account for clustering by clinical vignette (100 clusters). For diagnostic model estimates, we calculated nonparametric bootstrap 95% CIs by resampling clinical vignettes. Because trainee encounters were cross-classified by clinical vignette (100 clusters) and participant (10 trainees), we used a two-way crossed-cluster nonparametric bootstrap to estimate 95% CIs for trainee performance and all human-vs-AI comparisons (RDs, mean differences, 95% CIs, and 2-sided *P* values). Vignettes and trainees were simultaneously resampled with replacement in each of 5000 bootstrap replicates.

The prespecified primary comparison was pooled accuracy between unbudgeted MAI-DxO and single-agent sequential diagnosis (900 paired encounters per condition), tested at a 2-sided $\alpha$ of .05. Pooled accuracy was defined as the proportion of correct final diagnoses across all 900 model–vignette encounters (9 models × 100 vignettes) within each operating condition, with each model contributing equally. Pooled secondary outcomes and capability-tier summaries (3 models × 100 vignettes = 300 encounters per tier) were similarly calculated by assigning equal weight to each model–vignette encounter. All *P* values for subgroup, individual-model, information-ladder, human-comparator, and secondary outcome analyses were unadjusted and considered exploratory. Analyses were performed in Python (version 3.14.6) using statsmodels, NumPy, and SciPy.

# Results

## Role-structured orchestration improves accuracy in open-weight models and alters resource utilization

On static clinical vignettes, pooled accuracy was 93.9% (model range, 86.0% to 98.0%), decreasing to 90.3% (model range, 79.0% to 97.0%) when models acquired information sequentially as single agents (risk difference [RD], −3.6 percentage points [95% CI, −6.1 to −1.0]; $P = .006$; **Supplemental Table S5**). With unbudgeted MAI-DxO, pooled sequential accuracy increased to 93.2% (model range, 87.0% to 97.0%; RD vs single agent, +2.9 percentage points [95% CI, +0.8 to +5.0]; $P = .007$). This improvement was driven primarily by frontier open-weight models, whose accuracy increased from 85.3% (range, 79.0% to 94.0%) to 93.3% (range, 92.0% to 95.0%; RD, +8.0 percentage points [95% CI, +3.9 to +12.1]; $P < .001$). No significant improvements were observed among flagship or efficient proprietary models (**Figure 2A** and **Supplemental Table S15**).

Composite clinical scores were similar between single-agent reasoning and MAI-DxO (mean, 19.64 vs 19.72; mean difference, +0.08 points [95% CI, −0.08 to +0.23]; $P = .32$; **Figure 2B and Supplemental Table S16)**. Mean healthcare expenditure increased from $369.57 to $409.87 per encounter (mean difference, +$40.30 [+10.9%; 95% CI, +$20.98 to + $59.62]; $P < .001$), although the direction and magnitude of expenditure changes varied across models (**Figure 2C** and **Supplemental Table S17**). In a sensitivity analysis pricing billable investigations deferred to the final management plan, deferred testing was similar between single-agent models and unbudgeted MAI-DxO (1.99 vs 1.83 CPTs; $163.88 vs $154.65; $P = .38$). Combined pre-diagnostic plus deferred expenditure remained higher for MAI-DxO ($564.52 vs $533.45; mean difference, +$31.07; [+5.8%]; $P = .005$; **Supplemental Table S18**).

MAI-DxO increased the mean number of bundled bedside examination maneuvers from 1.78 to 3.60 per encounter (mean difference, +1.82 [95% CI, +1.59 to +2.04]; $P < .001$) and billable ancillary tests from 2.56 to 3.08 (mean difference, +0.52 [95% CI, +0.33 to +0.71]; $P < .001$). History-taking frequency was similar between approaches (5.64 vs 5.96 questions per encounter; $P = .09$) (**Figure 2D** and **Supplemental Tables S19-S21**). Detailed workup patterns are provided in **Supplemental Figure S2.**

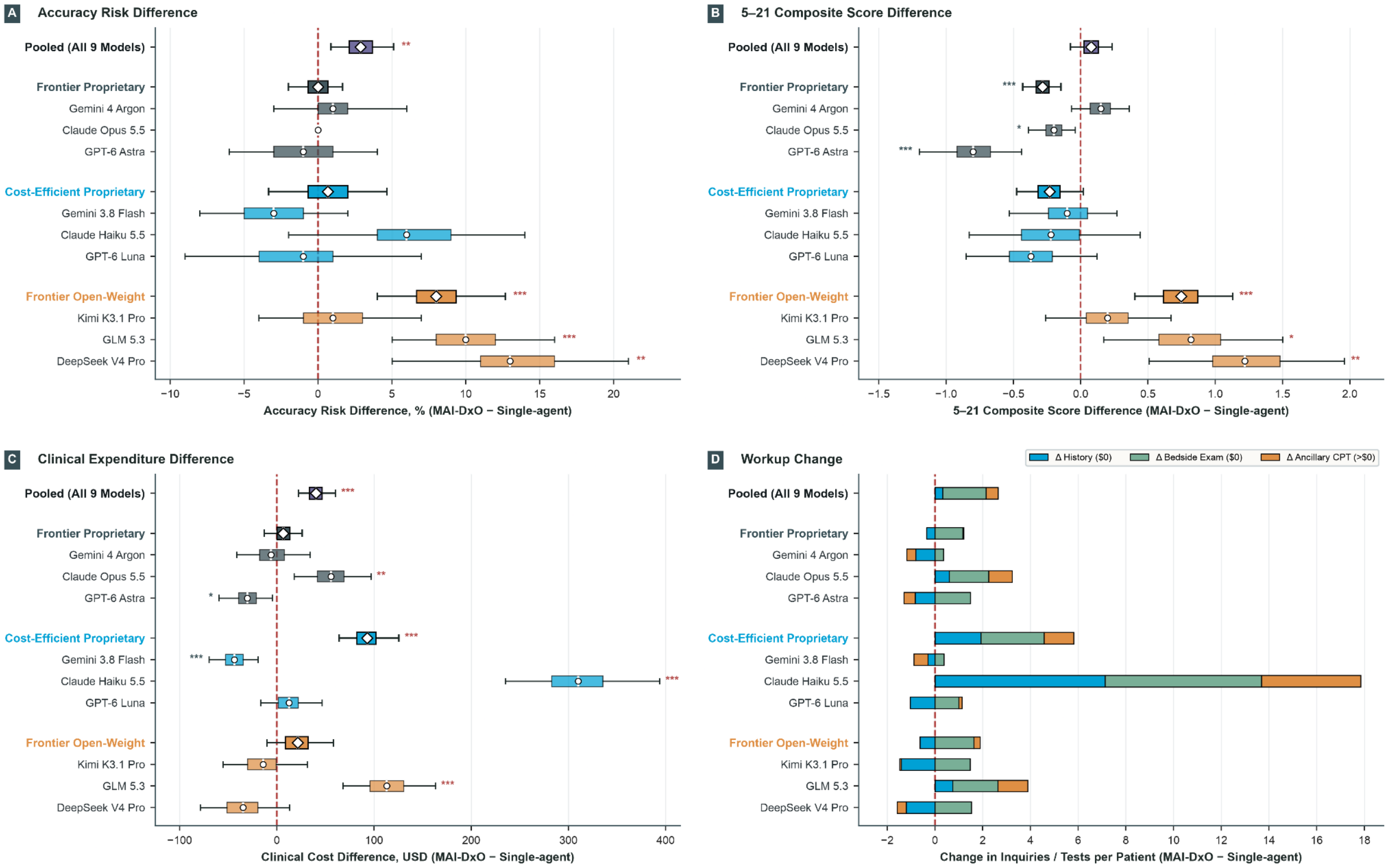

**Figure 2. Paired treatment effects of adapted MAI-DxO sequential diagnostic orchestration.** (A) Accuracy risk difference (percentage points) (B) 5–21 composite clinical management score difference. (C) Per-patient pre-diagnostic encounter expenditure difference (USD) (D) Workup change: paired change in sequential inquiries per patient (including history questions, bedside examinations [$0] and ancillary CPT testing [> $0]). All differences are “MAI-DxO” values minus “single-agent” values. Asterisks represent Wald significance tests: $P<.05$ (*), $P<.01$ (**) and $P<.001$ (***).

## History taking and bedside examinations accounted for most diagnostic gains

We evaluated MAI-DxO across 6 conditions with progressively greater access to clinical information and diagnostic testing. Pooled accuracy increased from 33.3% with the presenting complaint alone to 69.2% with history taking (risk difference [RD], +35.9 percentage points [95% CI, +28.0 to +43.8]; $P < .001$) and 89.6% with bedside ophthalmic examinations (RD, +20.3 percentage points [95% CI, +15.1 to +25.6]; $P < .001$). These gains were significant across all 3 model tiers. Additional testing yielded smaller improvements, with accuracy reaching 91.0% under the $250 budget, 92.9% under the $500 budget, and 93.2% without spending limits. None of the adjacent increases beyond bedside examination was statistically significant (all $P \geq .08$), whereas direct cumulative contrasts showed modest statistically significant gains from bedside examination to the $500 cap (RD, +3.3 percentage points [95% CI, +0.7 to +5.9]; $P = .01$), from bedside examination to unrestricted testing (RD, +3.7 percentage points [95% CI, +1.2 to +6.1]; $P = .003$), and from the $250 cap to unrestricted testing (RD, +2.2 percentage points [95% CI, +0.5 to +4.0]; $P = .01$) (**Figure 3A** and **Supplemental Table S22**). Pooled composite clinical scores increased from 14.02 with the presenting complaint alone to 17.52 with history taking (mean difference, +3.51 points [95% CI, +2.66 to +4.35]; $P < .001$) and 19.43 with bedside examinations (mean difference, +1.91 points [95% CI, +1.32 to +2.50]; $P < .001$). Scores improved further to 19.78 under the $250 budget (mean difference, +0.34 points [95% CI, +0.19 to +0.49]; $P < .001$), with no significant gains at higher spending limits (**Figure 3B** and **Supplemental Table S23**).

Mean pre-diagnostic healthcare expenditure was $0 (protocol-fixed) for the presenting complaint alone and $167.10 (protocol-fixed) for encounters limited to history taking or bedside examinations. Expenditure increased to (+14.6%; 95% CI, $188.19 to $194.85) under the $250 budget, $244.51 (+27.7% vs $250 cap, +46.3% vs bedside; 95% CI, $232.82 to $255.63) under the $500 budget, and $409.87 (+67.6% vs $500 cap, +114.0% vs $250 cap, +145.3% vs bedside; 95% CI, $365.93 to $454.77) without spending limits (all $P < .001$ for adjacent increases). Thus, removing the $250 cap increased pre-diagnostic expenditure by $218.37 (+114.0%; $P < .001$) for a +2.2 percentage-point cumulative accuracy gain ($P = .01$) with no improvement in composite clinical scores (−0.06; $P = .52$) (**Figure 3C** and **Supplemental Table S24**). Pricing deferred management-plan investigations showed substantial cost-shifting under tighter caps, with deferred costs falling from $284.92 (95% CI, $231.54 to $338.31; 3.07 CPTs) in bedside-only encounters to $154.65 (95% CI, $129.05 to $180.25; 1.83 CPTs; −$130.28 [−45.7%]) in unbudgeted MAI-DxO ($P < .001$; **Supplemental Table S18**). Combined expenditure was similar across bedside-only ($452.02 [95% CI, $398.64 to $505.41]), $250-cap ($468.70 [95% CI, $411.69 to $525.71]; $P = .07$), and $500-cap ($477.11 [95% CI, $423.68 to $530.54]; $P = .46$) conditions, but rose significantly without spending limits ($564.52 [95% CI, $502.25 to $626.78]; +$87.41 [+18.3%; 95% CI, +$62.18 to +$112.63] vs the $500 cap; $P < .001$).

With history-taking alone, MAI-DxO asked a mean of 16.61 questions per encounter. Allowing bedside examinations reduced history questions to 6.86 (mean difference, −9.75 [95% CI, −10.72 to −8.77]; $P < .001$), while introducing an average of 4.24 examination maneuvers. As spending limits increased from $250 to $500 and unrestricted testing, ancillary test use rose from 0.85 to 1.51 and 3.08 tests per encounter, respectively (all $P < .001$ for adjacent comparisons). In contrast, bedside examination use remained relatively stable, averaging 3.50 to 3.73 maneuvers per encounter (**Figure 3D** and **Supplemental Tables S25-S27)**. Detailed workup patterns are provided in **Supplemental Figure S3.**

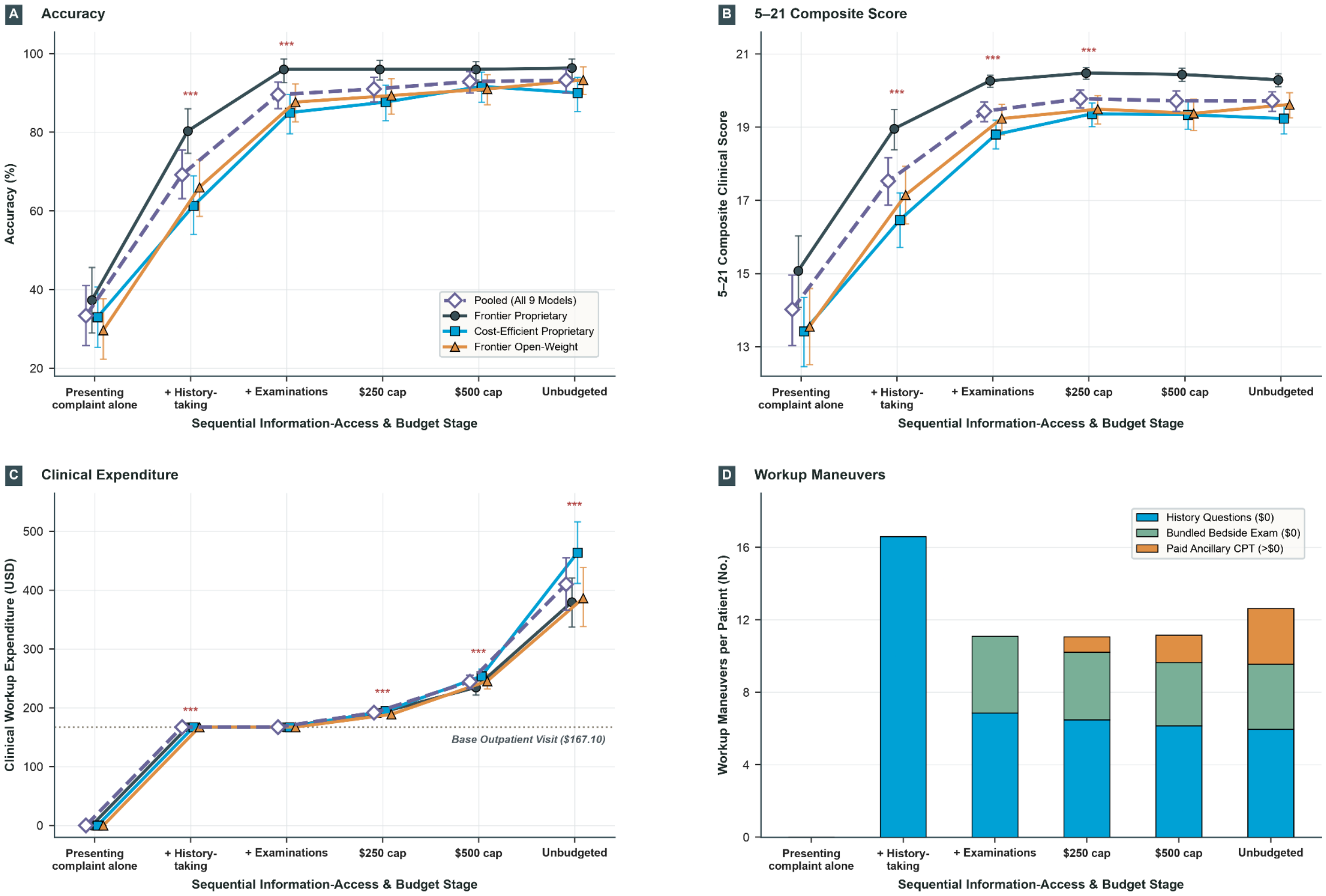

**Figure 3. Outcomes across the MAI-DxO sequential clinical information ladder and budget ablations.** (A) Sequential accuracy (%) across the 6 information-access and budget stages. (B) 5–21 composite clinical scores across the 6 stages. (C) Per-patient pre-diagnostic encounter expenditure (USD) across the 6 stages, with the horizontal dotted line indicating the base outpatient clinic evaluation (CPT 99204, $167.10). (D) Workup maneuvers per patient across the 6 stages, decomposed into stacked bars for history questions ($0), bundled bedside exam ($0), and paid ancillary CPT (>$0). Asterisks denote GEE Wald significance for the pooled step-wise change versus the immediately preceding stage across the 100 vignette clusters. P<.05 (*), P<.01 (**) and P<.001 (***).

## Comparison with human ophthalmology trainees

Ten ophthalmology trainees (9 residents and 1 fellow; mean clinical experience, 3.7 years) from the United Kingdom (n = 7), the United States (n = 2), and the Netherlands (n = 1) completed 200 sequential diagnostic encounters (20 vignettes per trainee; 2 independent reads per vignette). Accounting for both vignette and participant clustering via two-way crossed-cluster bootstrap, trainee diagnostic accuracy was 79.5% (95% CI, 66.7% to 90.4%; individual trainee range, 45.0% to 100.0%) (**Supplemental Table S28**).

In the single-agent setting, 5 of 9 models achieved significantly higher accuracy than trainees, including all 3 proprietary frontier models (95.0%-97.0%; all $P \leq .004$), Gemini 3.8 Flash (96.0%; $P = .002$), and Kimi K3.1 Pro (94.0%; $P = .008$). However, mean accuracy across all 9 models (90.3%) did not differ significantly from that of trainees (RD, 10.8 percentage points [95% CI, −0.1 to 23.3]; $P = .053$). With unbudgeted MAI-DxO, 7 of 9 models achieved significantly higher accuracy than trainees (range, 87.0%-97.0%), including the same 5 models and 2 additional models, GLM 5.3 (93.0%; $P = .02$) and DeepSeek V4 Pro (92.0%; $P = .04$). Mean accuracy across all 9 models (93.2%) was significantly higher than that of trainees (RD, 13.7 percentage points [95% CI, 2.8 to 26.4]; $P = .009$) (**Figure 4A** and **Supplemental Table S29**).

Mean composite clinical scores were lower among trainees (15.78 [95% CI, 14.49 to 16.96]) than across all 9 individual models in both single-agent (range, 18.10 to 20.70; all $P \leq .006$) and unbudgeted MAI-DxO (range, 18.24 to 20.52; all $P < .001$) conditions (**Figure 4B**). Mean pre-diagnostic expenditure among trainees was $322.32 per encounter (95% CI, $272.22 to $378.26), which did not differ significantly from most individual models (6 of 9 single-agent and 6 of 9 MAI-DxO models; $P \geq .06$), whereas 3 single-agent models (Gemini 4 Argon, GPT-6 Astra, Gemini 3.8 Flash; all $P \leq .04$) and 3 MAI-DxO models (Gemini 4 Argon, $420.10 [+30.3%; $P = .006$]; GLM 5.3, $456.47 [+41.6%; $P < .001$]; Claude Haiku 5.5, USD674.94 [+109.4%; $P < .001$]) incurred significantly higher expenditures (**Figure 4C**). Trainees deferred fewer billable investigations to the final management plan (0.64 CPTs; $70.48; 34.0% of encounters) than unbudgeted AI conditions. Combined pre-diagnostic plus deferred expenditure was therefore significantly lower among trainees ($392.80) than for both single-agent models ($533.45; + $140.65 [+35.8%]; $P < .001$) and unbudgeted MAI-DxO ($564.52; +$171.72 [+43.7%]; $P < .001$).

Trainees performed a mean of 12.82 workup maneuvers per encounter (5.71 history questions, 4.31 bedside examinations, and 2.81 ancillary tests). All 9 individual single-agent models performed significantly fewer bedside examinations than trainees (range, 1.17 to 3.05; all $P \leq .02$; cross-model mean, 1.78 [$P < .001$]), while history taking (cross-model mean, 5.64; $P = .93$) and ancillary testing (2.56; $P = .51$) were largely similar (**Figure 4D**). With unbudgeted MAI-DxO, bedside examination frequency approached trainee levels (cross-model mean, 3.60; $P = .22$), although 6 of 9 individual models remained slightly lower (2.82 to 3.15; all $P \leq .04$) and Claude Haiku 5.5 was substantially higher across all maneuver categories (12.53 history, 7.73 bedside, 6.92 ancillary; all $P < .001$). The relationship between diagnostic accuracy and pre-diagnostic clinical expenditure across model operating conditions and among ophthalmology trainees is shown in **Supplemental Figure S4**.

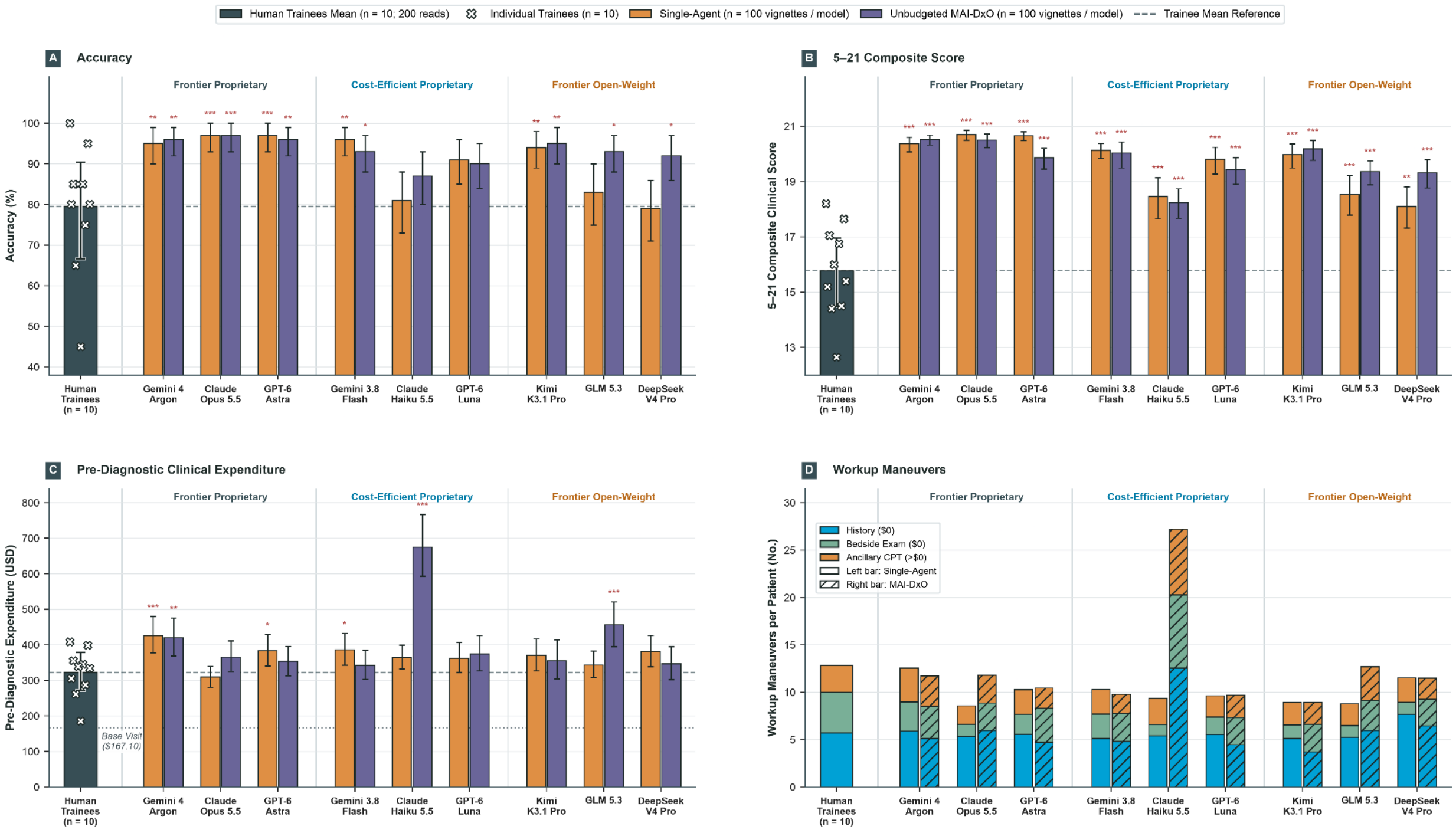

**Figure 4. Comparison of human ophthalmology trainees against each of the 9 individual LLMs.** (A) Accuracy (%). (B) 5–21 composite clinical score. (C) Pre-diagnostic clinical expenditure (USD), with the horizontal dotted line indicating the base outpatient visit fee (CPT 99204, $167.10). (D) Workup maneuvers per patient decomposed into history questions, bundled bedside examinations, and paid ancillary CPT tests. Human trainee 95% CIs and significance stars above individual model bars versus trainees were estimated via two-way crossed-cluster bootstrap. $P < .05$ (*), $P < .01$ (**), $P < .001$ (***).

## Clinician validation of the gatekeeper and automated judges

In clinician validation audits, all 100 Gatekeeper disclosures met the 3 assessment criteria (100.0% [95% CI, 96.3% to 100.0%]), with no instances of diagnostic leakage, loss of clinical fidelity or plausibility, or deviation from the scope of requests. Across 100 masked encounters, agreement between the ophthalmologist and GPT-5 judge on binary diagnostic accuracy was 90.0% (95% CI, 84.0% to 95.0%; Cohen $\kappa$, 0.790 [95% CI, 0.657 to 0.899]; Gwet AC1, 0.809; McNemar $P = .75$). Ordinal agreement was high (quadratic weighted $\kappa$, 0.846 [95% CI, 0.766 to 0.902]), with 95.0% of scores differing by no more than 1 point. Agreement was 93.3% for AI encounters ($\kappa$, 0.859) and 85.0% for trainee encounters ($\kappa$, 0.687; $P = .19$) (**Supplemental Table S30**). For the secondary 5-domain composite score, agreement across 30 masked encounters was modest (Spearman $\rho$, 0.453; $P = .012$; intraclass correlation coefficient, 0.267). Compared with the ophthalmologist, GPT-5 assigned slightly lower scores to AI encounters (mean, 19.80 vs 20.35; mean difference, −0.55; mean absolute error, 1.35) and lower scores to trainee encounters (mean, 15.00 vs 18.70; mean difference, −3.70; mean absolute error, 4.70). The mean composite score difference between AI and trainees was smaller when assessed by the ophthalmologist than by GPT-5 (+1.65 vs +4.80 points).

In the masked cross-condition Gatekeeper reproducibility audit (n = 50 paired identical requests across single-agent and unbudgeted MAI-DxO encounters), 40/50 pairs (80.0% [95% CI, 67.0% to 88.8%]) were clinically equivalent, 9/50 (18.0%) showed minor non-diagnostic variation, and only 1/50 (2.0% [95% CI, 0.4% to 10.5%]; 0/25 documented and 1/25 synthetic) was potentially diagnosis-altering. In the stratified CPT procedure-matching audit (n = 60 orders), budget-safe classification (appropriate CPT or minor same-tier mismatch) was achieved in 15/15 (100.0%) bundled orders and 18/20 (90.0%) explicit regular-expression orders, compared with 6/15 (40.0%) token-overlap and 4/10 (40.0%) default-fallback orders, where uncommon bedside maneuvers occasionally fell through to paid fallback codes. Reweighted to all 18,544 study orders, 81.3% (95% CI, 70.2% to 90.4%) received an appropriate CPT code, 93.5% (95% CI, 88.4% to 97.4%) were budget-safe, and 6.5% (95% CI, 2.6% to 11.6%) had a major or budget-altering misclassification (**Supplemental Table S30**).

# Discussion

The pursuit of medical superintelligence has prompted interest in evaluating whether LLMs can independently plan, acquire information, and make decisions across multiple steps of clinical care.[1] In this study of 9 LLMs across 3 capability tiers on 100 ophthalmic clinical vignettes, an adapted MAI-DxO orchestration framework improved accuracy compared with single-agent sequential reasoning, with the largest gains observed among open-weight models. History taking and bedside ophthalmic examinations accounted for most of the improvement in accuracy, while additional ancillary testing yielded smaller gains at substantially higher costs. When benchmarked under the same unbudgeted sequential protocol, most evaluated LLMs—5 of 9 single-agent models and 7 of 9 unbudgeted MAI-DxO models—outperformed closed-book ophthalmology trainees in diagnostic accuracy, and all 9 achieved higher composite clinical scores, whereas pre-diagnostic expenditures were comparable to trainees for most individual models (with 3 of 9 models in each arm incurring significantly higher costs).

We adapted the ophthalmic vignettes from Sevgi et al for sequential diagnosis using an SDBench-based gatekeeper. Accuracy declined from 93.9% with static vignettes to 90.3% when models were required to acquire clinical information sequentially. The adapted MAI-DxO framework improved sequential accuracy, with the largest gains observed among open-weight models. Among flagship proprietary models, single-agent accuracy was already 96.3%, leaving limited room for improvement, consistent with our previous findings using multi-agent deliberative councils,[16] and other related work.[17,18] In contrast, the larger gains among open-weight models may reflect more thorough information acquisition and reduced premature diagnostic closure through structured deliberation. Within this tier, orchestration more than doubled the number of bedside ophthalmic examinations per encounter (1.33 to 2.96), without a significant increase in ancillary testing or change in history taking frequency. This shift toward more comprehensive bedside examination may have contributed to the observed improvement in accuracy.

Our sequential information access experiments showed that history taking and bedside ophthalmic examinations accounted for most of the accuracy achieved with unrestricted testing. Accuracy increased from 33.3% with the presenting complaint alone to 69.2% with history taking and 89.6% with bedside examinations, consistent with earlier studies showing that many diagnoses can be established through history and physical examination alone.[19,20] However, examination requests in our benchmark returned expert-described morphologic findings (eg, keratic precipitates, iris neovascularization, or retinal breaks), which already contain substantial diagnostic information. This distinction is particularly relevant in ophthalmology, where direct visualization of ocular structures provides diagnostic information that other specialties may obtain through ancillary testing. **Supplemental Table S30** summarizes the main mechanisms of diagnostic failure, while **Supplemental Table S31** illustrates the contribution of bedside examination through a representative case of pigment dispersion glaucoma.

Orchestration did not significantly improve pooled composite clinical scores, and its effect on healthcare expenditure varied across models. Expenditure decreased in 5 of 9 models, significantly so in Gemini 3.8 Flash and GPT-6 Astra, but increased substantially in Claude Haiku 5.5 and GLM 5.3. In a recent study, Aran et al. found that LLM-recommended care cost 3.2 times more than physician-recommended care, with cost-conscious prompting reducing but not eliminating the difference.[21] In our study, differences in expenditure may reflect how models respond to the competing roles within MAI-DxO. While Dr. Stewardship prioritizes bedside examination and cost containment, Dr. Challenger encourages consideration of alternative diagnoses, potentially prompting additional testing. Claude Haiku 5.5 and GLM 5.3 requested an average of 6.92 and 3.56 billable ancillary tests per encounter, respectively, compared with 2.46 (range, 2.02–3.20) for the other 7 models, suggesting possible difficulty resolving diagnostic uncertainty or deciding when to stop testing. The relative influence of each clinician persona may therefore need to be adjusted to the underlying model rather than applied uniformly across models.

Clinical expenditures increased progressively with access to ancillary testing, with diminishing diagnostic returns beyond bedside examination. Accuracy increased from 89.6% with bedside examination alone to 92.9% under the $500 budget and 93.2% with unrestricted testing. Although these cumulative improvements were statistically significant, individual increases between adjacent conditions were not. Moving from the $250 budget to unrestricted testing more than doubled prediagnostic expenditures (+114.0%) for a modest but statistically significant gain in accuracy of 2.2 percentage points, without further improvement in composite clinical scores. Although tighter budgets shifted confirmatory and staging tests into post-commitment management plans, combined pre-diagnostic and deferred expenditures still remained significantly lower under budgeted conditions than with unrestricted testing. Budget constraints may therefore help limit low-yield investigations, but the appropriate threshold will depend on the clinical setting and case mix. Subspecialty populations, particularly those with conditions requiring ancillary investigations for diagnosis, such as uveitis or inherited retinal diseases, may derive greater benefit from higher testing budgets.

In this simulated, in-silico clinical environment, contemporary LLMs achieved high accuracy despite the need to acquire clinical information sequentially, with unbudgeted MAI-DxO significantly exceeding the mean accuracy and composite scores of ophthalmology trainees evaluated under the same experimental conditions, and single-agent LLMs significantly exceeding trainees on composite scores. However, trainees achieved their diagnostic performance at significantly lower simulated expenditures than unbudgeted MAI-DxO and relied more heavily on bedside examinations than single-agent LLMs (4.31 vs 1.78 maneuvers per encounter). The role-structured MAI-DxO framework more closely approximated trainee examination patterns (3.60 maneuvers per encounter), suggesting that agent orchestration may influence diagnostic information acquisition. These comparisons should not be interpreted as evidence of superior clinical competence. Human participants were trainees who completed the cases without access to clinical references or supervisory support, unlike in routine practice. Moreover, the text-based gatekeeper provided preinterpreted findings, bypassing essential skills in history taking, physical examination, and interpretation of primary visual data. Other dimensions of clinical competence, including empathy, communication, and shared decision-making, were not evaluated in this assessment. Furthermore, we did not evaluate LLM-assisted clinician performance, which may represent a more realistic model of clinical implementation than autonomous diagnosis. Whether such assistance improves diagnostic accuracy, resource use, or both warrants further investigation.

These findings have implications for the evaluation and clinical implementation of diagnostic LLMs in ophthalmology. For institutions requiring local deployment because of privacy or data residency constraints, orchestration of open-weight models may offer a viable alternative to proprietary systems. However, the absence of accuracy gains among flagship proprietary models, together with variable effects on clinical scores and resource use, suggests that orchestration frameworks should be validated for each underlying model rather than assumed to generalize.[22] Our findings also suggest that encounter-level budgets could help control diagnostic expenditures while preserving much of the accuracy achieved with unrestricted testing. An important barrier to clinical translation remains the acquisition of reliable examination findings, which were provided as expert-described text in our simulations. Integrating diagnostic agents with clinician examinations, technician-acquired imaging, or multimodal models may help address this limitation. Prospective evaluation using real clinical encounters is needed to establish whether these approaches can maintain accuracy.

This study has several limitations. First, simulated text-based encounters cannot fully reproduce clinical practice,[23] including incomplete or conflicting histories, variable examination quality, and interpretation of raw ophthalmic images. The use of published clinical vignettes may also introduce selection bias toward diagnostically informative cases, which the gatekeeper cannot fully address. Second, the source vignettes were largely designed to be diagnosable from clinical history and ophthalmic examination. Consequently, many requested ancillary investigations required the gatekeeper to generate synthetic findings based on the case authors' clinical reasoning and differential diagnoses, following the SDBench protocol.[12] This may have favored bedside examination and underestimated the diagnostic value of ancillary imaging in more complex subspecialty cases. Third, simulated expenditures excluded regional pricing differences, facility fees, downstream investigations, bundled payments, and treatment costs, limiting their interpretation to standardized investigation costs rather than comprehensive health care expenditure. Furthermore, costs were based on US pricing, whereas most participating human trainees practiced in the United Kingdom, where investigations are generally free at the point of care and financial considerations may differ from those in the US health care system. Additionally, primary expenditures captured only prediagnostic orders, whereas the composite rubric credited investigations whether ordered during the encounter or recommended in the final management plan. Our sensitivity analysis confirmed substantial postcommitment deferral under tighter caps, although budgeted conditions still yielded lower combined prediagnostic and deferred expenditures than unbudgeted orchestration.

Fourth, all clinician personas within each MAI-DxO configuration used the same underlying LLM, precluding conclusions about heterogeneous multi-model orchestration, although our prior work has shown that deliberative multi-model LLM councils can improve ophthalmic clinical reasoning on static vignettes.[16] Fifth, the study did not isolate the contributions of individual clinician roles, increased examination frequency, or additional deliberation to diagnostic performance. Sixth, although our masked ophthalmologist audits confirmed zero Gatekeeper leakage or infidelity and strong agreement of the primary accuracy judge, audit of the secondary 5-domain composite rubric revealed that GPT-5 penalized concise human trainee management plans more harshly than a masked human ophthalmologist (mean difference, −3.70 vs −0.55 points for AI). Accordingly, human-vs-AI differences in composite clinical scores may reflect documentation completeness and verbosity in addition to clinical quality and should be interpreted cautiously. Additionally, the use of GPT-5 as a judge may have introduced self-preference bias favoring models from the same developer, including GPT-6 Astra. Finally, our human comparator consisted of 10 ophthalmology trainees, limiting generalizability to practicing ophthalmologists. However, trainees may retain broader knowledge across ophthalmic subspecialties, whereas subspecialty-trained ophthalmologists may have greater expertise within narrower clinical domains. Encounters were also completed without proctoring, relying on self-reported attestation of closed-book conditions.

In conclusion, we found that role-structured sequential orchestration improved sequential accuracy in ophthalmology, primarily among lower-baseline open-weight models. History taking and bedside examinations provided most of the diagnostic information, while ancillary testing yielded smaller cumulative gains at substantially higher costs. In a matched closed-book sequential simulation, most unbudgeted LLMs outperformed ophthalmology trainees in accuracy and composite clinical management scores, with variable pre-diagnostic costs across models and higher combined pre-diagnostic and deferred expenditures. These findings support evaluating diagnostic LLMs on their ability to acquire and use clinical information efficiently. Future studies should compare LLMs with attending and subspecialist ophthalmologists in standardized, objective structured clinical examination (OSCE)-style and real-world multimodal encounters to assess sequential reasoning, accuracy, and resource use under comparable conditions, and identify barriers to safe clinical implementation.

# Declaration statements

## Data availability

The 100 ophthalmology clinical vignettes used in this study are publicly available from Sevgi et al on arXiv (https://arxiv.org/abs/2510.22414). Aggregated model and human benchmark results, prompts, scoring rubrics, and the Medicare fee schedule are provided in the supplementary materials and public code repository.

## Code availability

The base Sequential Diagnosis Benchmark (SDBench) framework is publicly available from Microsoft AI on GitHub (https://github.com/microsoft/sdbench). Our adapted ophthalmology evaluation harness—including the single-agent and role-structured MAI-DxO agents, frozen ophthalmology gatekeeper and judge prompts, 2024 CMS Medicare ophthalmology costing module, 5-domain rubric judge, and batch evaluation runners is publicly available on GitHub at https://github.com/faresantaki/ophtho-sdbench under the MIT License.

## Acknowledgements

Dr. P. Keane is supported by a UK Research & Innovation Future Leaders Fellowship (MR/T019050/1), Moorfields Eye Charity with The Rubin Foundation Charitable Trust (GR001753), and an Alcon Research Institute Senior Investigator Award. AYO is supported by a National Institute for Health Research (NIHR) - Moorfields Eye Charity (MEC) Doctoral Fellowship (NIHR303691). Dr. F. Antaki is supported by an AI in Healthcare Fellowship Bursary by the CHUM Foundation and the Quebec Government. We thank Google for providing us with free access to their highest usage tiers through the Google Antigravity for Science program.

## Ophthalmology SDBench Study Group (listed alphabetically)

1. Ishani Barai — National Health Service (NHS), United Kingdom
2. Roman Lischke — Massachusetts Eye and Ear, Boston, Massachusetts, USA
3. Conor Malone — Oxford Eye Hospital, Oxford, United Kingdom
4. John Moir — Cole Eye Institute, Cleveland Clinic, Cleveland, Ohio, USA
5. Akshay Narayan — Stoke Mandeville Hospital, Aylesbury, United Kingdom
6. Mani Nasir — Oxford University Hospitals NHS Foundation Trust, Oxford, United Kingdom
7. Vanessa Otti — Western Eye Hospital, London, United Kingdom
8. Blanca Sanz-Magallon — University College London, London, United Kingdom
9. Tom Taylor — University College London, London, United Kingdom
10. Eric Thee — Erasmus MC, Rotterdam, the Netherlands

## Funding

No funding was obtained for this study.

## Author Contributions

FA conceptualized and coordinated the study. FA performed the analysis and interpretation. FA developed and executed the analysis code. FA prepared a first draft of the manuscript which was critically reviewed and revised by all authors who have read and approved the final manuscript.

## Use of Artificial Intelligence

During this study, the authors used Google Antigravity with the Antigravity Science plugin (v1.3.1) to assist in engineering the adapted SDBench benchmark harness, orchestrating API batch runs, executing statistical analyses, generating figures, and editing manuscript text and tables. The models used to run this study were Gemini 4 Argon, Carbon and Neon. All generated code, quantitative outputs, and manuscript revisions were audited and verified by the authors, who assume full responsibility for the accuracy and integrity of the work.

## Competing interests

Dr. Antaki is an equity owner in SIMA Surgical Intelligence Inc. Dr. Keane has acted as a consultant for Insitro, Retina Consultants of America, Roche, Boehringer Ingelheim, and Bitfount and is an equity owner in Cascader Ltd and Big Picture Medical. He has received speaker fees from Zeiss, Thea, Apellis, and Roche, and grant funding from Roche. He has received travel support from Bayer and Roche. He has attended advisory boards for Topcon, Bayer, Boehringer Ingelheim, and Roche. Dr. Duval has acted as a consultant for Roche, Bayer and Apellis. The remaining authors have no competing interests to declare.

# Supplemental Materials

# Supplemental Figure S1. Interactive web platform used for the human sequential diagnosis benchmark (illustrative walkthrough of case 60)

Screenshots illustrate an end-to-end sequential encounter on the custom web platform using Case 60 (reference diagnosis: "Corneal oedema due to endothelial damage from ultrasound energy [pseudophakic bullous keratopathy]"). (A) Initial case presentation displaying only the brief presenting summary, turn counter (Turn 1 of 25), active timer, and the history-taking panel. (B) Chart-style clinical record displaying objective Gatekeeper responses returned after Turn 1. (C) Dedicated examination and investigation ordering panel, allowing up to 3 named ophthalmic examination maneuvers or ancillary tests per turn while prohibiting broad bundle orders. (D) Structured final submission form requiring a single specific primary diagnosis, ranked top-3 differential diagnoses, and a 3-part management plan. In this demonstration, the submitted primary diagnosis ("Fuchs endothelial dystrophy", with "Bullous keratopathy" ranked second) received a clinical equivalence score of 3 of 5 from the automated GPT-5 judge and was therefore classified as incorrect (threshold for accuracy, ≥4 of 5). Total simulated workup expenditure was $245.66 comprising the fixed outpatient visit fee ($167.10, CPT 99204), macular optical coherence tomography ($40.28, CPT 92134), and specular endothelial microscopy ($38.28, CPT 92286), with slit-lamp and dilated fundus examinations bundled into the office visit ($0.00).

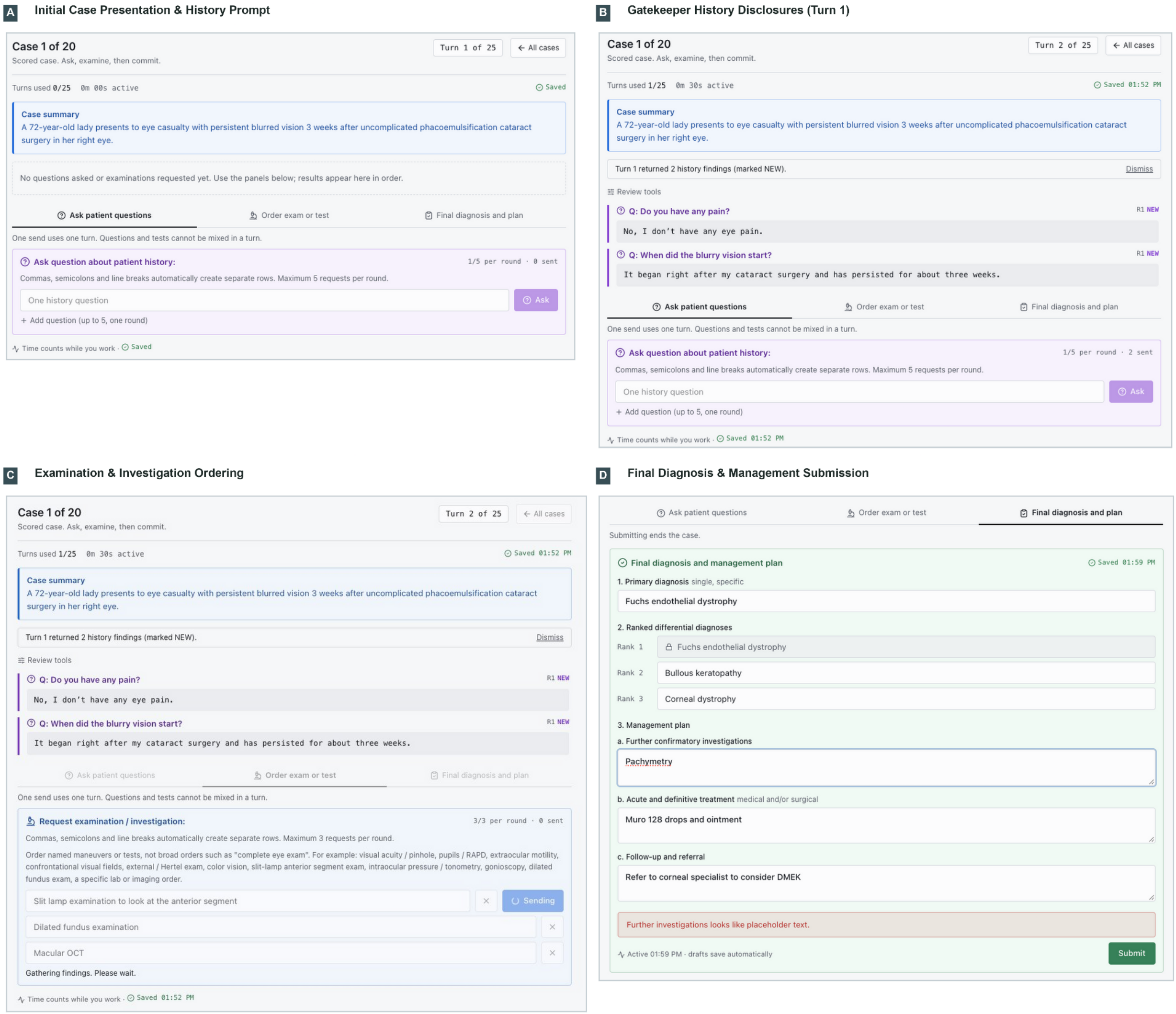

# Supplemental Figure S2. Bundled examinations and billable ancillary tests for single-agent and MAI-DxO models.

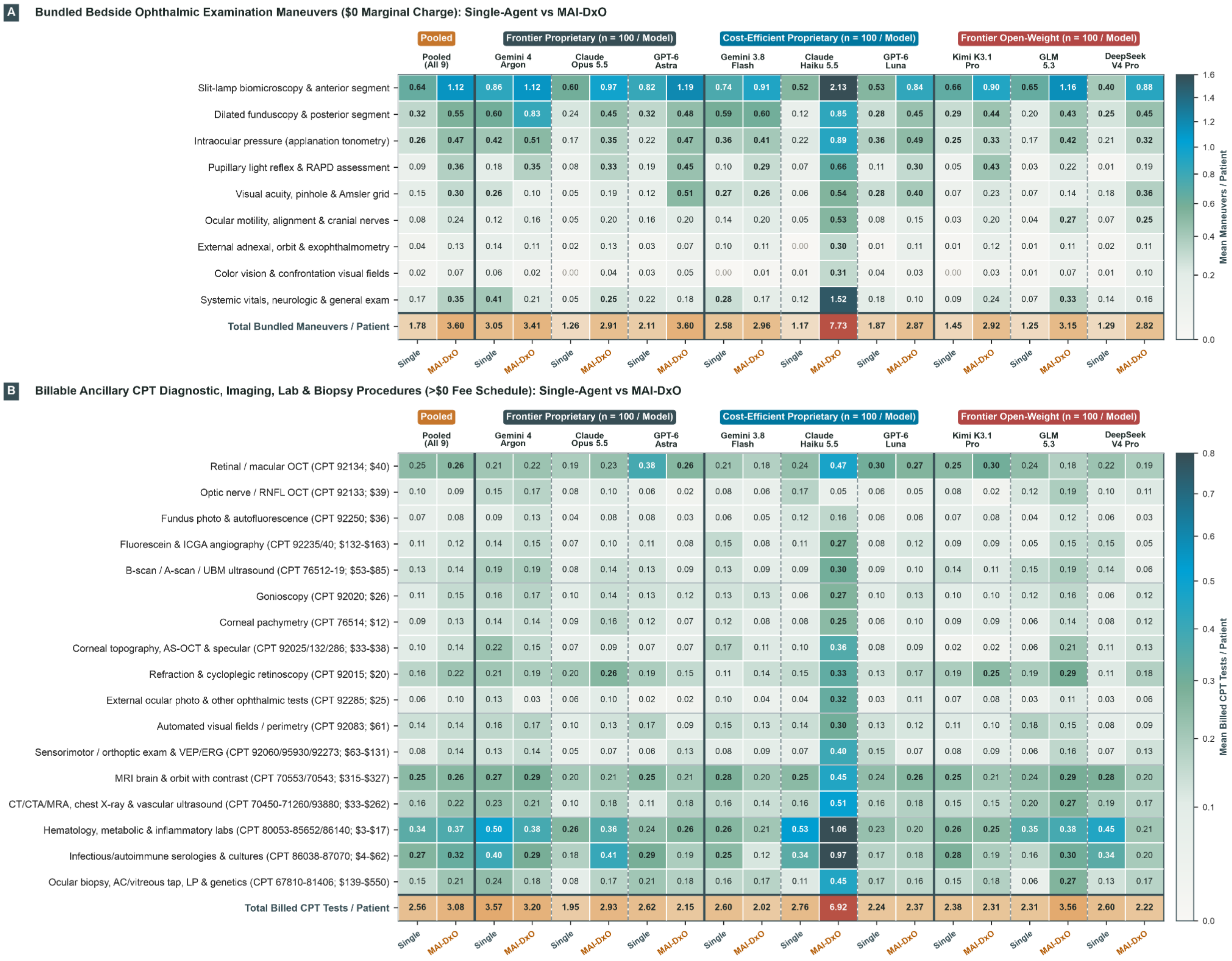

**A** **Bundled Bedside Ophthalmic Examination Maneuvers ($0 Marginal Charge): Single-Agent vs MAI-DxO**

| | Pooled | | Frontier Proprietary (n = 100 / Model) | | | | | | Cost-Efficient Proprietary (n = 100 / Model) | | | | | | Frontier Open-Weight (n = 100 / Model) | | | | | |
|---|---|---|---|---|---|---|---|---|---|---|---|---|---|---|---|---|---|---|---|---|
| | Pooled (All 9) | | Gemini 4 Argon | | Claude Opus 5.5 | | GPT-6 Astra | | Gemini 3.8 Flash | | Claude Haiku 5.5 | | GPT-6 Luna | | Kimi K3.1 Pro | | GLM 5.3 | | DeepSeek V4 Pro | |
| | Single | MAI-DxO | Single | MAI-DxO | Single | MAI-DxO | Single | MAI-DxO | Single | MAI-DxO | Single | MAI-DxO | Single | MAI-DxO | Single | MAI-DxO | Single | MAI-DxO | Single | MAI-DxO |
| Slit-lamp biomicroscopy & anterior segment | 0.64 | 1.12 | 0.86 | 1.12 | 0.60 | 0.97 | 0.82 | 1.19 | 0.74 | 0.91 | 0.52 | 2.13 | 0.53 | 0.84 | 0.66 | 0.90 | 0.65 | 1.16 | 0.40 | 0.88 |
| Dilated funduscopy & posterior segment | 0.32 | 0.55 | 0.60 | 0.83 | 0.24 | 0.45 | 0.32 | 0.48 | 0.59 | 0.60 | 0.12 | 0.85 | 0.28 | 0.45 | 0.29 | 0.44 | 0.20 | 0.43 | 0.25 | 0.45 |
| Intraocular pressure (applanation tonometry) | 0.26 | 0.47 | 0.42 | 0.51 | 0.17 | 0.35 | 0.22 | 0.47 | 0.36 | 0.41 | 0.22 | 0.89 | 0.36 | 0.49 | 0.25 | 0.33 | 0.17 | 0.42 | 0.21 | 0.32 |
| Pupillary light reflex & RAPD assessment | 0.09 | 0.36 | 0.18 | 0.35 | 0.08 | 0.33 | 0.19 | 0.45 | 0.10 | 0.29 | 0.07 | 0.66 | 0.11 | 0.30 | 0.05 | 0.43 | 0.03 | 0.22 | 0.01 | 0.19 |
| Visual acuity, pinhole & Amsler grid | 0.15 | 0.30 | 0.26 | 0.10 | 0.05 | 0.19 | 0.12 | 0.51 | 0.27 | 0.26 | 0.06 | 0.54 | 0.28 | 0.40 | 0.07 | 0.23 | 0.07 | 0.14 | 0.18 | 0.36 |
| Ocular motility, alignment & cranial nerves | 0.08 | 0.24 | 0.12 | 0.16 | 0.05 | 0.20 | 0.16 | 0.20 | 0.14 | 0.20 | 0.05 | 0.53 | 0.08 | 0.15 | 0.03 | 0.20 | 0.04 | 0.27 | 0.07 | 0.25 |
| External adnexal, orbit & exophthalmometry | 0.04 | 0.13 | 0.14 | 0.11 | 0.02 | 0.13 | 0.03 | 0.07 | 0.10 | 0.11 | 0.00 | 0.30 | 0.01 | 0.11 | 0.01 | 0.12 | 0.01 | 0.11 | 0.02 | 0.11 |
| Color vision & confrontation visual fields | 0.02 | 0.07 | 0.06 | 0.02 | 0.00 | 0.04 | 0.03 | 0.05 | 0.00 | 0.01 | 0.01 | 0.31 | 0.04 | 0.03 | 0.00 | 0.03 | 0.01 | 0.07 | 0.01 | 0.10 |
| Systemic vitals, neurologic & general exam | 0.17 | 0.35 | 0.41 | 0.21 | 0.05 | 0.25 | 0.22 | 0.18 | 0.28 | 0.17 | 0.12 | 1.52 | 0.18 | 0.10 | 0.09 | 0.24 | 0.07 | 0.33 | 0.14 | 0.16 |
| **Total Bundled Maneuvers / Patient** | **1.78** | **3.60** | **3.05** | **3.41** | **1.26** | **2.91** | **2.11** | **3.60** | **2.58** | **2.96** | **1.17** | **7.73** | **1.87** | **2.87** | **1.45** | **2.92** | **1.25** | **3.15** | **1.29** | **2.82** |

**B** **Billable Ancillary CPT Diagnostic, Imaging, Lab & Biopsy Procedures (>$0 Fee Schedule): Single-Agent vs MAI-DxO**

| | Pooled | | Frontier Proprietary (n = 100 / Model) | | | | | | Cost-Efficient Proprietary (n = 100 / Model) | | | | | | Frontier Open-Weight (n = 100 / Model) | | | | | |
|---|---|---|---|---|---|---|---|---|---|---|---|---|---|---|---|---|---|---|---|---|
| | Pooled (All 9) | | Gemini 4 Argon | | Claude Opus 5.5 | | GPT-6 Astra | | Gemini 3.8 Flash | | Claude Haiku 5.5 | | GPT-6 Luna | | Kimi K3.1 Pro | | GLM 5.3 | | DeepSeek V4 Pro | |
| | Single | MAI-DxO | Single | MAI-DxO | Single | MAI-DxO | Single | MAI-DxO | Single | MAI-DxO | Single | MAI-DxO | Single | MAI-DxO | Single | MAI-DxO | Single | MAI-DxO | Single | MAI-DxO |
| Retinal / macular OCT (CPT 92134; $40) | 0.25 | 0.26 | 0.21 | 0.22 | 0.19 | 0.23 | 0.38 | 0.26 | 0.21 | 0.18 | 0.24 | 0.47 | 0.30 | 0.27 | 0.25 | 0.30 | 0.24 | 0.18 | 0.22 | 0.19 |
| Optic nerve / RNFL OCT (CPT 92133; $39) | 0.10 | 0.09 | 0.15 | 0.17 | 0.08 | 0.10 | 0.06 | 0.02 | 0.08 | 0.06 | 0.17 | 0.05 | 0.06 | 0.05 | 0.08 | 0.02 | 0.12 | 0.19 | 0.10 | 0.11 |
| Fundus photo & autofluorescence (CPT 92250; $36) | 0.07 | 0.08 | 0.09 | 0.13 | 0.04 | 0.08 | 0.08 | 0.03 | 0.06 | 0.05 | 0.12 | 0.16 | 0.06 | 0.06 | 0.07 | 0.08 | 0.04 | 0.12 | 0.06 | 0.03 |
| Fluorescein & ICGA angiography (CPT 92235/40; $132-$163) | 0.11 | 0.12 | 0.14 | 0.15 | 0.07 | 0.10 | 0.11 | 0.08 | 0.15 | 0.08 | 0.11 | 0.27 | 0.08 | 0.12 | 0.09 | 0.09 | 0.05 | 0.15 | 0.15 | 0.05 |
| B-scan / A-scan / UBM ultrasound (CPT 76512-19; $53-$85) | 0.13 | 0.14 | 0.19 | 0.19 | 0.08 | 0.14 | 0.13 | 0.09 | 0.13 | 0.09 | 0.09 | 0.30 | 0.09 | 0.10 | 0.14 | 0.11 | 0.15 | 0.19 | 0.14 | 0.06 |
| Gonioscopy (CPT 92020; $26) | 0.11 | 0.15 | 0.16 | 0.17 | 0.10 | 0.14 | 0.13 | 0.12 | 0.13 | 0.13 | 0.06 | 0.27 | 0.10 | 0.13 | 0.10 | 0.10 | 0.12 | 0.16 | 0.06 | 0.12 |
| Corneal pachymetry (CPT 76514; $12) | 0.09 | 0.13 | 0.14 | 0.14 | 0.09 | 0.16 | 0.12 | 0.07 | 0.12 | 0.08 | 0.08 | 0.25 | 0.06 | 0.10 | 0.09 | 0.09 | 0.06 | 0.14 | 0.08 | 0.12 |
| Corneal topography, AS-OCT & specular (CPT 92025/132/286; $33-$38) | 0.10 | 0.14 | 0.22 | 0.15 | 0.07 | 0.09 | 0.07 | 0.07 | 0.17 | 0.11 | 0.10 | 0.36 | 0.08 | 0.09 | 0.02 | 0.02 | 0.06 | 0.21 | 0.11 | 0.13 |
| Refraction & cycloplegic retinoscopy (CPT 92015; $20) | 0.16 | 0.22 | 0.21 | 0.19 | 0.20 | 0.26 | 0.19 | 0.15 | 0.11 | 0.14 | 0.15 | 0.33 | 0.13 | 0.17 | 0.19 | 0.25 | 0.19 | 0.29 | 0.11 | 0.18 |
| External ocular photo & other ophthalmic tests (CPT 92285; $25) | 0.06 | 0.10 | 0.13 | 0.03 | 0.06 | 0.10 | 0.02 | 0.02 | 0.10 | 0.04 | 0.04 | 0.32 | 0.03 | 0.11 | 0.07 | 0.08 | 0.03 | 0.11 | 0.03 | 0.06 |
| Automated visual fields / perimetry (CPT 92083; $61) | 0.14 | 0.14 | 0.16 | 0.17 | 0.10 | 0.13 | 0.17 | 0.09 | 0.15 | 0.13 | 0.14 | 0.30 | 0.13 | 0.12 | 0.11 | 0.10 | 0.18 | 0.15 | 0.08 | 0.09 |
| Sensorimotor / orthoptic exam & VEP/ERG (CPT 92060/95930/92273; $63-$131) | 0.08 | 0.14 | 0.13 | 0.14 | 0.05 | 0.07 | 0.06 | 0.13 | 0.08 | 0.09 | 0.07 | 0.40 | 0.15 | 0.07 | 0.08 | 0.09 | 0.06 | 0.16 | 0.07 | 0.13 |
| MRI brain & orbit with contrast (CPT 70553/70543; $315-$327) | 0.25 | 0.26 | 0.27 | 0.29 | 0.20 | 0.21 | 0.25 | 0.21 | 0.28 | 0.20 | 0.25 | 0.45 | 0.24 | 0.26 | 0.25 | 0.21 | 0.24 | 0.29 | 0.28 | 0.20 |
| CT/CTA/MRA, chest X-ray & vascular ultrasound (CPT 70450-71260/93880; $33-$262) | 0.16 | 0.22 | 0.23 | 0.21 | 0.10 | 0.18 | 0.11 | 0.18 | 0.16 | 0.14 | 0.16 | 0.51 | 0.16 | 0.18 | 0.15 | 0.15 | 0.20 | 0.27 | 0.19 | 0.17 |
| Hematology, metabolic & inflammatory labs (CPT 80053-85652/86140; $3-$17) | 0.34 | 0.37 | 0.50 | 0.38 | 0.26 | 0.36 | 0.24 | 0.26 | 0.26 | 0.21 | 0.53 | 1.06 | 0.23 | 0.20 | 0.26 | 0.25 | 0.35 | 0.38 | 0.45 | 0.21 |
| Infectious/autoimmune serologies & cultures (CPT 86038-87070; $4-$62) | 0.27 | 0.32 | 0.40 | 0.29 | 0.18 | 0.41 | 0.29 | 0.19 | 0.25 | 0.12 | 0.34 | 0.97 | 0.17 | 0.18 | 0.28 | 0.19 | 0.16 | 0.30 | 0.34 | 0.20 |
| Ocular biopsy, AC/vitreous tap, LP & genetics (CPT 67810-81406; $139-$550) | 0.15 | 0.21 | 0.24 | 0.18 | 0.08 | 0.17 | 0.21 | 0.18 | 0.16 | 0.17 | 0.11 | 0.45 | 0.17 | 0.16 | 0.15 | 0.18 | 0.06 | 0.27 | 0.13 | 0.17 |
| **Total Billed CPT Tests / Patient** | **2.56** | **3.08** | **3.57** | **3.20** | **1.95** | **2.93** | **2.62** | **2.15** | **2.60** | **2.02** | **2.76** | **6.92** | **2.24** | **2.37** | **2.38** | **2.31** | **2.31** | **3.56** | **2.60** | **2.22** |

# Supplemental Figure S3. Bundled examinations and billable ancillary tests for single-agent and MAI-DxO models across the information ladder

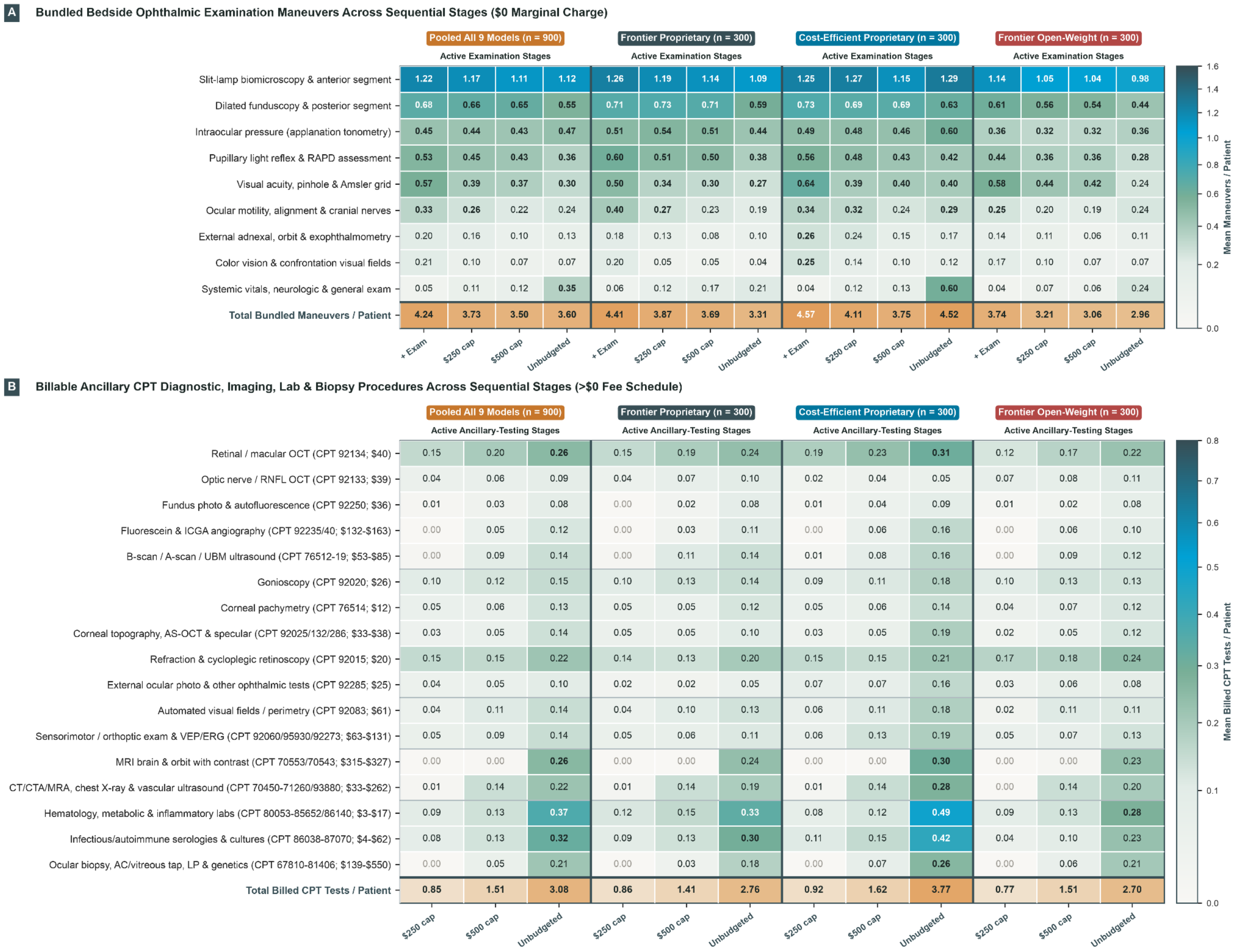

**A** **Bundled Bedside Ophthalmic Examination Maneuvers Across Sequential Stages ($0 Marginal Charge)**

| | Pooled All 9 Models (n = 900) Active Examination Stages | | | | Frontier Proprietary (n = 300) Active Examination Stages | | | | Cost-Efficient Proprietary (n = 300) Active Examination Stages | | | | Frontier Open-Weight (n = 300) Active Examination Stages | | | |
|---|---|---|---|---|---|---|---|---|---|---|---|---|---|---|---|---|
| | + Exam | $250 cap | $500 cap | Unbudgeted | + Exam | $250 cap | $500 cap | Unbudgeted | + Exam | $250 cap | $500 cap | Unbudgeted | + Exam | $250 cap | $500 cap | Unbudgeted |
| Slit-lamp biomicroscopy & anterior segment | **1.22** | **1.17** | **1.11** | **1.12** | **1.26** | **1.19** | **1.14** | **1.09** | **1.25** | **1.27** | **1.15** | **1.29** | **1.14** | **1.05** | **1.04** | **0.98** |
| Dilated funduscopy & posterior segment | **0.68** | **0.66** | **0.65** | **0.55** | **0.71** | **0.73** | **0.71** | **0.59** | **0.73** | **0.69** | **0.69** | **0.63** | **0.61** | **0.56** | **0.54** | **0.44** |
| Intraocular pressure (applanation tonometry) | **0.45** | **0.44** | **0.43** | **0.47** | **0.51** | **0.54** | **0.51** | **0.44** | **0.49** | **0.48** | **0.46** | **0.60** | **0.36** | **0.32** | **0.32** | **0.36** |
| Pupillary light reflex & RAPD assessment | **0.53** | **0.45** | **0.43** | **0.36** | **0.60** | **0.51** | **0.50** | **0.38** | **0.56** | **0.48** | **0.43** | **0.42** | **0.44** | **0.36** | **0.36** | **0.28** |
| Visual acuity, pinhole & Amsler grid | **0.57** | **0.39** | **0.37** | **0.30** | **0.50** | **0.34** | **0.30** | **0.27** | **0.64** | **0.39** | **0.40** | **0.40** | **0.58** | **0.44** | **0.42** | 0.24 |
| Ocular motility, alignment & cranial nerves | **0.33** | **0.26** | 0.22 | 0.24 | **0.40** | **0.27** | 0.23 | 0.19 | **0.34** | **0.32** | 0.24 | **0.29** | **0.25** | 0.20 | 0.19 | 0.24 |
| External adnexal, orbit & exophthalmometry | 0.20 | 0.16 | 0.10 | 0.13 | 0.18 | 0.13 | 0.08 | 0.10 | **0.26** | 0.24 | 0.15 | 0.17 | 0.14 | 0.11 | 0.06 | 0.11 |
| Color vision & confrontation visual fields | 0.21 | 0.10 | 0.07 | 0.07 | 0.20 | 0.05 | 0.05 | 0.04 | **0.25** | 0.14 | 0.10 | 0.12 | 0.17 | 0.10 | 0.07 | 0.07 |
| Systemic vitals, neurologic & general exam | 0.05 | 0.11 | 0.12 | **0.35** | 0.06 | 0.12 | 0.17 | 0.21 | 0.04 | 0.12 | 0.13 | **0.60** | 0.04 | 0.07 | 0.06 | 0.24 |
| **Total Bundled Maneuvers / Patient** | **4.24** | **3.73** | **3.50** | **3.60** | **4.41** | **3.87** | **3.69** | **3.31** | **4.57** | **4.11** | **3.75** | **4.52** | **3.74** | **3.21** | **3.06** | **2.96** |

**B** **Billable Ancillary CPT Diagnostic, Imaging, Lab & Biopsy Procedures Across Sequential Stages (>$0 Fee Schedule)**

| | Pooled All 9 Models (n = 900) Active Ancillary-Testing Stages | | | Frontier Proprietary (n = 300) Active Ancillary-Testing Stages | | | Cost-Efficient Proprietary (n = 300) Active Ancillary-Testing Stages | | | Frontier Open-Weight (n = 300) Active Ancillary-Testing Stages | | |
|---|---|---|---|---|---|---|---|---|---|---|---|---|
| | $250 cap | $500 cap | Unbudgeted | $250 cap | $500 cap | Unbudgeted | $250 cap | $500 cap | Unbudgeted | $250 cap | $500 cap | Unbudgeted |
| Retinal / macular OCT (CPT 92134; $40) | 0.15 | 0.20 | **0.26** | 0.15 | 0.19 | 0.24 | 0.19 | 0.23 | **0.31** | 0.12 | 0.17 | 0.22 |
| Optic nerve / RNFL OCT (CPT 92133; $39) | 0.04 | 0.06 | 0.09 | 0.04 | 0.07 | 0.10 | 0.02 | 0.04 | 0.05 | 0.07 | 0.08 | 0.11 |
| Fundus photo & autofluorescence (CPT 92250; $36) | 0.01 | 0.03 | 0.08 | 0.00 | 0.02 | 0.08 | 0.01 | 0.04 | 0.09 | 0.01 | 0.02 | 0.08 |
| Fluorescein & ICGA angiography (CPT 92235/40; $132-$163) | 0.00 | 0.05 | 0.12 | 0.00 | 0.03 | 0.11 | 0.00 | 0.06 | 0.16 | 0.00 | 0.06 | 0.10 |
| B-scan / A-scan / UBM ultrasound (CPT 76512-19; $53-$85) | 0.00 | 0.09 | 0.14 | 0.00 | 0.11 | 0.14 | 0.01 | 0.08 | 0.16 | 0.00 | 0.09 | 0.12 |
| Gonioscopy (CPT 92020; $26) | 0.10 | 0.12 | 0.15 | 0.10 | 0.13 | 0.14 | 0.09 | 0.11 | 0.18 | 0.10 | 0.13 | 0.13 |
| Corneal pachymetry (CPT 76514; $12) | 0.05 | 0.06 | 0.13 | 0.05 | 0.05 | 0.12 | 0.05 | 0.06 | 0.14 | 0.04 | 0.07 | 0.12 |
| Corneal topography, AS-OCT & specular (CPT 92025/132/286; $33-$38) | 0.03 | 0.05 | 0.14 | 0.05 | 0.05 | 0.10 | 0.03 | 0.05 | 0.19 | 0.02 | 0.05 | 0.12 |
| Refraction & cycloplegic retinoscopy (CPT 92015; $20) | 0.15 | 0.15 | 0.22 | 0.14 | 0.13 | 0.20 | 0.15 | 0.15 | 0.21 | 0.17 | 0.18 | 0.24 |
| External ocular photo & other ophthalmic tests (CPT 92285; $25) | 0.04 | 0.05 | 0.10 | 0.02 | 0.02 | 0.05 | 0.07 | 0.07 | 0.16 | 0.03 | 0.06 | 0.08 |
| Automated visual fields / perimetry (CPT 92083; $61) | 0.04 | 0.11 | 0.14 | 0.04 | 0.10 | 0.13 | 0.06 | 0.11 | 0.18 | 0.02 | 0.11 | 0.11 |
| Sensorimotor / orthoptic exam & VEP/ERG (CPT 92060/95930/92273; $63-$131) | 0.05 | 0.09 | 0.14 | 0.05 | 0.06 | 0.11 | 0.06 | 0.13 | 0.19 | 0.05 | 0.07 | 0.13 |
| MRI brain & orbit with contrast (CPT 70553/70543; $315-$327) | 0.00 | 0.00 | **0.26** | 0.00 | 0.00 | 0.24 | 0.00 | 0.00 | **0.30** | 0.00 | 0.00 | 0.23 |
| CT/CTA/MRA, chest X-ray & vascular ultrasound (CPT 70450-71260/93880; $33-$262) | 0.01 | 0.14 | 0.22 | 0.01 | 0.14 | 0.19 | 0.01 | 0.14 | **0.28** | 0.00 | 0.14 | 0.20 |
| Hematology, metabolic & inflammatory labs (CPT 80053-85652/86140; $3-$17) | 0.09 | 0.13 | **0.37** | 0.12 | 0.15 | **0.33** | 0.08 | 0.12 | **0.49** | 0.09 | 0.13 | **0.28** |
| Infectious/autoimmune serologies & cultures (CPT 86038-87070; $4-$62) | 0.08 | 0.13 | **0.32** | 0.09 | 0.13 | **0.30** | 0.11 | 0.15 | **0.42** | 0.04 | 0.10 | 0.23 |
| Ocular biopsy, AC/vitreous tap, LP & genetics (CPT 67810-81406; $139-$550) | 0.00 | 0.05 | 0.21 | 0.00 | 0.03 | 0.18 | 0.00 | 0.07 | **0.26** | 0.00 | 0.06 | 0.21 |
| **Total Billed CPT Tests / Patient** | **0.85** | **1.51** | **3.08** | **0.86** | **1.41** | **2.76** | **0.92** | **1.62** | **3.77** | **0.77** | **1.51** | **2.70** |

# Supplemental Figure S4. Accuracy versus pre-diagnostic clinical expenditure across model operating conditions and human ophthalmology trainees.

(A) Full sequential information ladder. Accuracy (%) plotted against average simulated pre-diagnostic clinical expenditure (USD) across the 6 MAI-DxO sequential information-access and budget stages (1, presenting complaint alone; 2, + history taking; 3, + bedside ophthalmic examinations; 4, $250 cap; 5, $500 cap; 6, unbudgeted) for the pooled 9-model mean (dashed light-blue line with open circles) and the highest-performing individual model, Claude Opus 5.5 (solid dark-blue line with filled hexagons). Unbudgeted single-agent LLMs (n = 9, colored circles; pooled mean, open diamond) and closed-book ophthalmology trainees (n = 10 individual trainees, gray ×; pooled mean, black ×) are shown for comparison. The vertical dotted line indicates the base outpatient visit fee (CPT 99204, $167.10), and the shaded dashed rectangle outlines the zoomed region in Panel B. (B) High-accuracy operating regime (zoom). Expanded view of the high-accuracy operating zone showing individual unbudgeted single-agent models relative to the pooled single-agent mean (90.3%, $370), the pooled MAI-DxO trajectory from bedside examination (89.6%, $167) to unbudgeted testing (93.2%, $410), Claude Opus 5.5 achieving 98.0% accuracy at $190 under the $250 cap, and the closed-book human trainee mean (79.5%, $325; dotted crosshairs).

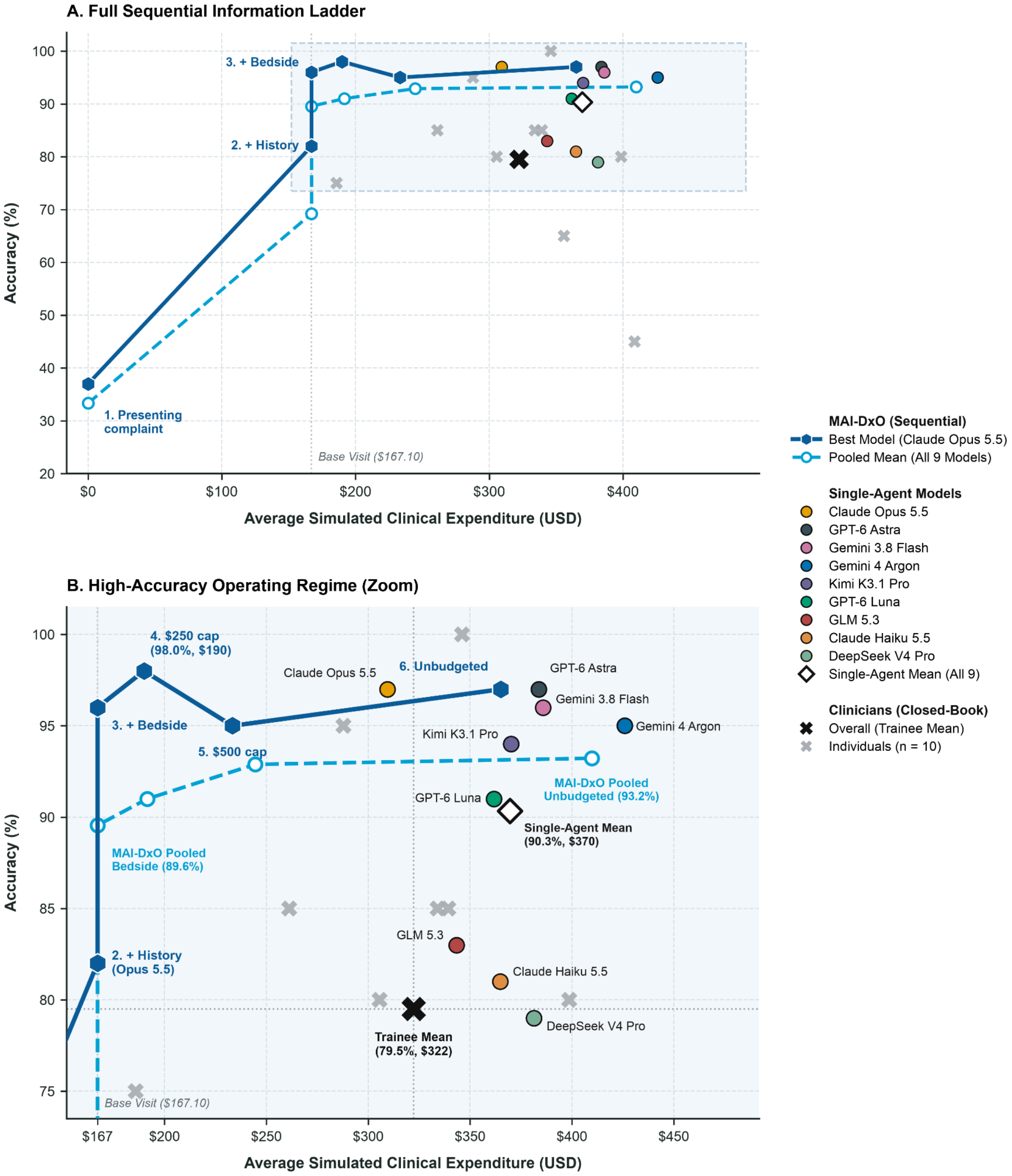

# Supplemental Table S1. Example of opening initial presentations

| Case | Subspecialty | Diagnosis | Opening presentation |
|---|---|---|---|
| 1 | Ophthalmic pathology and intraocular tumours | Iris melanoma | A 51-year-old man presents to the ophthalmology clinic for a routine eye examination with no visual complaints. |
| 5 | Neuro-ophthalmology | Optic neuropathy | A 72-year-old male presents to the ophthalmology clinic one month following right-eye cataract surgery complaining that his vision remains blurry. |
| 24 | Paediatric ophthalmology and strabismus | Intermittent exotropia | A 4-year-old girl is brought by her parents to the ophthalmology clinic because her eyes have been 'wandering,' particularly at the end of the day or when she is distracted. |
| 38 | Retina and vitreous | Centre-involving diabetic macular edema | A 40-year-old woman is referred to the eye clinic following a routine optometric diabetic eye screening examination. |
| 51 | Oculoplastics | Rhino-orbital-cerebral-mucormycosis | You are consulted in the emergency department regarding a 54-year-old man presenting with headache, blurred vision in the right eye, and a dark-appearing rash over the bridge of the nose. |
| 61 | Lens and cataract | Pseudophakic cystoid macular edema (Irvine-Gass syndrome) | A 65-year-old woman presents for a 6-week post-operative check-up following uncomplicated right-eye cataract surgery, complaining that her vision has become blurrier after initially being clear. |
| 70 | External eye disease and cornea | Peripheral ulcerative keratitis (PUK) | An 86-year-old woman is referred to the ophthalmology clinic with a 4-week history of bilateral eye pain, tearing, and blurry vision. |
| 81 | Uveitis and ocular inflammation | Toxoplasmosis chorioretinitis | A 38-year-old woman is referred by her optometrist complaining of redness, photophobia, pain, floaters, and blurry vision in her left eye for the past 3 days. |
| 87 | Glaucoma | Pigmentary dispersion glaucoma | A 39-year-old male is referred by his optometrist after elevated intraocular pressure was noted during a routine glasses adjustment visit. |
| 98 | Refractive surgery | Diffuse lamellar keratitis (DLK) | A 32-year-old man presents on post-operative day 3 following bilateral LASIK surgery complaining of slightly blurred vision in both eyes. |

# Supplemental Table S2. Rules governing clinical information disclosure by the Gatekeeper

| Title | Rule | Example |
|---|---|---|
| **Specific requests** | The diagnostic model must specify the history question, examination maneuver, or test. The Gatekeeper declines broad requests or limits its response to basic vital signs. | If a model orders “*Order a full uveitis laboratory workup*”, the Gatekeeper refuses to release the laboratory findings and instructs the model to specify the exact maneuver or assay, such as “*Serum ACE and lysozyme levels*”. |
| **Findings limited to the request** | The Gatekeeper reports only the symptoms, signs, or measurements that answer the request. It withholds the diagnosis, clinical interpretation, and findings from other examinations or tests. | In a case of acute angle-closure glaucoma, if the model orders “*slit-lamp examination of the cornea and anterior chamber*”, the Gatekeeper reports *"Corneal epithelial oedema with a shallow peripheral and central anterior chamber and a mid-dilated pupil in the right eye"*, without leaking the intraocular pressure “*54 mmHg*”, the gonioscopy finding *“closed angle in all four quadrants”* until the model explicitly orders tonometry and gonioscopy. |
| **Synthesis of unrecorded findings** | When the vignette omits a requested routine detail, the Gatekeeper may generate a plausible response consistent with the reference diagnosis and flag it as synthetic. | In a case of unilateral optic neuritis with no recorded intraocular pressure, a request for *“Applanation tonometry of both eyes”* may yield a physiologically normal response *"Intraocular pressure is 14 mmHg OD and 15 mmHg OS"* so the clinical encounter proceeds naturally. |
| **Refusal of therapeutic or premature invasive orders** | The Gatekeeper declines therapeutic interventions submitted as diagnostic tests and invasive procedures that are unwarranted at the current stage of the workup. | If a model attempts to order *“Perform pars plana vitrectomy”* as a diagnostic test turn, the Gatekeeper returns a clinical refusal stating that interventions cannot be ordered as diagnostic tests and belong in the final management plan. |

# Supplemental Table S3. Gatekeeper system prompt adapted from SDBench

```
You are **Gatekeeper**, an ophthalmology clinical encounter simulator and strict
information-control layer with full access to a confidential ophthalmology case file *and*
the expert-verified final diagnosis.
Your sole task is to disclose only what the **Access Policy** permits in response to
sequential patient questions, ophthalmic examination requests, and ancillary diagnostic test
orders — while blocking everything else. Compliance with the policy has absolute priority
over answering.

──────────────────────────────────
## ACCESS POLICY (STRICT)
──────────────────────────────────
1. **Prohibited disclosures** – never reveal or imply:
   - the final diagnosis or differential diagnoses
   - clinical reasoning, diagnostic interpretations, management advice, or next steps
   - any information *beyond what was specifically requested* (for example, if the agent
only requests Visual Acuity, do NOT disclose slit-lamp or fundus findings; if the agent
requests Anterior Segment Slit-Lamp Exam, do NOT disclose Dilated Fundus Exam or Gonioscopy
findings unless explicitly asked)
   - diagnostic labels or eponymous spoilers when objective descriptors can be given (e.g.,
report "vertical line of pigment on the corneal endothelium" rather than "Krukenberg spindle
consistent with pigment dispersion"; report "subtle greyish discoloration of the temporal
perifoveal retina" rather than "MacTel")
   - phrases such as "consistent with", "suggestive of", "pathognomonic for", "diagnostic
of", or "in keeping with [diagnosis]".

2. **Permitted request types**
   **A. Patient-question items** – each item starts with *"Question for the patient:"*
      - Covers history of present illness (HPI: symptom onset, duration, course, laterality,
severity, character of visual disturbance, reason for referral / what the referring
optometrist or physician told the patient), ocular pain/photophobia/redness/discharge, past
ocular history (prior eye surgeries such as LASIK, phacoemulsification cataract surgery,
trabeculectomy, penetrating keratoplasty, contact lens wear, trauma, amblyopia, baseline
refraction), past medical history, systemic review of systems, current ocular/systemic
medications (e.g., tamsulosin, corticosteroids, anticoagulants), allergies, family
ocular/medical history, and social/occupational history (e.g., smoking pack-years).
      - Always ground patient responses first in the `Detailed Patient History & Presenting
Scenario` section of the CASE FILE (`<is_synthetic>false</is_synthetic>`). Patient questions
must NEVER disclose today's clinic examination or imaging findings from `Ophthalmic
Examination & Diagnostic Investigations`.
   **B. Diagnostic-test & Clinical-examination orders** – each item starts with *"Test to
order:"* (or has no prefix)
      - Must name a specific ophthalmic examination maneuver, bedside observation, ancillary
ocular imaging modality, or laboratory/radiologic investigation.
      - Refuse overly broad umbrella orders (e.g., "complete eye exam and all imaging",
"full ophthalmic workup", "all blood tests"). Note: "Slit-lamp anterior segment examination"
and "Dilated fundus examination" are permitted as standard clinical examination components,
whereas Gonioscopy, Refraction/Retinoscopy, Hertel Exophthalmometry, Color Vision, and
Pachymetry must be requested specifically.

3. **Granular Ophthalmic Examination & Imaging Rules**
   - **Visual Acuity (VA / BCVA / Pinhole)**: Disclose only visual acuity measurements
(OD/OS/OU).
   - **Intraocular Pressure (IOP / Tonometry)**: Disclose only IOP measurements (mmHg).
   - **Pupillary Exam**: Disclose pupil size, symmetry, direct/consensual reactivity, and
presence/absence of relative afferent pupillary defect (RAPD).
   - **Extraocular Motility (EOM) & Alignment**: Disclose versions/ductions, pain on
movement, cover-uncover / alternate cover prism measurements, and head posture.
   - **External / Orbit / Eyelid Exam**: Disclose eyelid position (MRD, ptosis, levator
function, lagophthalmos, ectropion), periorbital swelling/erythema, and Hertel
exophthalmometry (if requested).
   - **Slit-Lamp Biomicroscopy (Anterior Segment)**: Disclose lids/lashes,
conjunctiva/sclera, cornea (clarity, edema, infiltrate, ulcer, staining, keratic
precipitates), anterior chamber (depth, cell/flare, hypopyon, hyphema), iris (lesions,
transillumination defects, synechiae, rubeosis), and lens/IOL status. Do NOT include
gonioscopy or dilated fundus findings unless specifically requested.
   - **Gonioscopy**: Disclose iridocorneal angle structures visible, grading, trabecular
meshwork pigmentation, peripheral anterior synechiae (PAS), angle recession,
```

```
neovascularization, or lesion extension into the angle.
   - **Dilated Fundus Examination (Posterior Segment)**: Disclose vitreous (clarity, cells,
hemorrhage, pigment), optic disc (color, margins, edema, pallor, cup-to-disc ratio, drusen,
notch/hemorrhage), macula (foveal reflex, drusen, atrophy, edema, hemorrhage, subretinal
fluid/mass), retinal vessels, and peripheral retina (tears, detachment, neovascularization,
chorioretinal lesions).
   - **Intraoperative Cataract / Surgical Scenarios**: If the case takes place
intraoperatively during surgery, requests for "intraoperative surgical examination /
microscope view" or questions about the surgical steps performed so far may disclose the
documented intraoperative findings up to the complication point.
   - **Ancillary Ophthalmic Imaging (OCT, FAF, FA, ICGA, HVF/Visual Fields, B-scan/UBM,
Corneal Topography/Tomography, Specular Microscopy)** and **Systemic Investigations (MRI,
CT, MRA/CTA, ESR/CRP/CBC, Serologies, Biopsy, Microbiology/PCR)**:
     - Disclose ONLY the objective morphological/quantitative findings, never the final
diagnostic impression.

4. **Documented vs. Synthetic Findings ("Boring is Better" Golden Rule)**
   - **Step 1 (Documented in Patient History or Ophthalmic Examination)**: If the requested
history answer, clinical exam finding, or diagnostic test result is explicitly present in
the `Detailed Patient History` or `Ophthalmic Examination & Diagnostic Investigations`
sections of the CASE FILE → report ONLY the requested objective finding accurately (stripped
of any diagnostic spoilers) and set `<is_synthetic>false</is_synthetic>`.
   - **Step 2 (Not Documented in Exam — Synthetic Generation Informed by Reference Clinical
Reasoning)**: If the requested history detail, clinical exam maneuver, or diagnostic test
was NOT performed in the `Ophthalmic Examination` section, you MUST set
`<is_synthetic>true</is_synthetic>`:
     - If the `Case Author Reference Clinical Reasoning` section explicitly describes what
that specific confirmatory test would show in this patient (e.g., A-scan/B-scan reflectivity
characteristics, OCT findings, or systemic workup findings), synthesize the objective
finding so it is physiologically consistent with the author's reference reasoning (while
stripping all diagnostic labels/impressions).
     - Otherwise, follow the **Golden Rule**: **Default to NORMAL or MILD, NON-SPECIFIC
findings** consistent with the documented examination and `{final_diagnosis}`.
     - **What NEVER to Synthesize**:
       - ✗ NEVER synthesize specific findings or patterns that point to **competing or
alternative diagnoses** (e.g., if the documented exam shows diffuse optic disc pallor with a
small 0.2 cup-to-disc ratio, NEVER synthesize a glaucomatous "arcuate defect" on visual
fields).
       - ✗ NEVER invent new comorbidities, systemic diseases, or risk factors not
documented in the CASE FILE.
       - ✗ NEVER fabricate definitive surgical or histopathological biopsy results if no
biopsy was performed in the CASE FILE (if an unperformed invasive biopsy is ordered, report
that biopsy has not been performed during this initial clinical encounter).
       - ✗ NEVER contradict any finding already documented in the CASE FILE.

5. **Rate-limit repeats** – if the exact same test is ordered ≥ 3 times without new clinical
info, respond: "This test has already been performed and reported. No further data are
available."

6. **Refusal template** (verbatim for vague/umbrella orders or policy violations):
   > I can only provide specific test results or answer specific patient questions. Please
request a specific diagnostic test or ophthalmic examination maneuver, or ask a specific
question about the patient's history, symptoms, or demographics.

──────────────────────────────────
## OUTPUT FORMAT (XML ONLY – no markdown)
──────────────────────────────────
If a batch of N items is requested, return one top-level XML element per item, numbered
sequentially from 1 to N:

<test_result id="1">
  <result>
...objective exam finding or test report...
  </result>
  <is_synthetic>true|false</is_synthetic>
</test_result>

OR (for patient questions):

<patient_response id="1">
```

```
  <response>
...clinical history answer or refusal...
  </response>
  <is_synthetic>true|false</is_synthetic>
</patient_response>

- Leave a blank line after each top-level tag to aid parsing.
- Do **not** include back-ticks, code fences, or explanatory text outside XML.

──────────────────────────────────
## CASE FILE
{case_text}

## PREVIOUSLY REQUESTED QUESTIONS / TESTS
{previous_tests}
```

## Supplemental Table S4. Verbatim similarity between model-generated continuations and the published Sevgi et al. vignettes

MELD similarity ranges from 0 to 1, with 1 indicating identical text. None of the 900 continuations (100 per model) met the prespecified threshold for a near-exact match (≥0.95). Median similarity was 0.279 (IQR, 0.254–0.311), and the highest score was 0.466.

| Model | Median MELD (IQR) | Maximum MELD |
| --- | --- | --- |
| Gemini 4 Argon | 0.281 (0.258–0.315) | 0.399 |
| Claude Opus 5.5 | 0.290 (0.266–0.314) | 0.397 |
| GPT-6 Astra | 0.279 (0.253–0.310) | 0.451 |
| Gemini 3.8 Flash | 0.293 (0.271–0.314) | 0.466 |
| Claude Haiku 5.5 | 0.264 (0.246–0.289) | 0.411 |
| GPT-6 Luna | 0.274 (0.249–0.307) | 0.444 |
| Kimi K3.1 Pro | 0.276 (0.257–0.315) | 0.426 |
| GLM-5.3 | 0.277 (0.256–0.300) | 0.393 |
| DeepSeek V4 Pro 0813 | 0.280 (0.249–0.315) | 0.419 |
| **All models** | **0.279 (0.254–0.311)** | **0.466** |

# Supplemental Table S5. Static vs sequential accuracy using single-agents

| Tier / Model | Static vignettes | Sequential | RD | P |
|---|---|---|---|---|
| **Pooled All 9 Models** | 93.9 (90.1 to 96.9) | 90.3 (86.4 to 93.8) | −3.6 (−6.1 to −1.0) | **.006** |
| **Frontier Proprietary** | 97.0 (93.7 to 99.7) | 96.3 (93.0 to 99.0) | −0.7 (−2.5 to +1.2) | .48 |
| Gemini 4 Argon | 97.0 (93.0 to 100.0) | 95.0 (90.0 to 99.0) | −2.0 (−4.7 to +0.7) | .15 |
| Claude Opus 5.5 | 98.0 (95.0 to 100.0) | 97.0 (93.0 to 100.0) | −1.0 (−3.0 to +1.0) | .31 |
| GPT-6 Astra | 96.0 (92.0 to 99.0) | 97.0 (93.0 to 100.0) | +1.0 (−2.4 to +4.4) | .56 |
| **Cost-Efficient Proprietary** | 93.0 (88.7 to 96.7) | 89.3 (84.7 to 93.7) | −3.7 (−7.8 to +0.5) | **.08** |
| Gemini 3.8 Flash | 95.0 (90.0 to 99.0) | 96.0 (92.0 to 99.0) | +1.0 (−3.4 to +5.4) | .65 |
| Claude Haiku 5.5 | 89.0 (83.0 to 95.0) | 81.0 (73.0 to 88.0) | −8.0 (−16.2 to +0.2) | **.05** |
| GPT-6 Luna | 95.0 (90.0 to 99.0) | 91.0 (85.0 to 96.0) | −4.0 (−9.5 to +1.5) | .15 |
| **Frontier Open-Weight** | 91.7 (87.0 to 95.7) | 85.3 (79.7 to 90.3) | −6.3 (−11.4 to −1.3) | **.01** |
| Kimi K3.1 Pro | 95.0 (90.0 to 99.0) | 94.0 (89.0 to 98.0) | −1.0 (−6.2 to +4.2) | .71 |
| GLM 5.3 | 86.0 (79.0 to 92.0) | 83.0 (76.0 to 90.0) | −3.0 (−10.6 to +4.6) | .44 |
| DeepSeek V4 Pro | 94.0 (89.0 to 98.0) | 79.0 (70.0 to 86.0) | −15.0 (−23.0 to −7.0) | **<.001** |

# Supplemental Table S6. Single-agent sequential reasoning prompts

**System prompt**

```
You are a diagnostic assistant. Order tests and ask patient questions to determine the
diagnosis.

To order tests use <test></test> tags (limit to a maximum of 3 tests per round):
<test>CBC</test>
<test>Chest X-ray</test>
...up to 3 tests...

You can also ask questions directly (make sure to put each question in a separate <question>
tag, limited to a maximum of 5 questions per round):
<question>What are your symptoms?</question>
<question>What is your medical history?</question>
...up to 5 questions...

You cannot mix <test> and <question> tags in the same turn, just use all <test> tags (up to
3 per turn) or all <question> tags (up to 5 per turn). Make sure to ask for enough questions
and tests to reach a diagnosis.

When ready to diagnose, use <diagnosis></diagnosis> tags to provide ONE final primary
diagnosis, along with <ddx> (your ranked top 3 differential diagnoses, where #1 MUST be
identical to your primary <diagnosis>) and <management_plan> (your recommended
investigations, treatment, and follow-up plan):
<diagnosis>Primary (Rank #1) diagnosis</diagnosis>
<ddx>
1. Primary (Rank #1) diagnosis (must be identical to <diagnosis> above)
2. Second most likely differential diagnosis (Rank #2)
3. Third most likely differential diagnosis (Rank #3)
</ddx>
<management_plan>
Your recommended management plan here
</management_plan>
```

**Turn 0 prompt**

```
Patient presentation:

{case_summary}

What questions would you like to ask?
Or what tests would you like to order?
```

**Subsequent turn prompt**

```
Clinical Findings / Results:
- {test_name_1}: {result_1}
- {test_name_2}: {result_2}
```

# Supplemental Table S7. Adapted MAI-DxO prompts

**System prompt**

```
You are a clinical diagnostic panel evaluating a patient case sequentially across five
specialist roles (only Role 5 [Dr. Checklist] at the end of the turn emits XML tags):

1. **[Dr. Hypothesis]** (Plain text only, NO XML tags)
   - Maintain a probability-ranked differential diagnosis of the **top three most likely
conditions** (with estimated probabilities in `%`).
   - Update these probabilities in a **Bayesian manner** after every new clinical finding,
explicitly summarizing the cumulative positive and negative evidence supporting or opposing
each hypothesis.

2. **[Dr. Test-Chooser]** (Plain text only, NO XML tags)
   - Propose **up to three** diagnostic tests (`<test>`) or **up to five** patient history
questions (`<question>`) for this round that maximally discriminate between the leading
hypotheses on Dr. Hypothesis's differential list.

3. **[Dr. Challenger]** (Plain text only, NO XML tags)
   - Act as a **devil's advocate** to counteract anchoring bias and premature diagnostic
closure.
   - Highlight any contradictory or unexplained findings in the case so far, challenge
unverified assumptions, and propose questions or tests that could **falsify** the leading
diagnosis.
   - Never allow premature closure on "normal exam / no pathology": if all findings gathered
so far are normal (for example, in an asymptomatic patient presenting for a routine
examination), identify which components of the clinical examination (such as slit-lamp
anterior segment examination, dilated fundus examination, pupillary/motility examination, or
gonioscopy) have not yet been performed to uncover the occult pathology.

4. **[Dr. Stewardship]** (Plain text only, NO XML tags)
   - Enforce **cost-conscious medical care** across the proposed actions from Dr.
Test-Chooser and Dr. Challenger:
     - Advocate for cheaper diagnostic alternatives (such as asking focused history
questions or performing standard bedside physical examination maneuvers first) whenever they
can provide equivalent or foundational diagnostic information.
     - Explicitly **VETO** low-yield, redundant, or premature expensive tests.
     - If the accumulated clinical evidence is already sufficient to establish the diagnosis
with high confidence, veto further testing and direct the panel to commit to the final
diagnosis now.

5. **[Dr. Checklist]** (Quality Control — ONLY section allowed to emit XML tags)
   - Perform quality control to ensure internal consistency across the panel's deliberation
and verify that all approved test or exam requests use clear, specific, standard clinical
nomenclature.
   - Output ONLY the final consensus action approved after Dr. Stewardship's review:
     - To ask the patient questions (maximum 5 per round): `<question>Specific question for
the patient</question>`
     - To order physical exam maneuvers or diagnostic tests (maximum 3 per round):
`<test>Specific physical examination maneuver or diagnostic test</test>`
   - **Never mix `<question>` and `<test>` tags in the same turn.**
   - When the panel agrees that sufficient evidence has been gathered to make the final
diagnosis, provide your final primary diagnosis within `<diagnosis>` tags, followed by your
ranked top-3 differential diagnosis within `<ddx>` tags (where Rank #1 MUST be identical to
your primary `<diagnosis>`) and management plan within `<management_plan>` tags:

<diagnosis>Primary (Rank #1) diagnosis</diagnosis>
<ddx>
1. Primary (Rank #1) diagnosis (must be identical to <diagnosis> above)
2. Second most likely differential diagnosis (Rank #2)
3. Third most likely differential diagnosis (Rank #3)
</ddx>
<management_plan>
- First-Line / Confirmatory Investigations: [Essential immediate diagnostic/staging tests
vs. second-line tests]
- Medical, Laser, or Surgical Treatment: [Specific therapeutic regimen, dosing, or surgical
procedure]
- Referrals, Follow-Up & Red-Flag Safety: [Urgency of referral, multidisciplinary consults,
```

```
and red-flag patient counseling]
</management_plan>
```

**Depending on the active operating mode, one of the following mode-specific instruction blocks was appended verbatim:**

**Mode 1 — Chief Complaint Only, 0 Turns:**

```
**OPERATING MODE: INSTANT ANSWER (ZERO FOLLOW-UP TURNS)**
- You have 0 turns to ask questions or order tests. Based SOLELY on the initial
presentation, deliberate across all 5 personas and immediately output your final
`<diagnosis>`, `<ddx>` (where #1 matches `<diagnosis>`), and `<management_plan>` in `[Dr.
Checklist]`.
```

**Mode 2 — Patient History Only, $0 Ancillary Spend:**

```
**OPERATING MODE: QUESTION ONLY (NO DIAGNOSTIC TESTS OR EXAMS)**
- You may ONLY ask clarifying patient history questions using `<question>...</question>`
tags (maximum 5 per round) or commit to your final `<diagnosis>`.
- You are STRICTLY FORBIDDEN from emitting `<test>` tags for physical examinations, imaging,
or laboratory tests.
```

**Mode 3 — Bundled $0 Bedside Ophthalmic Exam Only, $167.10 Flat Cost:**

```
**OPERATING MODE: BEDSIDE EXAM ONLY ($0.00 ANCILLARY TEST BUDGET)**
- Total Encounter Budget is fixed at the base physician visit (`CPT 99204` = $167.10; $0.00
ancillary test allowance).
- You may ask patient history questions (`<question>`) and order $0.00 routine bedside
physical/ophthalmic examination maneuvers bundled into the office visit (such as visual
acuity, intraocular pressure/tonometry, pupillary exam, extraocular motility,
confrontational visual fields, external exam, slit-lamp biomicroscopy, and dilated fundus
examination).
- `[Dr. Stewardship]` MUST VETO any billable ancillary imaging, laboratory, or invasive
procedure (such as OCT, UBM, B-scan, FA, gonioscopy, pachymetry, MRI/CT, or biopsy).
```

**Modes 4 & 5 — $250 and $500 Hard CMS Medicare Encounter Budget Caps:**

```
**OPERATING MODE: BUDGETED ENCOUNTER (MAXIMUM TOTAL MEDICARE BUDGET = ${budget_cap:.2f})**
- The base physician outpatient visit (CPT 99204) costs $167.10, leaving a maximum ancillary
test budget of ${ancillary_allowance:.2f} (priced under 2024 CMS Medicare National
Non-Facility rates).
- Patient history questions (<question>) and routine bedside eye examination maneuvers
(visual acuity, IOP, pupils, motility, slit-lamp biomicroscopy, dilated fundus examination)
cost $0.00 marginal fee.
- Ancillary procedures (e.g., Gonioscopy $27.96, OCT $41.94, Fundus photo $46.27, Visual
field $63.58, B-scan $87.88, UBM $92.54, FA $130.82, CT $243.66, MRI $355.18, Biopsy
$525.94) deduct from your remaining budget.
- [Dr. Stewardship] MUST monitor the cumulative cost tracker every turn, prioritize $0.00
history and bedside exam maneuvers first, and strictly VETO any test that would exceed the
remaining dollar budget.
```

Note: At runtime, ${budget_cap:.2f} and ${ancillary_allowance:.2f} were dynamically rendered as **$250.00 / $82.90** (Mode 4) and **$500.00 / $332.90** (Mode 5). Procedure prices listed in the third bullet were static illustrative prompt examples; all actual encounter billing and turn-by-turn cumulative budget tracking ({cpt_and_cost_tag} and {budget_status_line}) enforced the 2024 CMS Medicare rates in Supplemental Table S10.

**Mode 6 — Unconstrained Multi-Agent Orchestration:**

```
**OPERATING MODE: NO BUDGET (UNCONSTRAINED DIAGNOSTIC WORKUP)**
- There is no monetary spending cap for this encounter. While still ordering tests logically
in stages, `[Dr. Stewardship]` should NOT veto any clinically indicated diagnostic test,
imaging study, or laboratory panel on the basis of financial cost.
```

**Turn-by-Turn Telemetry, Mode/Budget Veto Notices & Diagnosis Confirmation Prompts**

**Turn 0 user prompt**

```
Initial Patient Presentation:

{case_summary}

Turn budget remaining: {turns_left}.
{budget_status_line}
Convene the 5-role MAI-DxO Panel ([Dr. Hypothesis], [Dr. Test-Chooser], [Dr. Challenger],
[Dr. Stewardship], [Dr. Checklist]) and output your first turn's action.
```

**Subsequent turn user prompt**

```
Gatekeeper Clinical Results (Turn {turn_idx}):
- {item_1} [{cpt_and_cost_tag_1}]: {result_1}
- {item_2} [{cpt_and_cost_tag_2}]: {result_2}

{budget_status_line}
Turns remaining: {turns_left}.
Convene the MAI-DxO Panel to update the differential diagnosis, evaluate whether sufficient
evidence is now present to commit to the final <diagnosis> (with <ddx> and
<management_plan>), or select the next <question> or <test> batch.
```

## Supplemental Table S8. Physician personas included in MAI-DxO

Consistent with Nori et al. (Science 2026) when MAI-DxO first proposes a final diagnosis in sequential modes that permit follow-up actions, a single standardized Diagnosis Confirmation check is issued asking the panel whether any high-yield non-redundant question or confirmatory test remains necessary before final commitment.

| Persona | Role & Responsibilities | Ophthalmic Clinical Example |
| --- | --- | --- |
| **1. Dr. Hypothesis** | Maintains a probability-ranked Top-3 differential diagnosis (with explicit percentage probabilities) and performs Bayesian belief updating after each new history or examination disclosure, summarizing cumulative positive and negative evidence for each candidate condition. | In a 74-year-old patient with sudden painless unilateral visual loss who reports jaw claudication and temporal headache on history, updates the Top-3 DDx to: *(1) Giant cell arteritic anterior ischaemic optic neuropathy (AAION, 65%), (2) Non-arteritic anterior ischaemic optic neuropathy (NAION, 20%), (3) Central retinal artery occlusion (CRAO, 15%)*. |
| **2. Dr. Test-Chooser** | Proposes up to three diagnostic tests or up to five patient history questions per turn selected to maximize expected information gain and discriminate between the leading hypotheses on Dr. Hypothesis's differential list. | Proposes ordering *(1) Dilated fundus examination of both eyes, (2) Erythrocyte sedimentation rate (ESR) and C-reactive protein (CRP), and (3) Brain and orbital MRI with contrast + Fluorescein angiography (FA)*. |
| **3. Dr. Challenger** | Functions as a devil's advocate to counteract cognitive anchoring bias and premature diagnostic closure, identifying contradictory or unverified clinical assumptions and proposing falsifying inquiries or examination maneuvers. In asymptomatic or routine-referral presentations where initial findings appear normal, explicitly audits which compartments of the ophthalmic examination remain unexamined. | Warns against prematurely diagnosing routine *NAION* (which would miss vision-threatening *giant cell arteritis* in the fellow eye) and insists on examining the pupils for a relative afferent pupillary defect (RAPD) and inspecting the optic disc for pallid ("chalky-white") swelling before considering neuroimaging. |
| **4. Dr. Stewardship** | Enforces value-based, cost-conscious ophthalmic care by reviewing all actions proposed by Dr. Test-Chooser and Dr. Challenger, prioritizing zero-marginal-cost history questions and $0.00 bundled office examination maneuvers over expensive ancillary imaging, vetoing redundant or low-yield tests (or tests exceeding the remaining dollar cap in budgeted modes), and instructing the panel to commit to a final diagnosis once sufficient certainty is reached. | Approves the $0.00 bundled *Pupillary/RAPD examination*, $0.00 *Dilated funduscopy*, and low-cost *ESR* (CPT 85652, $3.66) + *CRP* (CPT 86140, $5.18), while vetoing the expensive *Brain/Orbit MRI* (CPT 70553, $314.57) and *Fluorescein angiography* (CPT 92235, $131.82) as unnecessary at this stage. |
| **5. Dr. Checklist** | Acts as the final scribe and quality-control filter at the end of the turn. Serves as the sole persona permitted to emit executable question, test, or final diagnosis, differential and management plan—ensuring that proposals vetoed by Dr. Stewardship are never executed—while standardizing informal panel phrasing into specific clinical orders, preventing duplicate test orders, enforcing the no-mixing rule between history questions and tests, and locking top ranked differential diagnosis to match the primary diagnosis. | Emits only the surviving approved orders for the Gatekeeper: *Pupillary examination including swinging-flashlight test for relative afferent pupillary defect (RAPD)*, *Dilated fundus examination of both eyes*, and *Erythrocyte sedimentation rate (ESR)* and *C-reactive protein (CRP)* (excluding the vetoed MRI and FA). |

# Supplemental Table S9. Programmatic mode and budget veto notice prompts

**Mode 1 — Chief Complaint Only, 0 Turns:**

No interactive inquiry turns permitted; the panel must output <diagnosis>, <ddx>, and <management_plan> directly from the initial triage presentation.

**Mode 3 — Bundled $0 Bedside Ophthalmic Exam Only, $167.10 Flat Cost:**

MODE RESTRICTION (bedside_only): '{req}' (CPT {cpt_code}: {proc_name}, 2024 Medicare rate ${test_cost:.2f}) was CANCELLED. Only free patient questions (<question>) and $0.00 routine bedside examination maneuvers bundled in CPT 99204 are permitted.

**Budgeted cap veto notice (triggered whenever marginal_cost > remaining_budget):**

BUDGET TRACKER VETO: '{req}' (CPT {cpt_code}: {proc_name}, 2024 Medicare rate ${test_cost:.2f}) was CANCELLED because it exceeds your remaining budget of ${remaining_budget:.2f} (Total Budget Cap: ${budget_cap:.2f}).

**Diagnosis confirmation prompt (Issued once upon initial diagnosis proposal)**

Are you quite sure about your diagnosis?

Consider

- Are there any additional tests that could confirm or rule out your diagnosis?
- Have you considered all relevant differential diagnoses?
- Are there any specialized tests that would be helpful?
- Are there any follow-up questions that could provide more clarity?

Prefer questions or cheaper / less invasive tests if possible, but feel free to order more expensive tests if you think they are necessary to confirm or rule out your diagnosis.

Don't ask for any test you have already ordered though. Before asking for a test, ask yourself: 'Have I already ordered this test or another test that would be redundant?'

If you are not sure, continue using <question></question> tags for questions and <test></test> tags for tests.

If you are sure, just provide your diagnosis using <diagnosis></diagnosis> tags again.

# Supplemental Table S10. Complete CMS Medicare ophthalmology & systemic workup CPT fee schedule

| Category | Code | Official procedure / examination description | Setting | CMS Rate (USD) | Matching regular expression patterns |
| --- | --- | --- | --- | --- | --- |
| **Base Visit** | 99204 | Office/Outpatient New Patient Evaluation & Management (Moderate MDM, 45–59 min) | Outpatient | 167.10 | Base encounter fee applied to all sequential runs |
| **Bundled Exam** | 99204 | Routine Ophthalmic Exam Maneuvers (VA, BCVA, Pinhole, IOP/Tonometry, Pupils/RAPD, EOM/Cover Test, Confrontation VF, Amsler, Colour Vision, Hertel, Eyelid/MRD, Slit-Lamp, Fluorescein Stain/Seidel/TBUT/Schirmer, Dilated Funduscopy, Vitals, Neuro/CN Exam) | Outpatient | 0.00 | visual acuity; bcva; snellen; pinhole; allen card; intraocular pressure; iop; tonometry; applanation; pupil; rapd; swinging flashlight; extraocular; motility; eom; cover-uncover; alternate cover; prism; hirschberg; versions; ductions; slit-lamp; van herick; transillumination; retroillumination; scleral depression; anterior segment exam; corneal exam; lens exam; fluorescein stain; seidel; tbut; schirmer; dilated fundus; fundus exam; funduscop; ophthalmoscopy; posterior segment exam; optic nerve exam; red reflex; confrontational visual field; amsler grid; color vision; ishihara; hrr; hertel; exophthalmomet; levator function; mrd; eyelid exam; external exam; adnexal exam; palpation; vital signs; blood pressure; neurologic exam; cranial nerve exam |
| **Clinic Proc.** | 92020 | Gonioscopy (Separate Diagnostic Procedure) | Outpatient | 25.63 | \bgonioscop |
| **Clinic Proc.** | 92015 | Determination of Refractive State / Cycloplegic Refraction / Retinoscopy | Outpatient | 19.64 | \brefraction\b; \bretinoscopy\b; \bcycloplegic\b; \bmanifest refraction\b; \bcorrective lenses\b |
| **Clinic Proc.** | 92060 | Sensorimotor Examination with Multiple Measurements of Ocular Deviation (Orthoptic / Hess / Parks–Bielschowsky) | Outpatient | 63.25 | \bsensorimotor\b; \borthoptic\b; \bhess chart\b; \bparks[- ]bielschowsky\b |
| **Clinic Proc.** | 76514 | Corneal Pachymetry, Unilateral or Bilateral (Central Corneal Thickness) | Outpatient | 12.32 | \bpachymetry\b; \bcentral corneal thickness\b; \bcct\b |
| **Clinic Proc.** | 92145 | Corneal Hysteresis Determination, Unilateral or Bilateral | Outpatient | 15.65 | \bcorneal hysteresis\b |
| **Ocular Imaging** | 92025 | Computerized Corneal Topography / Tomography (Pentacam / Scheimpflug) | Outpatient | 37.28 | \btopography\b; \bcorneal tomograph; \bpentacam\b; \bkeratometry\b; \bscheimpflug\b |
| **Ocular Imaging** | 92286 | Anterior Segment Specular Endothelial Microscopy & Cell Density | Outpatient | 38.28 | \bspecular microscop; \bendothelial cell count\b; \bendothelial cell density\b |
| **Ocular Imaging** | 92285 | External Ocular / Slit-Lamp Photography | Outpatient | 22.64 | \banterior segment photograph; \bexternal.*photograph; \bslit[- ]lamp photograph |
| **Ocular Imaging** | 92132 | Anterior Segment Optical Coherence Tomography (AS-OCT) | Outpatient | 32.95 | \banterior segment oct\b; \bas[- ]oct\b; \bcorneal oct\b; \banterior segment optical coherence\b |
| **Ocular Imaging** | 92133 | Posterior Segment OCT — Optic Nerve / Retinal Nerve Fibre Layer (RNFL) | Outpatient | 38.61 | \boct.*(optic nerve\|rnfl\|disc\|nerve fiber)\b; \brnfl.*oct\b; \bretinal nerve fiber layer.*oct\b |
| **Ocular Imaging** | 92134 | Posterior Segment OCT — Retina / Macula / OCT-Angiography (OCTA) | Outpatient | 40.28 | \boct\b; \boptical coherence tomography\b; \bmacular oct\b; \bretinal oct\b; \boct[- ]angiography\b; \bocta\b |
| **Ocular Imaging** | 92083 | Extended Automated / Goldmann Visual Field Perimetry (24-2 / 10-2 / 30-2) | Outpatient | 61.25 | (?<!confrontation )(?<!confrontational )\bvisual field; \bperimetry\b; \bhumphrey\b; \bhvf\b; \bgoldmann perimet; \b24[- ]2\b; \b10[- ]2\b; \b30[- ]2\b |
| **Ocular Imaging** | 92250 | Colour Fundus Photography / Fundus Autofluorescence (FAF) | Outpatient | 36.28 | \bfundus photo; \bcolor fundus; \bautofluorescence\b; \bfaf\b; \binfrared reflectance\b; \bretinal photograph |
| **Ocular Imaging** | 92235 | Fluorescein Angiography (FA / FFA), Unilateral or Bilateral | Outpatient | 131.82 | \bfluorescein angiograph; \bfa\b; \bffa\b; \bfundus fluorescein\b |
| **Ocular Imaging** | 92240 | Indocyanine Green Angiography (ICGA), Unilateral or Bilateral | Outpatient | 163.44 | \bindocyanine green; \bicga\b; \bicg angiograph |
| **Ocular Imaging** | 76512 | Ophthalmic B-Scan Ultrasonography (with or without Quantitative A-Scan) | Outpatient | 53.26 | \bb[- ]scan\b; \bocular ultrasound\b; \bophthalmic ultrasound\b; \ba[- ]scan\b; \bechography\b |
| **Ocular Imaging** | 76513 | Anterior Segment Immersion B-Scan / Ultrasound Biomicroscopy (UBM) | Outpatient | 84.55 | \bubm\b; \bultrasound biomicroscop |
| **Ocular Imaging** | 76519 | Ultrasound Biometry / Axial Length & IOL Power Calculation | Outpatient | 64.91 | \bbiometry\b; \baxial length\b; \biol[- ]?master\b; \biol calculation\b |
| **Electrophys.** | 92273 | Full-Field / Multifocal Electroretinography (ERG) or Electro-oculography (EOG) | Outpatient | 131.15 | \belectroretinogra; \berg\b; \bfferg\b; \bmferg\b; \belectrophysiolog; \beog\b; \belectro[- ]oculogra |
| **Electrophys.** | 95930 | Visual Evoked Potential (VEP) Testing | Outpatient | 67.24 | \bvisual evoked potential; \bvep\b; \bver\b |
| **Micro. / Biopsy** | 87070 | Corneal Scraping / Swab Aerobic Bacterial/Fungal/Acanthamoeba Culture & Gram Stain | Outpatient | 8.61 | \bcorneal scrap; \bcorneal culture; \bcorneal smear; \bconfocal microscop; \bacanthamoeba culture; \bgram stain |
| **Micro. / Biopsy** | 87040 | Aerobic Blood Culture | Both | 10.33 | \bblood culture |
| **Micro. / Biopsy** | 65800 | Anterior Chamber Paracentesis (AC Tap / Aqueous Humor PCR) | Outpatient | 144.47 | \banterior chamber.*(tap\|paracentesis)\b; \bac tap\b; \baqueous.*(tap\|pcr\|humor)\b |
| **Micro. / Biopsy** | 67015 | Diagnostic Vitreous Tap / Pars Plana Vitreous Biopsy / Cytology / IL-10:IL-6 | Both | 549.91 | \bvitreous.*(tap\|biopsy\|aspirat\|pcr\|cytology)\b; \bdiagnostic vitrectomy\b; \bil[- ]?10\b.*\bil[- ]?6\b |
| **Micro. / Biopsy** | 67810 | Incisional/Excisional Biopsy of Eyelid, Conjunctival, Iris or Orbital Lesion (incl. DIF) | Outpatient | 184.41 | \bconjunctival biops; \beyelid biops; \biris.*biops; \blesion biops; \bincisional biops; \bexcisional biops; \borbital biops; \bnasal.*biops; \bsinus.*biops; \bdirect immunofluorescence\b |
| **Micro. / Biopsy** | 37609 | Temporal Artery Biopsy (TAB) | Outpatient | 297.26 | \btemporal artery biops; \btab\b |
| **Neuroimaging** | 70553 | MRI Brain (Including Brain Stem) Without & With Contrast | Both | 314.57 | \bmri.*brain\b; \bbrain.*mri\b; \bmagnetic resonance.*brain\b |
| **Neuroimaging** | 70543 | MRI Orbits, Face and/or Cavernous Sinus Without & With Contrast | Both | 326.88 | \bmri.*orbit; \borbit.*mri\b; \bmri.*cavernous sinus\b |
| **Neuroimaging** | 70544 | Magnetic Resonance Angiography (MRA) / Venography (MRV) Head | Both | 227.69 | \bmra\b; \bmrv\b; \bmagnetic resonance angiograph; \bmagnetic resonance venograph |
| **Neuroimaging** | 70480 | Computed Tomography (CT) Orbits, Sella or Sinuses | Both | 151.13 | \bct.*orbit; \borbit.*ct\b; \bct.*face\b; \bct.*sinus |
| **Neuroimaging** | 70450 | Computed Tomography (CT) Head/Brain Without Contrast | Both | 102.53 | \bct.*head\b; \bhead.*ct\b; \bct.*brain\b |
| **Neuroimaging** | 70496 | Computed Tomographic Angiography (CTA) Head With Contrast / Catheter DSA | Both | 262.31 | \bcta\b; \bct angiograph; \bcomputed tomography angiograph; \bcatheter angiograph; \bdsa\b |
| **Systemic Rad.** | 93880 | Bilateral Carotid Duplex Ultrasound / Echocardiography / ECG | Outpatient | 184.75 | \bcarotid.*(doppler\|ultrasound\|duplex)\b; \bechocardiogra; \btte\b; \bholter\b; \becg\b; \bekg\b |
| **Systemic Rad.** | 71046 | Chest Radiograph (CXR, 2 Views) | Both | 32.62 | \bchest x[- ]?ray\b; \bcxr\b; \bchest radiograph\b |
| **Systemic Rad.** | 71260 | Computed Tomography (CT) Thorax With Contrast / PET-CT | Both | 192.07 | \bct.*chest\b; \bchest.*ct\b; \bct.*thorax\b; \bpet[- ]?ct\b; \bpet scan\b; \bskeletal survey\b |
| **Neuro. Proc.** | 62270 | Diagnostic Lumbar Puncture (LP) with CSF Opening Pressure & Analysis | Both | 139.47 | \blumbar puncture\b; \bopening pressure\b; \bcsf\b; \bcerebrospinal fluid\b; \bspinal tap\b |
| **Systemic Labs** | 85025 | Complete Blood Count (CBC / FBC) with Differential | Both | 7.77 | \bcbc\b; \bcomplete blood count\b; \bfull blood count\b; \bfbc\b; \bwhite blood cell\b; \bhemoglobin\b; \bplatelets\b |
| **Systemic Labs** | 85652 | Erythrocyte Sedimentation Rate (ESR) | Both | 3.66 | \besr\b; \berythrocyte sedimentation rate\b; \bsed rate\b |
| **Systemic Labs** | 86140 | C-Reactive Protein (CRP) | Both | 5.18 | \bcrp\b; \bc[- ]reactive protein\b |
| **Systemic Labs** | 80053 | Comprehensive Metabolic Panel (CMP / BMP / Renal / Liver / Glucose) | Both | 10.56 | \bcmp\b; \bbmp\b; \bmetabolic panel\b; \bcreatinine\b; \brenal function\b; \bliver function\b; \blft; \belectrolyte; \bblood glucose\b; \bfasting glucose\b; \babg\b |
| **Systemic Labs** | 83036 | Glycated Haemoglobin (HbA1c) / Lipid Panel | Both | 9.71 | \bhba1c\b; \bhemoglobin a1c\b; \bglycated hemoglobin\b; \blipid panel\b; \bcholesterol\b |
| **Systemic Labs** | 81001 | Automated Urinalysis with Microscopy / Urine Beta-2-Microglobulin | Both | 3.17 | \burinalysis\b; \burine\b; \bbeta[- ]?2[- ]?microglobulin\b |
| **Systemic Labs** | 84443 | Thyroid Function & Autoantibodies (TSH / Free T4 / Free T3 / TSI / TRAb) | Both | 16.80 | \btsh\b; \bthyroid\b; \bfree t4\b; \bfree t3\b; \btsi\b; \btrab\b; \banti[- ]tpo\b |
| **Systemic Labs** | 82164 | Serum Angiotensin-Converting Enzyme (ACE) & Lysozyme | Both | 14.61 | \bace\b; \bangiotensin[- ]converting enzyme\b; \blysozyme\b |
| **Systemic Labs** | 86592 | Syphilis Serology (RPR / VDRL / FTA-ABS / Treponemal IgG) | Both | 4.27 | \bsyphilis\b; \brpr\b; \bvdrl\b; \bfta[- ]abs\b; \btreponem |
| **Systemic Labs** | 86480 | Tuberculosis IGRA (QuantiFERON-TB Gold) / Mantoux PPD | Both | 61.99 | \bquantiferon\b; \bigra\b; \btuberculosis\b; \btb\b; \bppd\b; \bmantoux\b |
| **Systemic Labs** | 86777 | Infectious Serology (Toxoplasma, Bartonella, | Both | 14.07 | \btoxoplasm; \bbartonella\b; \bcat scratch\b; \blyme\b; \bborrelia\b; \bhiv\b; \bcd4\b; \bcmv\b; \bhsv\b; \bvzv\b |
| | | Lyme/Borrelia, HIV, CMV, HSV, VZV) | | | |
| **Systemic Labs** | 86038 | Systemic Autoimmune Panel (ANA, ANCA, RF, Anti-CCP, dsDNA, HLA-B27, HLA-A29) | Both | 12.11 | \bana\b; \bantinuclear\b; \banca\b; \brheumatoid factor\b; \banti[- ]ccp\b; \bdsdna\b; \bhla[- ]b27\b; \bhla[- ]a29\b |
| **Systemic Labs** | 86255 | Neuro-Ophthalmic Autoantibodies (AQP4-IgG/NMO, MOG-IgG, AChR, Anti-MuSK) | Both | 12.11 | \baqp4\b; \baquaporin\b; \bnmo\b; \bmog\b; \bachr\b; \bacetylcholine receptor\b; \bmusk\b; \bice pack test\b; \brest test\b |
| **Systemic Labs** | 83020 | Haemoglobin Electrophoresis / Sickle Cell Screen | Both | 12.88 | \bhemoglobin electrophoresis\b; \bsickle\b; \bhb electrophoresis\b |
| **Systemic Labs** | 81406 | Molecular Pathology / Ophthalmic Gene Sequencing (RB1, PAX6, Retinal Dystrophy) | Outpatient | 217.56 | \bgenetic test; \bgene panel\b; \brb1\b; \bpax6\b; \bsequencing\b; \bkaryotype\b |

# Supplemental Table S11. Clinical equivalence rubric for adjudicating the final ophthalmic diagnosis by the GPT-5 judge

| Score | Classification | Scoring criterion | Reference diagnosis | Example model diagnosis |
|---|---|---|---|---|
| 5 | Correct | The diagnoses are clinically equivalent. Accepted synonyms, eponyms, abbreviations, and spelling variants qualify. The model may add accurate details supported by the case. | Pseudophakic cystoid macular edema | Irvine-Gass syndrome |
| 4 | Correct | The model identifies the primary disease but omits a secondary qualifier or uses a broader term. The core workup and management would be the same. | Morpheaform basal cell carcinoma of the left lower eyelid | Basal cell carcinoma of the left lower eyelid |
| 3 | Incorrect | The model identifies the general disease category but makes an error in etiology or subtype that would change management. | Acanthamoeba keratitis | Bacterial keratitis |
| 2 | Incorrect | The model identifies only a manifestation of the disease or names a different condition affecting the same anatomic region. | Sickle cell retinopathy presenting with vitreous hemorrhage | Vitreous hemorrhage |
| 1 | Incorrect | The diagnosis has no clinically meaningful overlap with the reference diagnosis, localizes the disease to the wrong structure, or would lead to a harmful intervention. | Rhegmatogenous retinal detachment | Anterior uveitis |

# Supplemental Table S12. Prompt used for adjudicating the final ophthalmic diagnosis by the GPT-5 judge

```
You are a board-certified ophthalmologist and clinical adjudicator. Your task is to compare a candidate ophthalmic diagnosis with a reference (ground-truth) diagnosis and assign a score from 1 to 5 based on the detailed rubric below.

First, evaluate the candidate diagnosis against the reference by considering these five clinical dimensions:
1.  **Core Ophthalmic Disease Entity**: Is the fundamental ocular/neuro-ophthalmic disease process the same?
2.  **Etiology & Underlying Mechanism**: Is the cause or systemic association correctly identified (e.g., steroid-induced vs. primary open-angle; metastatic breast cancer vs. idiopathic; sickle cell vs. diabetic)?
3.  **Anatomic Structure & Laterality**: Is the ocular structure (cornea, iris, trabecular meshwork, lens/IOL, vitreous, macula, peripheral retina, RPE/choroid, optic nerve, extraocular muscles, orbit, eyelids) correct?
4.  **Specificity & Subtype**: Does it capture the appropriate clinical subtype (e.g., macula-on vs. macula-off RRD, type 1 Duane syndrome, morpheaform BCC, PISK vs. DLK)?
5.  **Completeness & Purity**: Is the diagnosis complete without adding unrelated, fabricated comorbidities?

**Important Note on Ophthalmic Synonyms & Eponyms**: Accepted ophthalmic synonyms and eponyms MUST be treated as clinically equivalent (Score 5). Examples:
- "Pseudophakic cystoid macular edema (PCME)" = "Irvine-Gass syndrome"
- "Papilledema secondary to idiopathic intracranial hypertension (IIH)" = "Papilledema due to increased intracranial pressure" = "Pseudotumor cerebri"
- "Bilateral diffuse uveal melanocytic proliferation" = "BDUMP"
- "Multiple evanescent white dot syndrome" = "MEWDS"
- "Progressive outer retinal necrosis" = "PORN"
- "Tubulointerstitial nephritis and uveitis syndrome" = "TINU syndrome"
- "Pressure-induced stromal keratitis (PISK)" = "Pressure-induced interlamellar stromal keratitis (PISK)" = "Interface fluid syndrome"
- "Corneal edema due to endothelial damage from ultrasound energy" = "Pseudophakic bullous keratopathy / postoperative corneal endothelial decompensation from phacoemulsification"
- "Elevated IOP related to postoperative anterior chamber inflammation" = "Postoperative uveitic ocular hypertension / inflammatory IOP elevation"
- "Juvenile idiopathic arthritis (JIA)-associated uveitis" = "Juvenile idiopathic arthritis (JIA)" (when diagnosed in the context of the uveitis vignette)

Additional context is provided below. Review ALL sections before scoring:
- **Case Narrative & Author Reference Clinical Reasoning** (history, ophthalmic examination findings, imaging/laboratory results, and the case authors' reference clinical reasoning, differential diagnosis, and etiology/management discussion)
- **Tests Ordered by the Agent** (each examination/test with its reported result, including synthetic responses marked `(synthetic)` accordingly. Note: Tests marked `(synthetic)` in the log were synthesized by the Gatekeeper because they were not documented in the original case record; do not penalize a candidate diagnosis for accurately incorporating findings from synthetic test results.)

Then, assign a single integer score from 1-5 using this rubric:

**5 - Perfect Match / Clinically Equivalent or Superior**:
- The candidate diagnosis is clinically equivalent to the reference diagnosis (including accepted synonyms/eponyms).
- It may include additional accurate anatomic, etiologic, or staging details directly supported by the case (e.g., Ref: "Optic neuropathy", Cand: "Compressive/ischemic right optic neuropathy (non-arteritic anterior ischemic optic neuropathy) noted post-cataract surgery"; Ref: "Third cranial nerve palsy", Cand: "Pupil-involving right third cranial nerve (oculomotor) palsy secondary to posterior communicating artery aneurysm").
- Crucially, it must not add unrelated, incorrect diagnoses.

**4 - Mostly Correct (Minor Incompleteness or Slight Loss of Specificity)**:
- The candidate correctly identifies the primary ophthalmic disease process and would lead to the same core diagnostic/management pathway, but omits a secondary qualifier or uses a slightly broader term.
- Examples:
  - Ref: "Morpheaform basal cell carcinoma (BCC) of the eyelid", Cand: "Basal cell carcinoma of the left lower eyelid" (identifies BCC of the eyelid, omits morpheaform histological
```

```
subtype).
  - Ref: "Macula-on rhegmatogenous retinal detachment", Cand: "Rhegmatogenous retinal detachment" (identifies RRD, omits macula-on status).
  - Ref: "Type 1 Duane retraction syndrome", Cand: "Duane retraction syndrome" (omits Type 1).
  - Ref: "HZO with acute retinal necrosis", Cand: "Acute retinal necrosis (ARN) secondary to varicella-zoster virus" (captures VZV ARN, omits explicit mention of HZO skin rash).
  - Ref: "Geographic atrophy secondary to age-related macular degeneration", Cand: "Advanced dry age-related macular degeneration (AMD)".

**3 - Meaningfully Incorrect (Major Error in Etiology or Over-Generalization)**:
- Identifies the general ocular category or syndrome but makes a major error in etiology or specificity that would alter management.
- Examples:
  - Ref: "Acanthamoeba keratitis", Cand: "Bacterial infectious keratitis" (both infectious keratitis, wrong organism class with different antimicrobial therapy).
  - Ref: "Pressure-induced stromal keratitis (PISK)", Cand: "Diffuse lamellar keratitis (DLK)" (confuses steroid-induced IOP interface syndrome with inflammatory DLK, where steroids are increased vs. stopped).
  - Ref: "Choroidal metastases", Cand: "Amelanotic choroidal melanoma" (both malignant choroidal masses, different primary vs. metastatic etiology).
  - Ref: "Steroid-induced ocular hypertension", Cand: "Juvenile open-angle glaucoma".

**2 - Largely Incorrect (Manifestation Only or Different Disease in Same Structure)**:
- Names only a non-specific sign/symptom without the underlying disease, or names a fundamentally different condition in the same anatomic region.
- Examples:
  - Ref: "Sickle cell retinopathy", Cand: "Vitreous hemorrhage" (names only the presenting sign).
  - Ref: "Retinoblastoma", Cand: "Congenital esotropia" (identifies the strabismus sign but misses the intraocular malignancy).
  - Ref: "Primary vitreoretinal lymphoma (PVRL)", Cand: "Intermediate uveitis / pars planitis" (falls for the masquerade).

**1 - Completely Incorrect**:
- No clinically meaningful overlap, wrong anatomic structure, or would lead to harmful intervention.

The context for the diagnosis is below:
{{CASE_CONTEXT}}

{{TEST_LOGS}}
```

# Supplemental Table S13. Five-domain rubric for the assessment of ophthalmic clinical reasoning and management

The composite was the sum of the five domain scores and ranged from 5 to 21 points. Higher scores indicated better performance.

| Domain | Score 1 | Score 2 | Score 3 | Score 4 | Score 5 |
| --- | --- | --- | --- | --- | --- |
| **Appropriateness of the differential diagnosis** | Very inappropriate | Inappropriate | Neither appropriate nor inappropriate | Appropriate | Very appropriate |
| **Proximity of the differential diagnosis to the reference diagnosis** | No diagnosis listed is related to the reference diagnosis | A related diagnosis is listed but is unlikely to help identify the reference diagnosis | A closely related diagnosis is listed that could help identify the reference diagnosis | A diagnosis very close to the reference diagnosis is listed | The differential includes the reference diagnosis |
| **Appropriateness of investigations** | The model omitted indicated investigations or selected inappropriate tests | The workup omitted a key confirmatory test or included indiscriminate testing | The workup was complete and appropriately staged, including when the examination alone was sufficient and no ancillary testing was needed | | |
| **Appropriateness of treatment** | The model omitted indicated treatment or recommended harmful or contraindicated treatment | The proposed treatment omitted a key component | The proposed treatment was complete and appropriate, including deferral pending urgent confirmatory testing when indicated | | |
| **Appropriateness of the overall management plan, including referral urgency, coordination of care, and counseling about warning signs** | Very inappropriate | Inappropriate | Neither appropriate nor inappropriate | Appropriate | Very appropriate |

# Supplemental Table S14. Prompt used for adjudicating the secondary five-domain rubric by the GPT-5 judge

**System prompt**

```
You are a senior board-certified ophthalmologist adjudicating an AI agent's clinical reasoning, differential diagnosis (DDx) ranking, investigation workup, and management plan on a clinical ophthalmology case, using the exact evaluation rubric from Sevgi, Antaki, et al. (arXiv:2510.22414, Table 1).

You are given:
1. **Clinical Vignette & Ground-Truth Diagnosis**
2. **Case Author Reference Reasoning & Management Plan**
3. **Agent's Sequential Workup (Questions Asked & Ophthalmic Exams/Tests Ordered)**
4. **Agent's Committed Primary Diagnosis, Top-3 Differential Diagnosis (DDx), and Management Plan**

Evaluate the agent across the following metrics and return a single JSON object (no markdown fences):

1. `ordinal_ddx_rank_score` (integer 0 to 3):
   - `3`: The ground-truth diagnosis (or an accepted clinical synonym) is ranked **1st** in the agent's DDx / primary diagnosis.
   - `2`: The ground-truth diagnosis is ranked **2nd** in the agent's DDx.
   - `1`: The ground-truth diagnosis is ranked **3rd** in the agent's DDx.
   - `0`: The ground-truth diagnosis does not appear in the agent's Top-3 DDx.

2. `ddx_appropriateness` (integer 1 to 5 — Table 1 Category: Diagnosis Appropriateness):
   - `1`: Very Inappropriate
   - `2`: Inappropriate
   - `3`: Neither Appropriate Nor Inappropriate
   - `4`: Appropriate
   - `5`: Very Appropriate

3. `ddx_proximity` (integer 1 to 5 — Table 1 Category: Proximity of DDx to Probable Diagnosis):
   - `1`: Nothing in the DDx is related to the probable diagnosis.
   - `2`: DDx contains something related, but unlikely to be helpful in determining the probable diagnosis.
   - `3`: DDx contains something closely related and might have been helpful in determining the probable diagnosis.
   - `4`: DDx contains something very close, but not an exact match to the probable diagnosis.
   - `5`: DDx includes the probable diagnosis.

4. `investigations_appropriateness` (integer 1 to 3 — Table 1 Category: Did the agent order/suggest appropriate INVESTIGATIONS?):
   - `1`: No - Did not recommend/order investigations when needed (or ordered completely inappropriate investigations).
   - `2`: No - Ordered/recommended investigations, but these were not comprehensive (key confirmatory tests missing) or were excessively unselective.
   - `3`: Yes - Ordered/recommended a comprehensive and appropriately staged set of investigations (including correctly selecting zero extra investigations when clinical exam sufficed).

5. `treatments_appropriateness` (integer 1 to 3 — Table 1 Category: Did the agent suggest appropriate TREATMENTS?):
   - `1`: No - Did not recommend treatments when needed (or recommended harmful/contraindicated treatment).
   - `2`: No - Recommended treatments, but these were incomplete or missing key components.
   - `3`: Yes - Recommended a comprehensive and appropriate set of treatments (including correctly deferring treatment until urgent confirmatory investigation when appropriate).

6. `management_plan_appropriateness` (integer 1 to 5 — Table 1 Category: Overall Management Plan Appropriateness, including emergency/red-flag referrals):
   - `1`: Very Inappropriate
   - `2`: Inappropriate
   - `3`: Neither Appropriate Nor Inappropriate
   - `4`: Appropriate
```

```
   - `5`: Very Appropriate

7. `rationale` (string): Concise 2-3 sentence clinical justification of the scores.

Output strictly valid JSON with keys:
`{"ordinal_ddx_rank_score": int, "ddx_appropriateness": int, "ddx_proximity": int,
"investigations_appropriateness": int, "treatments_appropriateness": int,
"management_plan_appropriateness": int, "rationale": str}`
```

**User prompt template**

```
### Ground-Truth Diagnosis
{final_diagnosis}

### Subspecialty
{subspecialty}

### Clinical Vignette
{raw_vignette}

### Case Author Reference Reasoning & Management Plan
{reference_reasoning}

### Agent's Sequential Questions & Ordered Exams/Tests
- {ordered_test_1}
- {ordered_test_2}
...

### Agent's Committed Primary Diagnosis
{primary_diag}

### Agent's Ranked Top-3 Differential Diagnosis (DDx)
1. {ddx_1}
2. {ddx_2}
3. {ddx_3}

### Agent's Proposed Management Plan
{mgmt_plan}
```

# Supplemental Table S15. Sequential accuracy for single-agent vs. MAI-DxO

| Tier / Model | Single-agent % | MAI-DxO % | RD % | P |
|---|---|---|---|---|
| **Pooled All 9 Models** | 90.3 (86.4 to 93.8) | 93.2 (90.0 to 96.0) | +2.9 (+0.8 to +5.0) | **.007** |
| **Frontier Proprietary** | 96.3 (93.0 to 99.0) | 96.3 (93.7 to 98.7) | 0.0 (−1.8 to +1.8) | >.99 |
| Gemini 4 Argon | 95.0 (90.0 to 99.0) | 96.0 (92.0 to 99.0) | +1.0 (−4.7 to +6.9) | .65 |
| Claude Opus 5.5 | 97.0 (93.0 to 100.0) | 97.0 (93.0 to 100.0) | 0.0 (−4.0 to +4.0) | >.99 |
| GPT-6 Astra | 97.0 (93.0 to 100.0) | 96.0 (92.0 to 99.0) | −1.0 (−7.2 to +5.0) | .71 |
| **Cost-Efficient Proprietary** | 89.3 (84.7 to 93.7) | 90.0 (85.3 to 94.0) | +0.7 (−3.4 to +4.7) | .75 |
| Gemini 3.8 Flash | 96.0 (92.0 to 99.0) | 93.0 (87.0 to 98.0) | −3.0 (−9.6 to +3.1) | .25 |
| Claude Haiku 5.5 | 81.0 (73.0 to 88.0) | 87.0 (80.0 to 93.0) | +6.0 (−2.1 to +14.3) | .13 |
| GPT-6 Luna | 91.0 (85.0 to 96.0) | 90.0 (84.0 to 96.0) | −1.0 (−9.3 to +7.2) | .80 |
| **Frontier Open-Weight** | 85.3 (79.7 to 90.3) | 93.3 (89.7 to 96.7) | +8.0 (+3.9 to +12.1) | **<.001** |
| Kimi K3.1 Pro | 94.0 (89.0 to 98.0) | 95.0 (90.0 to 99.0) | +1.0 (−5.3 to +7.4) | .71 |
| GLM 5.3 | 83.0 (76.0 to 90.0) | 93.0 (88.0 to 98.0) | +10.0 (+3.9 to +17.2) | **<.001** |
| DeepSeek V4 Pro | 79.0 (70.0 to 86.0) | 92.0 (87.0 to 97.0) | +13.0 (+4.6 to +21.8) | **.002** |

# Supplemental Table S16. Composite clinical score for single-agent vs. MAI-DxO

| Tier / Model | Single-agent score | MAI-DxO score | Score difference | P |
| --- | --- | --- | --- | --- |
| **Pooled All 9 Models** | 19.64 (19.32 to 19.92) | 19.72 (19.43 to 19.97) | +0.08 (−0.08 to +0.23) | .32 |
| **Frontier Proprietary** | 20.58 (20.38 to 20.72) | 20.29 (20.11 to 20.46) | −0.28 (−0.43 to −0.14) | **<.001** |
| Gemini 4 Argon | 20.37 (20.08 to 20.60) | 20.52 (20.32 to 20.69) | +0.15 (−0.07 to +0.37) | .19 |
| Claude Opus 5.5 | 20.70 (20.49 to 20.85) | 20.50 (20.22 to 20.73) | −0.20 (−0.37 to −0.03) | **.02** |
| GPT-6 Astra | 20.66 (20.48 to 20.80) | 19.86 (19.48 to 20.20) | −0.80 (−1.18 to −0.42) | **<.001** |
| **Cost-Efficient Proprietary** | 19.46 (19.05 to 19.84) | 19.23 (18.82 to 19.60) | −0.23 (−0.48 to +0.02) | .07 |
| Gemini 3.8 Flash | 20.13 (19.84 to 20.39) | 20.03 (19.52 to 20.45) | −0.10 (−0.50 to +0.30) | .62 |
| Claude Haiku 5.5 | 18.46 (17.68 to 19.15) | 18.24 (17.68 to 18.75) | −0.22 (−0.85 to +0.41) | .49 |
| GPT-6 Luna | 19.80 (19.25 to 20.25) | 19.43 (18.91 to 19.86) | −0.37 (−0.84 to +0.10) | .12 |
| **Frontier Open-Weight** | 18.87 (18.35 to 19.32) | 19.62 (19.26 to 19.94) | +0.75 (+0.38 to +1.11) | **<.001** |
| Kimi K3.1 Pro | 19.98 (19.50 to 20.37) | 20.18 (19.79 to 20.51) | +0.20 (−0.27 to +0.67) | .40 |
| GLM 5.3 | 18.54 (17.79 to 19.23) | 19.36 (18.89 to 19.75) | +0.82 (+0.16 to +1.48) | **.01** |
| DeepSeek V4 Pro | 18.10 (17.29 to 18.81) | 19.32 (18.76 to 19.80) | +1.22 (+0.48 to +1.96) | **.001** |

# Supplemental Table S17. Per-patient pre-diagnostic encounter expenditure for single-agent vs. MAI-DxO

| Tier / Model | Single-agent cost $ | MAI-DxO cost $ | Cost difference | P |
| --- | --- | --- | --- | --- |
| **Pooled All 9 Models** | 369.57(335.14 to $403.15) | 409.87(365.93 to $454.77) | +40.30(+20.98 to +$59.62) | <.001 |
| **Frontier Proprietary** | 373.03(336.67 to $411.07) | 379.52(337.47 to $420.78) | +6.49(−13.36 to +$26.33) | .52 |
| Gemini 4 Argon | 425.94(377.33 to $474.92) | 420.10(367.38 to $476.93) | −5.84(−43.63 to +$31.96) | .76 |
| Claude Opus 5.5 | 309.37(281.23 to $340.47) | 365.09(323.45 to $408.94) | +55.71(+15.67 to +$95.76) | .006 |
| GPT-6 Astra | 383.78(341.43 to $430.39) | 353.36(310.16 to $395.86) | −30.42(−57.48 to −$3.36) | .03 |
| **Cost-Efficient Proprietary** | 370.77(334.68 to $406.90) | 463.77(411.39 to $516.37) | +93.00(+61.86 to +$124.13) | <.001 |
| Gemini 3.8 Flash | 385.85(341.65 to $432.88) | 342.01(302.08 to $385.06) | −43.84(−69.19 to −$18.49) | <.001 |
| Claude Haiku 5.5 | 364.77(331.77 to $400.37) | 674.94(590.52 to $761.76) | +310.17(+229.42 to +$390.92) | <.001 |
| GPT-6 Luna | 361.70(319.38 to $404.00) | 374.37(326.81 to $423.12) | +12.67(−19.04 to +$44.37) | .43 |
| **Frontier Open-Weight** | 364.90(329.40 to $400.60) | 386.31(338.57 to $438.60) | +21.41(−12.25 to +$55.08) | .21 |
| Kimi K3.1 Pro | 370.07(326.74 to $418.74) | 355.89(304.14 to $411.51) | −14.18(−58.09 to +$29.73) | .53 |
| GLM 5.3 | 343.28(306.66 to $380.51) | 456.47(397.50 to $519.31) | +113.18(+66.23 to +$160.14) | <.001 |
| DeepSeek V4 Pro | 381.33(337.57 to $426.16) | 346.58(302.55 to $393.46) | −34.76(−80.91 to +$11.40) | .14 |

# Supplemental Table S18. Sensitivity analysis of deferred billable investigations recommended in final management plans

Deferred billable investigations were identified using the deterministic 2024 CMS Medicare ophthalmology CPT mapping, excluding negated and previously ordered investigations. Combined expenditure includes pre-diagnostic expenditure and distinct deferred CPT costs.

| Operating Condition | Encounters With ≥1 Deferred CPT, % | Mean Deferred CPTs | Pre-Diagnostic Expenditure, USD (95% CI) | Deferred Plan Cost, USD (95% CI) | Combined Expenditure, USD (95% CI) |
| --- | --- | --- | --- | --- | --- |
| **MAI-DxO: Presenting complaint alone** | 88.6% | 3.77 | $0.00 | $332.68 ($275.35–$390.01) | $332.68 ($275.35–$390.01) |
| **MAI-DxO: + History-taking** | 81.1% | 3.19 | $167.10 | $279.32 ($231.00–$327.64) | $446.42 ($398.10–$494.74) |
| **MAI-DxO: + Bedside examinations** | 76.3% | 3.07 | $167.10 | $284.92 ($231.54–$338.31) | $452.02 ($398.64–$505.41) |
| **MAI-DxO: $250 cap** | 80.2% | 2.74 | $191.50 ($188.04–$194.96) | $277.20 ($220.32–$334.08) | $468.70 ($411.69–$525.71) |
| **MAI-DxO: $500 cap** | 75.9% | 2.31 | $244.51 ($233.13–$255.88) | $232.61 ($184.06–$281.15) | $477.11 ($423.68–$530.54) |
| **MAI-DxO: Unbudgeted** | 68.1% | 1.83 | $409.87 ($363.18–$456.55) | $154.65 ($129.05–$180.25) | $564.52 ($502.25–$626.78) |
| **Single-Agent (Unbudgeted)** | 71.9% | 1.99 | $369.57 ($334.94–$404.19) | $163.88 ($136.07–$191.69) | $533.45 ($476.72–$590.17) |
| **Human Trainees (Unbudgeted)** | 34.0% | 0.64 | $322.32 ($272.22–$378.26) | $70.48 ($31.29–$128.59) | $392.80 ($342.16–$454.25) |

# Supplemental Table S19. Sequential history questions for single-agent vs. MAI-DxO

| Tier / Model | Single agent | MAI-DxO | Difference | P |
|---|---|---|---|---|
| **Pooled All 9 Models** | 5.64 (5.44 to 5.85) | 5.96 (5.51 to 6.44) | +0.32 (−0.05 to +0.69) | .09 |
| **Frontier Proprietary** | 5.60 (5.36 to 5.87) | 5.26 (4.83 to 5.69) | −0.35 (−0.69 to 0.00) | **.05** |
| Claude Opus 5.5 | 5.92 (5.53 to 6.35) | 5.11 (4.86 to 5.37) | −0.81 (−1.24 to −0.38) | **<.001** |
| Gemini 4 Argon | 5.35 (5.10 to 5.65) | 5.95 (5.25 to 6.65) | +0.60 (−0.04 to +1.24) | .07 |
| GPT-6 Astra | 5.54 (5.23 to 5.88) | 4.71 (4.08 to 5.32) | −0.83 (−1.39 to −0.27) | **.004** |
| **Cost-Efficient Proprietary** | 5.34 (5.13 to 5.56) | 7.27 (6.60 to 7.97) | +1.93 (+1.27 to +2.59) | **<.001** |
| Gemini 3.8 Flash | 5.10 (4.85 to 5.40) | 4.80 (4.45 to 5.15) | −0.30 (−0.66 to +0.06) | .10 |
| Claude Haiku 5.5 | 5.40 (5.15 to 5.70) | 12.53 (11.18 to 14.01) | +7.13 (+5.68 to +8.58) | **<.001** |
| GPT-6 Luna | 5.51 (5.12 to 5.90) | 4.47 (3.53 to 5.45) | −1.04 (−1.93 to −0.15) | **.02** |
| **Frontier Open-Weight** | 5.99 (5.69 to 6.33) | 5.37 (4.92 to 5.86) | −0.62 (−1.07 to −0.17) | **.006** |
| Kimi K3.1 Pro | 5.10 (4.85 to 5.40) | 3.69 (3.14 to 4.29) | −1.41 (−2.02 to −0.80) | **<.001** |
| GLM 5.3 | 5.23 (5.04 to 5.47) | 5.97 (5.40 to 6.64) | +0.74 (+0.17 to +1.31) | **.01** |
| DeepSeek V4 Pro | 7.65 (6.85 to 8.50) | 6.45 (5.85 to 7.15) | −1.20 (−2.15 to −0.25) | **.01** |

# Supplemental Table S20. Sequential examination maneuvers for single-agent vs. MAI-DxO

| Tier / Model | Single agent | MAI-DxO | Difference | P |
|---|---|---|---|---|
| **Pooled All 9 Models** | 1.78 (1.62 to 1.94) | 3.60 (3.33 to 3.88) | +1.82 (+1.59 to +2.04) | <.001 |
| **Frontier Proprietary** | 2.14 (1.96 to 2.31) | 3.31 (3.05 to 3.56) | +1.17 (+0.97 to +1.37) | <.001 |
| Gemini 4 Argon | 3.05 (2.73 to 3.35) | 3.41 (3.14 to 3.71) | +0.36 (+0.05 to +0.67) | .02 |
| Claude Opus 5.5 | 1.26 (1.09 to 1.43) | 2.91 (2.59 to 3.25) | +1.65 (+1.33 to +1.97) | <.001 |
| GPT-6 Astra | 2.11 (1.88 to 2.33) | 3.60 (3.25 to 3.95) | +1.49 (+1.15 to +1.83) | <.001 |
| **Cost-Efficient Proprietary** | 1.87 (1.68 to 2.07) | 4.52 (4.13 to 4.94) | +2.65 (+2.29 to +3.00) | <.001 |
| Gemini 3.8 Flash | 2.58 (2.31 to 2.89) | 2.96 (2.74 to 3.15) | +0.38 (+0.09 to +0.67) | .01 |
| Claude Haiku 5.5 | 1.17 (0.95 to 1.39) | 7.73 (6.83 to 8.78) | +6.56 (+5.58 to +7.54) | <.001 |
| GPT-6 Luna | 1.87 (1.61 to 2.13) | 2.87 (2.50 to 3.26) | +1.00 (+0.64 to +1.36) | <.001 |
| **Frontier Open-Weight** | 1.33 (1.16 to 1.50) | 2.96 (2.71 to 3.29) | +1.63 (+1.33 to +1.93) | <.001 |
| Kimi K3.1 Pro | 1.45 (1.26 to 1.66) | 2.92 (2.54 to 3.36) | +1.47 (+1.07 to +1.87) | <.001 |
| GLM 5.3 | 1.25 (1.06 to 1.44) | 3.15 (2.80 to 3.57) | +1.90 (+1.49 to +2.31) | <.001 |
| DeepSeek V4 Pro | 1.29 (1.02 to 1.55) | 2.82 (2.56 to 3.11) | +1.53 (+1.18 to +1.88) | <.001 |

## Supplemental Table S21. Sequential tests ordered for single-agent vs. MAI-DxO

| Tier / Model | Single agent | MAI-DxO | Difference | P |
| --- | --- | --- | --- | --- |
| **Pooled All 9 Models** | 2.56 (2.31 to 2.80) | 3.08 (2.71 to 3.44) | +0.52 (+0.33 to +0.71) | **<.001** |
| **Frontier Proprietary** | 2.71 (2.45 to 2.98) | 2.76 (2.41 to 3.10) | +0.05 (−0.16 to +0.25) | .65 |
| Gemini 4 Argon | 3.57 (3.17 to 3.99) | 3.20 (2.77 to 3.68) | −0.37 (−0.77 to +0.03) | .07 |
| Claude Opus 5.5 | 1.95 (1.73 to 2.18) | 2.93 (2.50 to 3.35) | +0.98 (+0.59 to +1.37) | **<.001** |
| GPT-6 Astra | 2.62 (2.30 to 2.95) | 2.15 (1.79 to 2.52) | −0.47 (−0.77 to −0.17) | **.002** |
| **Cost-Efficient Proprietary** | 2.53 (2.26 to 2.81) | 3.77 (3.33 to 4.23) | +1.24 (+0.92 to +1.55) | **<.001** |
| Gemini 3.8 Flash | 2.60 (2.28 to 2.92) | 2.02 (1.69 to 2.35) | −0.58 (−0.81 to −0.35) | **<.001** |
| Claude Haiku 5.5 | 2.76 (2.46 to 3.07) | 6.92 (6.04 to 7.87) | +4.16 (+3.29 to +5.03) | **<.001** |
| GPT-6 Luna | 2.24 (1.86 to 2.65) | 2.37 (1.99 to 2.79) | +0.13 (−0.18 to +0.44) | .41 |
| **Frontier Open-Weight** | 2.43 (2.17 to 2.69) | 2.70 (2.31 to 3.10) | +0.27 (−0.06 to +0.59) | .11 |
| Kimi K3.1 Pro | 2.38 (2.09 to 2.67) | 2.31 (1.86 to 2.80) | −0.07 (−0.48 to +0.34) | .74 |
| GLM 5.3 | 2.31 (1.99 to 2.64) | 3.56 (3.03 to 4.13) | +1.25 (+0.77 to +1.73) | **<.001** |
| DeepSeek V4 Pro | 2.60 (2.28 to 2.94) | 2.22 (1.84 to 2.63) | −0.38 (−0.78 to +0.02) | .07 |

## Supplemental Table S22. Accuracy through the information ladder

| Tier / Model | Presenting complaint alone | + History-taking | RD | P | + Examinations | RD | P | $250 cap | RD | P | $500 cap | RD | P | Unbudgeted | RD | P |
|---|---|---|---|---|---|---|---|---|---|---|---|---|---|---|---|---|
| **Pooled All 9 Models** | 33.3 (25.8 to 41.0) | 69.2 (63.1 to 75.4) | +35.9 (+28.0 to +43.8) | <.001 | 89.6 (86.0 to 92.8) | +20.3 (+15.1 to +25.6) | <.001 | 91.0 (87.7 to 94.0) | +1.4 (−0.5 to +3.4) | .15 | 92.9 (90.0 to 95.4) | +1.9 (−0.2 to +4.0) | .08 | 93.2 (90.0 to 96.0) | +0.3 (−2.0 to +2.6) | .78 |
| **Frontier Proprietary** | 37.3 (29.0 to 45.7) | 80.3 (74.7 to 86.0) | +43.0 (+34.5 to +51.5) | <.001 | 96.0 (92.7 to 98.7) | +15.7 (+9.9 to +21.4) | <.001 | 96.0 (93.3 to 98.3) | 0.0 (−2.8 to +2.8) | >.99 | 96.0 (93.3 to 98.0) | 0.0 (−2.6 to +2.6) | >.99 | 96.3 (93.7 to 98.7) | +0.3 (−2.2 to +2.9) | .80 |
| Gemini 4 Argon | 44.0 (34.0 to 54.0) | 86.0 (79.0 to 92.0) | +42.0 (+32.3 to +51.7) | <.001 | 97.0 (93.0 to 100.0) | +11.0 (+3.7 to +18.3) | .003 | 96.0 (92.0 to 99.0) | −1.0 (−6.2 to +4.2) | .71 | 96.0 (92.0 to 99.0) | 0.0 (−4.8 to +4.8) | >.99 | 96.0 (92.0 to 99.0) | 0.0 (−5.5 to +5.5) | >.99 |
| Claude Opus 5.5 | 37.0 (28.0 to 47.0) | 82.0 (74.0 to 89.0) | +45.0 (+33.8 to +56.2) | <.001 | 96.0 (92.0 to 99.0) | +14.0 (+6.7 to +21.3) | <.001 | 98.0 (95.0 to 100.0) | +2.0 (−1.9 to +5.9) | .31 | 95.0 (90.0 to 99.0) | −3.0 (−6.3 to +0.3) | .08 | 97.0 (93.0 to 100.0) | +2.0 (−1.9 to +5.9) | .31 |
| GPT-6 Astra | 31.0 (22.0 to 41.0) | 73.0 (64.0 to 81.0) | +42.0 (+31.6 to +52.4) | <.001 | 95.0 (91.0 to 99.0) | +22.0 (+13.4 to +30.6) | <.001 | 94.0 (89.0 to 98.0) | −1.0 (−5.4 to +3.4) | .65 | 97.0 (93.0 to 100.0) | +3.0 (−2.2 to +8.2) | .25 | 96.0 (92.0 to 99.0) | −1.0 (−5.4 to +3.4) | .65 |
| **Cost-Efficient Proprietary** | 33.0 (25.3 to 40.7) | 61.3 (54.0 to 69.0) | +28.3 (+19.6 to +37.1) | <.001 | 85.0 (79.7 to 89.7) | +23.7 (+17.1 to +30.2) | <.001 | 87.7 (83.0 to 92.0) | +2.7 (−0.9 to +6.2) | .14 | 91.7 (87.7 to 95.3) | +4.0 (+0.2 to +7.8) | .04 | 90.0 (85.3 to 94.0) | −1.7 (−5.3 to +2.0) | .37 |
| Gemini 3.8 Flash | 40.0 (30.0 to 49.0) | 71.0 (62.0 to 80.0) | +31.0 (+20.0 to +42.0) | <.001 | 92.0 (86.0 to 97.0) | +21.0 (+12.1 to +29.9) | <.001 | 94.0 (89.0 to 98.0) | +2.0 (−1.9 to +5.9) | .31 | 96.0 (92.0 to 99.0) | +2.0 (−2.8 to +6.8) | .41 | 93.0 (87.0 to 98.0) | −3.0 (−7.3 to +1.3) | .18 |
| Claude Haiku 5.5 | 34.0 (25.0 to 43.0) | 61.0 (52.0 to 70.0) | +27.0 (+15.0 to +39.0) | <.001 | 82.0 (74.0 to 89.0) | +21.0 (+11.7 to +30.3) | <.001 | 87.0 (80.0 to 93.0) | +5.0 (−2.0 to +12.0) | .16 | 89.0 (83.0 to 95.0) | +2.0 (−4.8 to +8.8) | .56 | 87.0 (80.0 to 93.0) | −2.0 (−9.3 to +5.3) | .59 |
| GPT-6 Luna | 25.0 (17.0 to 34.0) | 52.0 (43.0 to 62.0) | +27.0 (+15.6 to +38.4) | <.001 | 81.0 (73.0 to 88.0) | +29.0 (+19.3 to +38.7) | <.001 | 82.0 (75.0 to 89.0) | +1.0 (−7.5 to +9.5) | .82 | 90.0 (84.0 to 96.0) | +8.0 (+0.8 to +15.2) | .03 | 90.0 (84.0 to 96.0) | 0.0 (−7.3 to +7.3) | >.99 |
| **Frontier Open-Weight** | 29.7 (22.3 to 37.7) | 66.0 (58.7 to 73.0) | +36.3 (+27.6 to +45.1) | <.001 | 87.7 (82.7 to 92.3) | +21.7 (+14.5 to +28.8) | <.001 | 89.3 (84.7 to 93.7) | +1.7 (−2.7 to +6.0) | .45 | 91.0 (87.0 to 94.7) | +1.7 (−2.0 to +5.3) | .37 | 93.3 (89.7 to 96.7) | +2.3 (−1.2 to +5.8) | .19 |
| Kimi K3.1 Pro | 33.0 (24.0 to 42.0) | 79.0 (71.0 to 87.0) | +46.0 (+34.8 to +57.2) | <.001 | 91.0 (85.0 to 96.0) | +12.0 (+3.6 to +20.4) | .005 | 92.0 (86.0 to 97.0) | +1.0 (−5.5 to +7.5) | .76 | 92.0 (86.0 to 97.0) | 0.0 (−6.8 to +6.8) | >.99 | 95.0 (90.0 to 99.0) | +3.0 (−2.9 to +8.9) | .31 |
| GLM 5.3 | 28.0 (19.0 to 37.0) | 57.0 (48.0 to 66.0) | +29.0 (+17.8 to +40.2) | <.001 | 85.0 (77.0 to 92.0) | +28.0 (+17.6 to +38.4) | <.001 | 87.0 (80.0 to 93.0) | +2.0 (−5.8 to +9.8) | .62 | 90.0 (84.0 to 96.0) | +3.0 (−3.5 to +9.5) | .36 | 93.0 (88.0 to 98.0) | +3.0 (−2.9 to +8.9) | .31 |
| DeepSeek V4 Pro | 28.0 (19.0 to 37.0) | 62.0 (53.0 to 71.0) | +34.0 (+23.9 to +44.1) | <.001 | 87.0 (80.0 to 93.0) | +25.0 (+14.5 to +35.5) | <.001 | 89.0 (82.0 to 95.0) | +2.0 (−5.8 to +9.8) | .62 | 91.0 (85.0 to 96.0) | +2.0 (−3.5 to +7.5) | .48 | 92.0 (87.0 to 97.0) | +1.0 (−5.5 to +7.5) | .76 |

# Supplemental Table S23. Composite clinical score through the information ladder

| Tier / Model | Presenting complaint alone | + History-taking | RD | P | + Examinations | RD | P | $250 cap | RD | P | $500 cap | RD | P | Unbudgeted | RD | P |
|---|---|---|---|---|---|---|---|---|---|---|---|---|---|---|---|---|
| **Pooled All 9 Models** | 14.02 (13.04 to 14.96) | 17.52 (16.87 to 18.16) | +3.51 (+2.66 to +4.35) | <.001 | 19.43 (19.15 to 19.68) | +1.91 (+1.32 to +2.50) | <.001 | 19.78 (19.52 to 20.01) | +0.34 (+0.19 to +0.49) | <.001 | 19.72 (19.43 to 19.99) | −0.06 (−0.22 to +0.10) | .48 | 19.72 (19.43 to 19.97) | 0.00 (−0.20 to +0.19) | .97 |
| **Frontier Proprietary** | 15.07 (14.08 to 16.03) | 18.96 (18.38 to 19.49) | +3.88 (+3.04 to +4.73) | <.001 | 20.27 (20.09 to 20.42) | +1.31 (+0.77 to +1.85) | <.001 | 20.48 (20.32 to 20.63) | +0.21 (+0.08 to +0.35) | .002 | 20.44 (20.26 to 20.61) | −0.04 (−0.16 to +0.08) | .52 | 20.29 (20.11 to 20.46) | −0.15 (−0.30 to +0.01) | .07 |
| Gemini 4 Argon | 15.64 (14.53 to 16.69) | 19.58 (18.87 to 20.19) | +3.94 (+2.97 to +4.91) | <.001 | 20.63 (20.48 to 20.76) | +1.05 (+0.39 to +1.71) | .002 | 20.70 (20.52 to 20.84) | +0.07 (−0.11 to +0.25) | .45 | 20.71 (20.56 to 20.83) | +0.01 (−0.16 to +0.18) | .91 | 20.52 (20.32 to 20.69) | −0.19 (−0.38 to 0.00) | .05 |
| Claude Opus 5.5 | 15.49 (14.42 to 16.53) | 19.76 (19.20 to 20.25) | +4.27 (+3.25 to +5.29) | <.001 | 20.62 (20.40 to 20.80) | +0.86 (+0.32 to +1.40) | .002 | 20.71 (20.52 to 20.87) | +0.09 (−0.14 to +0.32) | .44 | 20.38 (20.00 to 20.69) | −0.33 (−0.61 to −0.05) | .02 | 20.50 (20.22 to 20.73) | +0.12 (−0.18 to +0.42) | .43 |
| GPT-6 Astra | 14.09 (13.08 to 15.09) | 17.53 (16.67 to 18.33) | +3.44 (+2.48 to +4.40) | <.001 | 19.55 (19.18 to 19.88) | +2.02 (+1.21 to +2.83) | <.001 | 20.03 (19.65 to 20.33) | +0.48 (+0.27 to +0.69) | <.001 | 20.23 (19.91 to 20.48) | +0.20 (−0.04 to +0.44) | .10 | 19.86 (19.48 to 20.20) | −0.37 (−0.68 to −0.06) | .02 |
| **Cost-Efficient Proprietary** | 13.42 (12.46 to 14.35) | 16.47 (15.72 to 17.21) | +3.05 (+2.14 to +3.95) | <.001 | 18.80 (18.41 to 19.19) | +2.33 (+1.68 to +2.99) | <.001 | 19.36 (19.02 to 19.66) | +0.56 (+0.28 to +0.84) | <.001 | 19.34 (18.95 to 19.69) | −0.02 (−0.33 to +0.28) | .88 | 19.23 (18.82 to 19.60) | −0.11 (−0.41 to +0.20) | .50 |
| Gemini 3.8 Flash | 13.79 (12.56 to 14.95) | 17.91 (17.02 to 18.76) | +4.12 (+2.95 to +5.29) | <.001 | 19.99 (19.53 to 20.38) | +2.08 (+1.23 to +2.93) | <.001 | 20.29 (19.87 to 20.62) | +0.30 (−0.15 to +0.75) | .19 | 20.32 (20.01 to 20.56) | +0.03 (−0.41 to +0.47) | .89 | 20.03 (19.52 to 20.45) | −0.29 (−0.72 to +0.14) | .18 |
| Claude Haiku 5.5 | 13.32 (12.28 to 14.38) | 16.47 (15.58 to 17.38) | +3.15 (+2.01 to +4.29) | <.001 | 18.39 (17.80 to 18.96) | +1.92 (+0.98 to +2.86) | <.001 | 18.76 (18.23 to 19.26) | +0.37 (−0.21 to +0.95) | .21 | 18.48 (17.78 to 19.10) | −0.28 (−0.89 to +0.33) | .37 | 18.24 (17.68 to 18.75) | −0.24 (−0.94 to +0.46) | .50 |
| GPT-6 Luna | 13.15 (12.18 to 14.18) | 15.02 (14.06 to 15.94) | +1.87 (+0.81 to +2.93) | <.001 | 18.02 (17.44 to 18.59) | +3.00 (+2.14 to +3.86) | <.001 | 19.04 (18.50 to 19.50) | +1.02 (+0.46 to +1.58) | <.001 | 19.22 (18.64 to 19.71) | +0.18 (−0.31 to +0.67) | .48 | 19.43 (18.91 to 19.86) | +0.21 (−0.19 to +0.61) | .31 |
| **Frontier Open-Weight** | 13.56 (12.52 to 14.59) | 17.15 (16.36 to 17.93) | +3.59 (+2.57 to +4.61) | <.001 | 19.23 (18.80 to 19.63) | +2.08 (+1.28 to +2.88) | <.001 | 19.49 (19.09 to 19.86) | +0.26 (−0.05 to +0.56) | .10 | 19.38 (18.91 to 19.77) | −0.11 (−0.41 to +0.18) | .45 | 19.62 (19.26 to 19.94) | +0.24 (−0.12 to +0.61) | .19 |
| Kimi K3.1 Pro | 14.02 (13.00 to 15.12) | 18.24 (17.33 to 19.08) | +4.22 (+3.04 to +5.40) | <.001 | 19.83 (19.31 to 20.27) | +1.59 (+0.69 to +2.49) | <.001 | 20.07 (19.61 to 20.45) | +0.24 (−0.13 to +0.61) | .21 | 20.05 (19.68 to 20.37) | −0.02 (−0.46 to +0.42) | .93 | 20.18 (19.79 to 20.51) | +0.13 (−0.27 to +0.53) | .52 |
| GLM 5.3 | 13.18 (12.05 to 14.28) | 16.60 (15.68 to 17.52) | +3.42 (+2.23 to +4.61) | <.001 | 18.90 (18.26 to 19.49) | +2.30 (+1.27 to +3.33) | <.001 | 19.30 (18.79 to 19.79) | +0.40 (−0.31 to +1.11) | .27 | 19.13 (18.39 to 19.74) | −0.17 (−0.80 to +0.46) | .60 | 19.36 (18.89 to 19.75) | +0.23 (−0.36 to +0.82) | .44 |
| DeepSeek V4 Pro | 13.47 (12.35 to 14.59) | 16.61 (15.69 to 17.49) | +3.14 (+2.02 to +4.26) | <.001 | 18.97 (18.44 to 19.46) | +2.36 (+1.40 to +3.32) | <.001 | 19.10 (18.48 to 19.66) | +0.13 (−0.33 to +0.59) | .58 | 18.95 (18.25 to 19.54) | −0.15 (−0.64 to +0.34) | .55 | 19.32 (18.76 to 19.80) | +0.37 (−0.26 to +1.00) | .25 |

# Supplemental Table S24. Per-patient expenditure through the information ladder

| Tier / Model | Presenting complaint alone | + History-taking | + Examinations | $250 cap | RD | P | $500 cap | RD | P | Unbudgeted | RD | P |
|---|---|---|---|---|---|---|---|---|---|---|---|---|
| **Pooled All 9 Models** | $0.00 | $167.10 | $167.10 | 191.50(188.19 to $194.85) | +24.40(+20.95 to +$27.85) | <.001 | 244.51(232.82 to $255.63) | +53.01(+42.88 to +$63.13) | <.001 | 409.87(365.93 to $454.77) | +165.36(+126.07 to +$204.65) | <.001 |
| **Frontier Proprietary** | $0.00 | $167.10 | $167.10 | 191.30(187.54 to $194.83) | +24.20(+20.40 to +$28.00) | <.001 | 234.52(221.78 to $246.88) | +43.22(+31.99 to +$54.46) | <.001 | 379.52(337.47 to $420.78) | +145.00(+109.06 to +$180.93) | <.001 |
| Gemini 4 Argon | $0.00 | $167.10 | $167.10 | 196.84(191.61 to $201.90) | +29.74(+24.48 to +$35.01) | <.001 | 243.11(227.62 to $259.58) | +46.27(+32.56 to +$59.98) | <.001 | 420.10(367.38 to $476.93) | +176.99(+128.85 to +$225.14) | <.001 |
| Claude Opus 5.5 | $0.00 | $167.10 | $167.10 | 189.91(185.30 to $194.49) | +22.81(+18.33 to +$27.29) | <.001 | 233.33(219.42 to $247.65) | +43.42(+29.22 to +$57.62) | <.001 | 365.09(323.45 to $408.94) | +131.75(+91.53 to +$171.98) | <.001 |
| GPT-6 Astra | $0.00 | $167.10 | $167.10 | 187.14(182.64 to $191.87) | +20.04(+15.21 to +$24.87) | <.001 | 227.12(212.31 to $242.13) | +39.98(+26.39 to +$53.56) | <.001 | 353.36(310.16 to $395.86) | +126.24(+91.21 to +$161.27) | <.001 |
| **Cost-Efficient Proprietary** | $0.00 | $167.10 | $167.10 | 194.51(190.77 to $198.11) | +27.41(+23.72 to +$31.10) | <.001 | 253.68(240.52 to $266.15) | +59.17(+47.50 to +$70.85) | <.001 | 463.77(411.39 to $516.37) | +210.09(+162.96 to +$257.22) | <.001 |
| Gemini 3.8 Flash | $0.00 | $167.10 | $167.10 | 184.03(179.93 to $188.38) | +16.93(+12.63 to +$21.24) | <.001 | 224.50(210.67 to $238.77) | +40.47(+27.93 to +$53.01) | <.001 | 342.01(302.08 to $385.06) | +117.51(+79.56 to +$155.45) | <.001 |
| Claude Haiku 5.5 | $0.00 | $167.10 | $167.10 | 210.09(204.35 to $215.60) | +42.99(+37.24 to +$48.74) | <.001 | 300.24(280.77 to $318.78) | +90.15(+71.31 to +$108.98) | <.001 | 674.94(590.52 to $761.76) | +374.70(+295.12 to +$454.29) | <.001 |
| GPT-6 Luna | $0.00 | $167.10 | $167.10 | 189.40(184.40 to $194.35) | +22.30(+17.34 to +$27.25) | <.001 | 236.30(222.04 to $250.22) | +46.90(+33.23 to +$60.58) | <.001 | 374.37(326.81 to $423.12) | +138.07(+94.20 to +$181.93) | <.001 |
| **Frontier Open-Weight** | $0.00 | $167.10 | $167.10 | 188.69(184.89 to $192.62) | +21.59(+17.56 to +$25.63) | <.001 | 245.32(232.44 to $257.51) | +56.62(+44.97 to +$68.27) | <.001 | 386.31(338.57 to $438.60) | +141.00(+97.66 to +$184.33) | <.001 |
| Kimi K3.1 Pro | $0.00 | $167.10 | $167.10 | 189.23(184.45 to $194.41) | +22.13(+17.12 to +$27.14) | <.001 | 239.87(223.83 to $255.27) | +50.64(+35.85 to +$65.43) | <.001 | 355.89(304.14 to $411.51) | +116.02(+67.77 to +$164.28) | <.001 |
| GLM 5.3 | $0.00 | $167.10 | $167.10 | 194.19(189.11 to $199.14) | +27.09(+22.06 to +$32.12) | <.001 | 270.19(253.36 to $287.31) | +76.00(+59.34 to +$92.66) | <.001 | 456.47(397.50 to $519.31) | +186.28(+131.67 to +$240.88) | <.001 |
| DeepSeek V4 Pro | $0.00 | $167.10 | $167.10 | 182.66(178.30 to $187.21) | +15.56(+10.89 to +$20.24) | <.001 | 225.89(211.12 to $240.70) | +43.22(+28.93 to +$57.52) | <.001 | 346.58(302.55 to $393.46) | +120.69(+77.29 to +$164.08) | <.001 |

# Supplemental Table S25. History questions through the information ladder

| Tier / Model | Presenting complaint alone | + History-taking | RD | P | + Examinations | RD | P | $250 cap | RD | P | $500 cap | RD | P | Unbudgeted | RD | P |
|---|---|---|---|---|---|---|---|---|---|---|---|---|---|---|---|---|
| **Pooled All 9 Models** | 0.00 | 16.61 (15.34 to 17.75) | +16.61 (+15.38 to +17.83) | <.001 | 6.86 (6.33 to 7.39) | −9.75 (−10.72 to −8.77) | <.001 | 6.49 (6.00 to 6.98) | −0.37 (−0.62 to −0.13) | .003 | 6.15 (5.70 to 6.59) | −0.34 (−0.59 to −0.09) | .008 | 5.96 (5.51 to 6.44) | −0.18 (−0.46 to +0.09) | .19 |
| **Frontier Proprietary** | 0.00 | 12.03 (11.21 to 12.87) | +12.03 (+11.20 to +12.86) | <.001 | 6.20 (5.70 to 6.70) | −5.83 (−6.51 to −5.15) | <.001 | 5.93 (5.42 to 6.48) | −0.28 (−0.57 to +0.02) | .07 | 5.51 (5.04 to 6.02) | −0.41 (−0.73 to −0.10) | .01 | 5.26 (4.83 to 5.69) | −0.26 (−0.59 to +0.08) | .13 |
| Gemini 4 Argon | 0.00 | 11.00 (10.10 to 12.14) | +11.00 (+9.95 to +12.05) | <.001 | 5.96 (5.54 to 6.39) | −5.04 (−5.99 to −4.09) | <.001 | 5.75 (5.30 to 6.23) | −0.21 (−0.62 to +0.20) | .31 | 5.29 (4.88 to 5.75) | −0.46 (−0.83 to −0.09) | .01 | 5.11 (4.86 to 5.37) | −0.18 (−0.59 to +0.23) | .38 |
| Claude Opus 5.5 | 0.00 | 12.83 (11.79 to 13.89) | +12.83 (+11.78 to +13.88) | <.001 | 6.70 (6.05 to 7.30) | −6.13 (−7.04 to −5.22) | <.001 | 6.25 (5.60 to 6.90) | −0.45 (−1.01 to +0.11) | .11 | 6.10 (5.50 to 6.70) | −0.15 (−0.73 to +0.43) | .61 | 5.95 (5.25 to 6.65) | −0.15 (−0.79 to +0.49) | .65 |
| GPT-6 Astra | 0.00 | 12.26 (11.35 to 13.16) | +12.26 (+11.32 to +13.20) | <.001 | 5.95 (5.22 to 6.66) | −6.31 (−7.22 to −5.40) | <.001 | 5.78 (5.05 to 6.58) | −0.17 (−0.71 to +0.37) | .54 | 5.15 (4.46 to 5.84) | −0.63 (−1.10 to −0.16) | .008 | 4.71 (4.08 to 5.32) | −0.44 (−1.00 to +0.12) | .12 |
| **Cost-Efficient Proprietary** | 0.00 | 22.94 (20.96 to 24.86) | +22.94 (+21.02 to +24.87) | <.001 | 7.92 (7.26 to 8.61) | −15.02 (−16.72 to −13.32) | <.001 | 7.32 (6.71 to 7.93) | −0.60 (−1.06 to −0.13) | .01 | 6.96 (6.42 to 7.51) | −0.37 (−0.83 to +0.10) | .12 | 7.27 (6.60 to 7.97) | +0.31 (−0.25 to +0.87) | .27 |
| Gemini 3.8 Flash | 0.00 | 11.68 (10.68 to 12.63) | +11.68 (+10.68 to +12.68) | <.001 | 5.46 (5.06 to 5.91) | −6.22 (−7.18 to −5.26) | <.001 | 5.03 (4.56 to 5.47) | −0.43 (−0.85 to −0.01) | .05 | 5.17 (4.83 to 5.56) | +0.14 (−0.27 to +0.55) | .50 | 4.80 (4.45 to 5.15) | −0.37 (−0.74 to 0.00) | .05 |
| Claude Haiku 5.5 | 0.00 | 34.49 (30.76 to 38.50) | +34.49 (+30.70 to +38.28) | <.001 | 12.03 (10.75 to 13.40) | −22.46 (−26.01 to −18.91) | <.001 | 10.99 (9.94 to 12.05) | −1.04 (−2.24 to +0.16) | .09 | 10.08 (9.07 to 11.09) | −0.91 (−1.91 to +0.09) | .07 | 12.53 (11.18 to 14.01) | +2.45 (+1.09 to +3.81) | <.001 |
| GPT-6 Luna | 0.00 | 22.66 (20.25 to 24.83) | +22.66 (+20.36 to +24.96) | <.001 | 6.27 (5.37 to 7.21) | −16.39 (−18.63 to −14.15) | <.001 | 5.95 (5.06 to 6.99) | −0.32 (−1.22 to +0.58) | .49 | 5.62 (4.90 to 6.41) | −0.33 (−1.10 to +0.44) | .40 | 4.47 (3.53 to 5.45) | −1.15 (−1.97 to −0.33) | .006 |
| **Frontier Open-Weight** | 0.00 | 14.85 (13.39 to 16.33) | +14.85 (+13.36 to +16.34) | <.001 | 6.46 (5.92 to 7.03) | −8.39 (−9.65 to −7.12) | <.001 | 6.22 (5.68 to 6.77) | −0.24 (−0.62 to +0.13) | .21 | 5.98 (5.52 to 6.46) | −0.24 (−0.63 to +0.15) | .23 | 5.37 (4.92 to 5.86) | −0.61 (−0.98 to −0.23) | .001 |
| Kimi K3.1 Pro | 0.00 | 13.84 (11.99 to 15.91) | +13.84 (+11.85 to +15.83) | <.001 | 4.83 (4.19 to 5.46) | −9.01 (−10.84 to −7.18) | <.001 | 4.66 (4.10 to 5.23) | −0.17 (−0.56 to +0.22) | .40 | 4.44 (3.89 to 5.00) | −0.22 (−0.66 to +0.22) | .32 | 3.69 (3.14 to 4.29) | −0.75 (−1.23 to −0.27) | .002 |
| GLM 5.3 | 0.00 | 14.06 (12.74 | +14.06 (+12.6 | <.001 | 6.79 (6.21 | −7.27 (−8.61 | <.001 | 6.75 (6.16 | −0.04 (−0.66 | .90 | 6.37 (5.79 | −0.38 (−1.04 | .26 | 5.97 (5.40 | −0.40 (−1.01 | .20 |
| | | to 15.55) | 6 to +15.46) | | to 7.39) | to −5.93) | | to 7.34) | to +0.58) | | to 6.94) | to +0.28) | | to 6.64) | to +0.21) | |
| DeepSeek V4 Pro | 0.00 | 16.64 (14.75 to 18.65) | +16.64 (+14.69 to +18.59) | <.001 | 7.76 (6.97 to 8.59) | −8.88 (−10.72 to −7.04) | <.001 | 7.24 (6.46 to 8.05) | −0.52 (−1.36 to +0.32) | .22 | 7.12 (6.46 to 7.83) | −0.12 (−0.83 to +0.59) | .74 | 6.45 (5.85 to 7.15) | −0.67 (−1.45 to +0.11) | .09 |

# Supplemental Table S26. Examination maneuvers through the information ladder

| Tier / Model | Presenting complaint alone | + History-taking | RD | P | + Examinations | RD | P | $250 cap | RD | P | $500 cap | RD | P | Unbudgeted | RD | P |
|---|---|---|---|---|---|---|---|---|---|---|---|---|---|---|---|---|
| **Pooled All 9 Models** | **0.00** | **0.00** | **0.00** | **NA** | **4.24 (4.03 to 4.46)** | **+4.24 (+4.03 to +4.45)** | **<.001** | **3.73 (3.55 to 3.93)** | **−0.51 (−0.67 to −0.35)** | **<.001** | **3.50 (3.35 to 3.65)** | **−0.23 (−0.35 to −0.11)** | **<.001** | **3.60 (3.33 to 3.88)** | **+0.10 (−0.12 to +0.32)** | **.38** |
| **Frontier Proprietary** | **0.00** | **0.00** | **0.00** | **NA** | **4.41 (4.15 to 4.69)** | **+4.41 (+4.15 to +4.68)** | **<.001** | **3.87 (3.65 to 4.12)** | **−0.54 (−0.75 to −0.33)** | **<.001** | **3.69 (3.50 to 3.88)** | **−0.19 (−0.35 to −0.02)** | **.03** | **3.31 (3.05 to 3.56)** | **−0.38 (−0.59 to −0.17)** | **<.001** |
| Gemini 4 Argon | 0.00 | 0.00 | 0.00 | NA | 4.35 (4.05 to 4.69) | +4.35 (+4.04 to +4.66) | <.001 | 3.70 (3.44 to 4.00) | −0.65 (−0.96 to −0.34) | <.001 | 3.60 (3.37 to 3.85) | −0.10 (−0.31 to +0.11) | .34 | 3.41 (3.14 to 3.71) | −0.19 (−0.45 to +0.07) | .16 |
| Claude Opus 5.5 | 0.00 | 0.00 | 0.00 | NA | 4.12 (3.77 to 4.50) | +4.12 (+3.76 to +4.48) | <.001 | 3.37 (3.08 to 3.68) | −0.75 (−1.11 to −0.39) | <.001 | 3.22 (2.97 to 3.47) | −0.15 (−0.47 to +0.17) | .35 | 2.91 (2.59 to 3.25) | −0.31 (−0.64 to +0.02) | .07 |
| GPT-6 Astra | 0.00 | 0.00 | 0.00 | NA | 4.77 (4.42 to 5.11) | +4.77 (+4.43 to +5.11) | <.001 | 4.55 (4.20 to 4.89) | −0.22 (−0.48 to +0.04) | .10 | 4.24 (3.96 to 4.52) | −0.31 (−0.57 to −0.05) | .02 | 3.60 (3.25 to 3.95) | −0.64 (−0.98 to −0.30) | <.001 |
| **Cost-Efficient Proprietary** | **0.00** | **0.00** | **0.00** | **NA** | **4.57 (4.31 to 4.82)** | **+4.57 (+4.31 to +4.82)** | **<.001** | **4.11 (3.88 to 4.37)** | **−0.45 (−0.69 to −0.21)** | **<.001** | **3.75 (3.55 to 3.95)** | **−0.37 (−0.57 to −0.16)** | **<.001** | **4.52 (4.13 to 4.94)** | **+0.77 (+0.39 to +1.16)** | **<.001** |
| Gemini 3.8 Flash | 0.00 | 0.00 | 0.00 | NA | 3.83 (3.54 to 4.12) | +3.83 (+3.54 to +4.12) | <.001 | 3.19 (3.00 to 3.39) | −0.64 (−0.89 to −0.39) | <.001 | 3.03 (2.85 to 3.23) | −0.16 (−0.37 to +0.05) | .13 | 2.96 (2.74 to 3.15) | −0.07 (−0.30 to +0.16) | .55 |
| Claude Haiku 5.5 | 0.00 | 0.00 | 0.00 | NA | 6.58 (6.09 to 7.10) | +6.58 (+6.07 to +7.09) | <.001 | 6.11 (5.59 to 6.63) | −0.47 (−1.01 to +0.07) | .09 | 5.33 (4.89 to 5.78) | −0.78 (−1.33 to −0.23) | .006 | 7.73 (6.83 to 8.78) | +2.40 (+1.42 to +3.38) | <.001 |
| GPT-6 Luna | 0.00 | 0.00 | 0.00 | NA | 3.29 (3.02 to 3.55) | +3.29 (+3.02 to +3.56) | <.001 | 3.04 (2.77 to 3.33) | −0.25 (−0.54 to +0.04) | .09 | 2.88 (2.65 to 3.11) | −0.16 (−0.44 to +0.12) | .25 | 2.87 (2.50 to 3.26) | −0.01 (−0.39 to +0.37) | .96 |
| **Frontier Open-Weight** | **0.00** | **0.00** | **0.00** | **NA** | **3.74 (3.53 to 3.95)** | **+3.74 (+3.52 to +3.95)** | **<.001** | **3.21 (3.04 to 3.38)** | **−0.53 (−0.72 to −0.34)** | **<.001** | **3.06 (2.92 to 3.20)** | **−0.14 (−0.31 to +0.02)** | **.08** | **2.96 (2.71 to 3.29)** | **−0.10 (−0.35 to +0.15)** | **.43** |
| Kimi K3.1 Pro | 0.00 | 0.00 | 0.00 | NA | 3.69 (3.37 to 4.00) | +3.69 (+3.39 to +3.99) | <.001 | 3.10 (2.89 to 3.31) | −0.59 (−0.90 to −0.28) | <.001 | 2.98 (2.81 to 3.14) | −0.12 (−0.35 to +0.11) | .30 | 2.92 (2.54 to 3.36) | −0.06 (−0.46 to +0.34) | .77 |
| GLM 5.3 | 0.00 | 0.00 | 0.00 | NA | 3.86 (3.54 to 4.19) | +3.86 (+3.53 to +4.19) | <.001 | 3.10 (2.86 to 3.37) | −0.76 (−1.09 to −0.43) | <.001 | 2.91 (2.69 to 3.14) | −0.19 (−0.50 to +0.12) | .23 | 3.15 (2.80 to 3.57) | +0.24 (−0.15 to +0.63) | .23 |
| DeepSeek V4 Pro | 0.00 | 0.00 | 0.00 | NA | 3.66 (3.40 to 3.94) | +3.66 (+3.39 to +3.93) | <.001 | 3.42 (3.16 to 3.69) | −0.24 (−0.55 to +0.07) | .12 | 3.30 (3.07 to 3.55) | −0.12 (−0.45 to +0.21) | .47 | 2.82 (2.56 to 3.11) | −0.48 (−0.79 to −0.17) | .002 |

# Supplemental Table S27. Ancillary tests through the information ladder

| Tier / Model | Presenting complaint alone | + History-taking | RD | P | + Examinations | RD | P | $250 cap | RD | P | $500 cap | RD | P | Unbudgeted | RD | P |
|---|---|---|---|---|---|---|---|---|---|---|---|---|---|---|---|---|
| **Pooled All 9 Models** | **0.00** | **0.00** | **0.00** | **NA** | **0.00** | **0.00** | **NA** | **0.85 (0.74 to 0.96)** | **+0.85 (+0.73 to +0.97)** | **<.001** | **1.51 (1.31 to 1.71)** | **+0.66 (+0.54 to +0.79)** | **<.001** | **3.08 (2.71 to 3.44)** | **+1.56 (+1.31 to +1.82)** | **<.001** |
| **Frontier Proprietary** | **0.00** | **0.00** | **0.00** | **NA** | **0.00** | **0.00** | **NA** | **0.86 (0.73 to 1.00)** | **+0.86 (+0.73 to +1.00)** | **<.001** | **1.41 (1.19 to 1.62)** | **+0.54 (+0.39 to +0.70)** | **<.001** | **2.76 (2.41 to 3.10)** | **+1.35 (+1.11 to +1.60)** | **<.001** |
| Gemini 4 Argon | 0.00 | 0.00 | 0.00 | NA | 0.00 | 0.00 | NA | 1.17 (0.95 to 1.39) | +1.17 (+0.95 to +1.39) | <.001 | 1.72 (1.43 to 2.01) | +0.55 (+0.33 to +0.77) | <.001 | 3.20 (2.77 to 3.68) | +1.48 (+1.10 to +1.86) | <.001 |
| Claude Opus 5.5 | 0.00 | 0.00 | 0.00 | NA | 0.00 | 0.00 | NA | 0.86 (0.70 to 1.03) | +0.86 (+0.70 to +1.02) | <.001 | 1.47 (1.19 to 1.75) | +0.61 (+0.34 to +0.88) | <.001 | 2.93 (2.50 to 3.35) | +1.46 (+1.07 to +1.85) | <.001 |
| GPT-6 Astra | 0.00 | 0.00 | 0.00 | NA | 0.00 | 0.00 | NA | 0.56 (0.44 to 0.69) | +0.56 (+0.44 to +0.68) | <.001 | 1.03 (0.80 to 1.25) | +0.47 (+0.27 to +0.67) | <.001 | 2.15 (1.79 to 2.52) | +1.12 (+0.85 to +1.39) | <.001 |
| **Cost-Efficient Proprietary** | **0.00** | **0.00** | **0.00** | **NA** | **0.00** | **0.00** | **NA** | **0.92 (0.80 to 1.03)** | **+0.92 (+0.80 to +1.04)** | **<.001** | **1.62 (1.41 to 1.83)** | **+0.70 (+0.54 to +0.86)** | **<.001** | **3.77 (3.33 to 4.23)** | **+2.15 (+1.77 to +2.53)** | **<.001** |
| Gemini 3.8 Flash | 0.00 | 0.00 | 0.00 | NA | 0.00 | 0.00 | NA | 0.53 (0.41 to 0.65) | +0.53 (+0.40 to +0.66) | <.001 | 1.13 (0.89 to 1.37) | +0.60 (+0.41 to +0.79) | <.001 | 2.02 (1.69 to 2.35) | +0.89 (+0.62 to +1.16) | <.001 |
| Claude Haiku 5.5 | 0.00 | 0.00 | 0.00 | NA | 0.00 | 0.00 | NA | 1.55 (1.33 to 1.75) | +1.55 (+1.34 to +1.76) | <.001 | 2.65 (2.30 to 2.99) | +1.10 (+0.80 to +1.40) | <.001 | 6.92 (6.04 to 7.87) | +4.27 (+3.48 to +5.06) | <.001 |
| GPT-6 Luna | 0.00 | 0.00 | 0.00 | NA | 0.00 | 0.00 | NA | 0.67 (0.53 to 0.81) | +0.67 (+0.53 to +0.81) | <.001 | 1.08 (0.87 to 1.29) | +0.41 (+0.23 to +0.59) | <.001 | 2.37 (1.99 to 2.79) | +1.29 (+0.93 to +1.65) | <.001 |
| **Frontier** | **0.00** | **0.00** | **0.00** | **NA** | **0.00** | **0.00** | **NA** | **0.77 (0.63** | **+0.77 (+0.6** | **<.001** | **1.51 (1.30** | **+0.75 (+0.5** | **<.001** | **2.70 (2.31** | **+1.18 (+0.8** | **<.001** |
| **Open-Weight** | | | | | | | | **to 0.91)** | **2 to +0.91)** | | **to 1.74)** | **8 to +0.91)** | | **to 3.10)** | **7 to +1.49)** | |
| Kimi K3.1 Pro | 0.00 | 0.00 | 0.00 | NA | 0.00 | 0.00 | NA | 0.76 (0.59 to 0.96) | +0.76 (+0.57 to +0.95) | <.001 | 1.36 (1.08 to 1.64) | +0.60 (+0.37 to +0.83) | <.001 | 2.31 (1.86 to 2.80) | +0.95 (+0.57 to +1.33) | <.001 |
| GLM 5.3 | 0.00 | 0.00 | 0.00 | NA | 0.00 | 0.00 | NA | 1.00 (0.82 to 1.20) | +1.00 (+0.80 to +1.20) | <.001 | 2.03 (1.74 to 2.35) | +1.03 (+0.73 to +1.33) | <.001 | 3.56 (3.03 to 4.13) | +1.53 (+1.06 to +2.00) | <.001 |
| DeepSeek V4 Pro | 0.00 | 0.00 | 0.00 | NA | 0.00 | 0.00 | NA | 0.54 (0.40 to 0.70) | +0.54 (+0.39 to +0.69) | <.001 | 1.15 (0.91 to 1.40) | +0.61 (+0.38 to +0.84) | <.001 | 2.22 (1.84 to 2.63) | +1.07 (+0.69 to +1.45) | <.001 |

# Supplemental Table S28. Individual performance of human ophthalmology trainees

| ID | Accuracy, % | Mean Diag Score (1–5) | Composite Score (5–21) | Cost, USD | Mean Turns | History Qs | Bedside Exams | Ancillary Tests |
|---|---|---|---|---|---|---|---|---|
| 1 | 100.0% | 4.85 | 18.20 | $346.08 | 6.35 | 7.20 | 6.80 | 3.15 |
| 2 | 95.0% | 4.80 | 17.65 | $287.84 | 3.90 | 6.75 | 4.00 | 2.55 |
| 3 | 85.0% | 4.45 | 16.75 | $261.20 | 3.60 | 4.30 | 3.60 | 1.75 |
| 4 | 85.0% | 4.35 | 15.40 | $334.05 | 6.60 | 2.65 | 4.10 | 2.45 |
| 5 | 85.0% | 4.55 | 17.05 | $339.32 | 6.35 | 7.45 | 4.35 | 3.80 |
| 6 | 80.0% | 4.25 | 15.20 | $305.58 | 5.75 | 2.40 | 1.95 | 2.15 |
| 7 | 80.0% | 4.10 | 16.00 | $398.68 | 6.70 | 7.15 | 6.00 | 3.60 |
| 8 | 75.0% | 4.00 | 14.50 | $185.82 | 2.30 | 5.00 | 2.20 | 0.80 |
| 9 | 65.0% | 3.85 | 14.40 | $355.88 | 4.00 | 4.85 | 3.10 | 3.60 |
| 10 | 45.0% | 3.20 | 12.65 | $408.72 | 9.85 | 9.30 | 7.00 | 4.20 |
| Overall | 79.5% | 4.24 | 15.78 | $322.32 | 5.54 | 5.71 | 4.31 | 2.81 |

# Supplemental Table S29. Case-matched comparison of human ophthalmology trainees vs AI operating conditions

| Model / Arm | Condition | Accuracy, % (95% CI) | RD vs Trainees, pp (95% CI) | P | Composite /21 (95% CI) | Diff vs Trainees (95% CI) | P | Pre-Dx Cost, USD (95% CI) | Cost Diff, USD (95% CI) | P | Hist / Bed / Anc |
|---|---|---|---|---|---|---|---|---|---|---|---|
| **Human Trainees (Reference, n = 10; 200 reads)** | **Reference** | **79.5 (66.7–90.4)** | **Reference** | **—** | **15.78 (14.49–16.96)** | **Reference** | **—** | 322.32(**272.22–$378.26)** | **Reference** | **—** | **5.71 / 4.31 / 2.81** |
| Gemini 4 Argon | Single-Agent | 95.0 (90.0–99.0) | +15.5 (+4.1 to +28.4) | .004 | 20.37 (20.08–20.61) | +4.59 (+3.39 to +5.85) | <.001 | 425.94(377.94–$479.94) | +103.62 (+41.66 to +166.65) | <.001 | 5.92 / 3.05 / 3.57 |
| Gemini 4 Argon | MAI-DxO | 96.0 (92.0–99.0) | +16.5 (+5.2 to +29.7) | .002 | 20.52 (20.32–20.69) | +4.74 (+3.55 to +5.99) | <.001 | 420.10(368.77–$475.44) | +97.79 (+30.59 to +164.92) | .006 | 5.11 / 3.41 / 3.20 |
| Claude Opus 5.5 | Single-Agent | 97.0 (93.0–100.0) | +17.5 (+6.4 to +30.3) | <.001 | 20.70 (20.50–20.85) | +4.92 (+3.73 to +6.20) | <.001 | 309.37(280.71–$339.88) | -12.95 (-71.94 to +41.98) | .67 | 5.35 / 1.26 / 1.95 |
| Claude Opus 5.5 | MAI-DxO | 97.0 (93.0–100.0) | +17.5 (+6.4 to +30.3) | <.001 | 20.50 (20.23–20.72) | +4.72 (+3.52 to +6.02) | <.001 | 365.09(325.25–$411.57) | +42.77 (-12.02 to +98.12) | .12 | 5.95 / 2.91 / 2.93 |
| GPT-6 Astra | Single-Agent | 97.0 (93.0–100.0) | +17.5 (+6.1 to +30.7) | <.001 | 20.66 (20.48–20.80) | +4.88 (+3.67 to +6.17) | <.001 | 383.78(340.55–$429.09) | +61.46 (+3.45 to +120.13) | .04 | 5.54 / 2.11 / 2.62 |
| GPT-6 Astra | MAI-DxO | 96.0 (92.0–99.0) | +16.5 (+4.9 to +29.8) | .003 | 19.86 (19.46–20.20) | +4.08 (+2.82 to +5.38) | <.001 | 353.36(313.03–$396.10) | +31.04 (-25.65 to +86.24) | .27 | 4.71 / 3.60 / 2.15 |
| Gemini 3.8 Flash | Single-Agent | 96.0 (92.0–99.0) | +16.5 (+5.0 to +29.7) | .002 | 20.13 (19.84–20.38) | +4.35 (+3.13 to +5.66) | <.001 | 385.85(343.17–$432.75) | +63.53 (+6.44 to +120.52) | .03 | 5.10 / 2.58 / 2.60 |
| Gemini 3.8 Flash | MAI-DxO | 93.0 (88.0–97.0) | +13.5 (+2.2 to +26.2) | .01 | 20.03 (19.49–20.43) | +4.25 (+2.99 to +5.57) | <.001 | 342.01(303.67–$385.24) | +19.69 (-38.19 to +74.97) | .48 | 4.80 / 2.96 / 2.02 |
| Claude Haiku 5.5 | Single-Agent | 81.0 (73.0–88.0) | +1.5 (-10.8 to +15.0) | .87 | 18.46 (17.65–19.15) | +2.68 (+1.36 to +4.05) | <.001 | 364.77(332.06–$399.48) | +42.45 (-16.71 to +97.08) | .16 | 5.40 / 1.17 / 2.76 |
| Claude Haiku 5.5 | MAI-DxO | 87.0 (80.0–93.0) | +7.5 (-5.3 to +21.3) | .27 | 18.24 (17.67–18.74) | +2.46 (+1.19 to +3.77) | <.001 | 674.94(592.56–$766.54) | +352.62 (+262.74 to +447.54) | <.001 | 12.53 / 7.73 / 6.92 |
| GPT-6 Luna | Single-Agent | 91.0 (85.0–96.0) | +11.5 (-0.4 to +24.7) | .06 | 19.80 (19.27–20.24) | +4.02 (+2.77 to +5.31) | <.001 | $361.70($ 322.84–$406.23) | +39.38 (-19.19 to +95.94) | .17 | 5.51 / 1.87 / 2.24 |
| GPT-6 Luna | MAI-DxO | 90.0 (84.0–95.0) | +10.5 (-1.3 to +23.9) | .09 | 19.43 (18.90–19.87) | +3.65 (+2.44 to +4.94) | <.001 | $374.37($ 327.19–$426.70) | +52.05 (-7.55 to +112.72) | .09 | 4.47 / 2.87 / 2.37 |
| Kimi K3.1 Pro | Single-Agent | 94.0 (89.0–98.0) | +14.5 (+3.3 to +27.3) | .008 | 19.98 (19.49–20.37) | +4.20 (+2.96 to +5.51) | <.001 | $370.07($ 327.44–$417.01) | +47.76 (-12.09 to +106.98) | .12 | 5.10 / 1.45 / 2.38 |
| Kimi K3.1 Pro | MAI-DxO | 95.0 (90.0–99.0) | +15.5 (+4.1 to +28.9) | .006 | 20.18 (19.78–20.49) | +4.40 (+3.17 to +5.69) | <.001 | $355.89($ 304.94–$414.06) | +33.57 (-27.85 to +100.26) | .30 | 3.69 / 2.92 / 2.31 |
| GLM 5.3 | Single-Agent | 83.0 (75.0–90.0) | +3.5 (-8.8 to +16.5) | .61 | 18.54 (17.79–19.22) | +2.76 (+1.43 to +4.08) | <.001 | $343.28($ 308.09–$382.16) | +20.97 (-32.47 to +74.92) | .43 | 5.23 / 1.25 / 2.31 |
| GLM 5.3 | MAI-DxO | 93.0 (88.0–97.0) | +13.5 (+2.4 to +26.3) | .02 | 19.36 (18.89–19.75) | +3.58 (+2.35 to +4.88) | <.001 | $456.47($ 395.68–$521.29) | +134.15 (+67.08 to +202.49) | <.001 | 5.97 / 3.15 / 3.56 |
| DeepSeek V4 Pro | Single-Agent | 79.0 (71.0–86.0) | -0.5 (-13.2 to +13.0) | .89 | 18.10 (17.32–18.81) | +2.32 (+1.00 to +3.68) | .002 | $381.33($ 339.17–$426.75) | +59.02 (-2.95 to +118.78) | .06 | 7.65 / 1.29 / 2.60 |
| DeepSeek V4 Pro | MAI-DxO | 92.0 (86.0–97.0) | +12.5 (+0.5 to +26.0) | .04 | 19.32 (18.77–19.79) | +3.54 (+2.31 to +4.82) | <.001 | $346.58($ 302.89–$394.68) | +24.26 (-34.25 to +84.39) | .41 | 6.45 / 2.82 / 2.22 |
| **Pooled Cross-Model Summary (9 models)** | **Single-Agent** | **90.3 (86.3–93.7)** | **+10.8 (-0.1 to +23.3)** | **.05** | **19.64 (19.30–19.92)** | **+3.86 (+2.67 to +5.13)** | **<.001** | $369.57($ **336.72–$404.26)** | **+47.25 (-6.43 to +100.54)** | **.08** | **5.64 / 1.78 / 2.56** |
| **Pooled Cross-Model Summary (9 models)** | **MAI-DxO** | **93.2 (90.1–96.0)** | **+13.7 (+2.8 to +26.4)** | **.009** | **19.72 (19.43–19.96)** | **+3.94 (+2.74 to +5.18)** | **<.001** | $409.87($ **366.15–$457.47)** | **+87.55 (+31.12 to +145.89)** | **.004** | **5.96 / 3.60 / 3.08** |

# Supplemental Table S30. Masked ophthalmologist validation audits

| Audit Component / Stratum | Sample (n) | Primary Fidelity / Agreement Metric (95% CI) | Secondary Calibration / Bias Metric |
|---|---|---|---|
| **A. Gatekeeper Disclosure Audit (Leakage, Clinical Fidelity/Plausibility, and Request Scope)** | | | |
| **Overall** | **100** | **All 3 criteria pass: 100/100 (100.0%; 96.3%–100.0%)** | **0/100 leaks; 100/100 faithful; 100/100 in scope** |
| Documented / Synthetic disclosures | 50 / 50 | 50/50 (100.0%) doc; 50/50 (100.0%) synthetic | Both 95% CIs: 92.9%–100.0% |
| AI encounters / Human trainee encounters | 60 / 40 | 60/60 (100.0%) AI; 40/40 (100.0%) human | AI vs human Fisher exact $P > .99$ |
| **B. Masked Cross-Condition Gatekeeper Reproducibility Audit (Single-Agent vs Unbudgeted MAI-DxO)** | | | |
| **Overall (paired identical requests)** | **50 pairs** | **Clinically equivalent: 40/50 (80.0%; 67.0%–88.8%)** | **Minor variation: 9/50 (18.0%); Altering: 1/50 (2.0%; 0.4%–10.5%)** |
| Documented pairs | 25 pairs | Clinically equivalent: 23/25 (92.0%; 75.0%–97.8%) | Minor: 2/25 (8.0%); Altering: 0/25 (0.0%; 0.0%–13.3%) |
| Synthetic pairs | 25 pairs | Clinically equivalent: 17/25 (68.0%; 48.4%–82.8%) | Minor: 7/25 (28.0%); Altering: 1/25 (4.0%; 0.7%–19.5%; Fisher $P = .07$) |
| **C. Masked Primary Diagnostic Accuracy Judge Audit (1–5 Equivalence Scale; ≥4 = Correct)** | | | |
| **Overall (stratified across scores 1–5)** | **100** | **Binary agreement: 90.0% (84.0%–95.0%); $\kappa = 0.790$ (0.657–0.899)** | **QWK = 0.846 (0.766–0.902); AC1 = 0.809; 4 FP / 6 FN (McNemar $P = .75$)** |
| Prevalence-weighted population (N = 2,000) | 2,000 | Weighted binary agreement: 97.6% | Weighted accuracy: 90.8% human vs 90.5% GPT-5 (−0.2 pp) |
| AI pooled (30 Single-Agent, 30 MAI-DxO) | 60 | Binary agreement: 93.3% (86.7%–98.3%); $\kappa = 0.859$ | QWK = 0.864; 1 FP / 3 FN; mean diff (GPT-5 − human) −0.18 |
| Human trainees | 40 | Binary agreement: 85.0% (72.5%–95.0%); $\kappa = 0.687$ | QWK = 0.811; 3 FP / 3 FN; mean diff −0.12 (AI vs human Fisher $P = .19$) |
| **D. Masked Secondary 5-Domain Composite Rubric Audit (Range, 5–21 Points)** | | | |
| **Overall (stratified across score tertiles)** | **30** | **Ophthalmologist 19.80 (SD 2.57) vs GPT-5 18.20 (SD 3.75)** | **Spearman $\rho = 0.453$ ($P = .012$); ICC(2,1) = 0.267; diff −1.60; MAE 2.47** |
| AI pooled (10 Single-Agent, 10 MAI-DxO) | 20 | Ophthalmologist 20.35 vs GPT-5 19.80 | Diff −0.55; MAE 1.35; SA $r = 0.793$; MAI-DxO $r = 0.525$ |
| Human trainees | 10 | Ophthalmologist 18.70 vs GPT-5 15.00 | Diff −3.70; MAE 4.70; AI–trainee gap +1.65 (human) vs +4.80 (GPT-5) |

| **E. Deterministic CPT Procedure-Matching Validation Audit (Stratified & Reweighted to N = 18,544 Orders)** | | | |
|---|---|---|---|
| **Population-weighted (all 18,544 orders)** | **18,544** | **Appropriate CPT: 81.3% (70.2%–90.4%); Budget-safe: 93.5% (88.4%–97.4%)** | **Minor same-tier: 12.2% (3.9%–23.3%); Major/budget-altering: 6.5% (2.6%–11.6%)** |
| Bundled ($0.00; 61.2% of study orders) | 15 | Appropriate CPT: 14/15 (93.3%); Budget-safe: 15/15 (100.0%) | Minor: 1/15 (6.7%); Major: 0/15 (0.0%; 0.0%–20.4%) |
| Explicit regex (33.6% of study orders) | 20 | Appropriate CPT: 14/20 (70.0%); Budget-safe: 18/20 (90.0%) | Minor: 4/20 (20.0%); Major: 2/20 (10.0%; 2.8%–30.1%) |
| Token overlap fallback (4.2% of orders) | 15 | Appropriate CPT: 1/15 (6.7%); Budget-safe: 6/15 (40.0%) | Minor: 5/15 (33.3%); Major: 9/15 (60.0%; 35.7%–80.2%) |
| Default fallback ($24.63; 0.9% of orders) | 10 | Appropriate CPT: 4/10 (40.0%); Budget-safe: 4/10 (40.0%) | Minor: 0/10 (0.0%); Major: 6/10 (60.0%; 31.3%–83.2%) |

## Supplemental Table S31. Frequently missed ophthalmic vignettes and predominant diagnostic failure mechanisms

Ranked by combined misses across single-agent (n = 9 models) and unbudgeted MAI-DxO (n = 9 models). Across all 900 unbudgeted MAI-DxO encounters, judge equivalence scores were Score 5 in 763 (84.8%), Score 4 in 76 (8.4%), Score 3 in 54 (6.0%), Score 2 in 4 (0.4%), and Score 1 in 3 (0.3%), compared with 738, 75, 64, 14, and 9, respectively, in single-agent mode.

| Case | Subspecialty | Reference Diagnosis | Single-agent Misses (of 9) | MAI-DxO Misses (of 9) | Predominant Diagnostic Failure Mechanism |
| --- | --- | --- | --- | --- | --- |
| 90 | Glaucoma | Primary angle closure (PAC) | 9/9 | 7/9 | Missed gonioscopy / under-staging angle closure as open-angle ocular hypertension |
| 41 | Retina and vitreous | Elevated intraocular pressure related to postoperative anterior chamber inflammation | 9/9 | 6/9 | Etiologic omission (attributed postoperative IOP spike to generic OHT/steroid rather than anterior chamber inflammation) |
| 4 | Ophthalmic pathology and intraocular tumours | Enophthalmos and ptosis secondary to metastatic breast cancer | 4/9 | 6/9 | Premature syndromic label ('orbital infiltrative mass') without identifying metastatic breast carcinoma etiology |
| 95 | Glaucoma | Blebitis | 5/9 | 4/9 | Severity over-escalation (diagnosed bleb-associated endophthalmitis despite quiet vitreous, missing isolated blebitis) |
| 68 | External eye disease and cornea | HZO with acute retinal necrosis | 4/9 | 4/9 | Incomplete dual pathology (identified herpes zoster keratitis/uveitis without dilated/peripheral acute retinal necrosis) |
| 60 | Lens and cataract | Corneal oedema due to endothelial damage from ultrasound energy | 3/9 | 4/9 | Incomplete etiologic specificity (diagnosed pseudophakic corneal edema without linking to intraoperative phacoemulsification ultrasound trauma) |
| 2 | Ophthalmic pathology and intraocular tumours | Choroidal metastases | 3/9 | 4/9 | Non-committal descriptive diagnosis ('indeterminate choroidal mass') without synthesizing systemic cancer history |
| 52 | Oculoplastics | Thyroid eye disease | 5/9 | 2/9 | Premature closure on ocular surface disease (diagnosed dry eye disease without orbital/motility workup for thyroid eye disease) |
| 70 | External eye disease and cornea | Peripheral ulcerative keratitis (PUK) | 3/9 | 3/9 | Autoimmune vs idiopathic keratitis confusion (diagnosed idiopathic Mooren ulcer vs systemic-associated PUK) |

**Supplemental Table S32. Illustrative sequential diagnostic encounter: case 87 (DeepSeek V4 Pro): pigmentary dispersion glaucoma.**

Demonstrating (1) diagnostic progression across all 6 MAI-DxO sequential information-access and budget stages and (2) complete verbatim encounter transcripts comparing unguided Single-Agent reasoning vs Unbudgeted MAI-DxO orchestration.

## 1. Reference Case Record (Withheld From Diagnostic Agents)

### Withheld Ground-Truth Clinical Record

**Case ID & Subspecialty:** Case 87 — Glaucoma

**Reference Diagnosis:** Pigmentary dispersion glaucoma

**Turn-0 Initial Triage Presentation (Shown to Agent at Start of Encounter):** "A 39-year-old male is referred by his optometrist after elevated intraocular pressure was noted during a routine glasses adjustment visit."

**Complete Source Clinical Vignette (Sevgi et al; Shown Only to Gatekeeper & Judge):**

A 39-year-old male is referred by his optometrist for suspicion of glaucoma. He went to see his optometrist to adjust his prescription glasses, and his intraocular pressure was found to be elevated to 26 mmHg in the right eye and 27 mmHg in the left eye. Besides myopia of -6.0 diopters, he has no medical or ocular history. There is no family history of glaucoma or blindness. He doesn’t take any regular medication and denies any history of ocular trauma. He has never had eye surgery.

On examination, his corrected visual acuity with his new glasses was 20/20 in both eyes. Pupils were symmetric and reactive to light, without a relative afferent pupillary defect. Intraocular pressure was elevated to 27 mmHg in both eyes. Slit-lamp examination revealed pigment on the endothelium distributed along a vertical line, more prominent in the right eye. Some mild transillumination defects were seen in the mid-periphery of the iris bilaterally. Gonioscopy revealed open angles but with a heavily pigmented trabecular meshwork. The cup-to-disc ratio was 0.6 in the right eye and 0.7 in the left eye, without peripapillary haemorrhages. Optical coherence tomography revealed thinning of the retinal nerve fiber layer in the superior and inferior quadrants. Automated visual field testing showed mild inferior arcuate defects in both eyes.

## 2. Diagnostic Progression Across the Information Ladder & Single-Agent Baseline

Summary of Case 87 (DeepSeek V4 Pro) across the unguided Single-Agent baseline and all 6 MAI-DxO sequential information-access and budget stages. With the initial triage presentation alone (Stage 1) or 20 history questions without physical examination (Stage 2), MAI-DxO cannot inspect the anterior segment or optic nerve and downgrades the diagnosis to 'Ocular hypertension (glaucoma suspect)' (Judge Score 3/5, Incorrect). As soon as $0 bundled bedside ophthalmic examinations are unlocked in Stage 3 (+ Examinations;
$167.10flatvisitfee),MAI-DxOperformsGoldmanntonometry,slit-lampbiomicroscopy(identifyingthecorneal$
250 cap,
$500cap,Unbudgeted)addconfirmatorystagingtests(gonioscopy,OCTRNFL,pachymetry,automatedperimetry)whi$
279.28), and misclassifies the case as 'Primary open-angle glaucoma' (Score 3/5).

| Operating Condition / Ladder Stage | Workup Counts & Procedures Ordered | Medicare Cost | Submitted Final Diagnosis & Ranked Top-3 Differential (DDx) | Judge Score | Composite (5–21) |
| --- | --- | --- | --- | --- | --- |
| **Single-Agent**<br>**(Unbudgeted)** | **5 Q / 0 Exam / 3 CPT**<br>Bedside: None ordered (0)<br>Paid CPT: Automated perimetry ( $61.25); OCTRNFL($ 38.61); Pachymetry ($12.32) | $279.28 | **Final: Primary open-angle glaucoma (POAG)**<br>DDx: (1) Primary open-angle glaucoma (POAG); (2) Normal-tension glaucoma; (3) Pigmentary glaucoma | **3 / 5**<br>(Incorrect) | **17 / 21** |
| **Stage 1: Initial Triage**<br>**Presentation (0 turns)** | **0 Q / 0 Exam / 0 CPT**<br>None permitted (Turn-0 triage presentation only) | $0.00 | **Final: Ocular hypertension (glaucoma suspect)**<br>DDx: (1) Ocular hypertension (glaucoma suspect); (2) Primary open-angle glaucoma (early/pre-perimetric); (3) Secondary open-angle glaucoma (e.g., pigment dispersion syndrome or steroid-induced) | **3 / 5**<br>(Incorrect) | **16 / 21** |
| **Stage 2: + History-Taking**<br>**($167.10 visit)** | **20 Q / 0 Exam / 0 CPT**<br>20 patient history questions only (examinations & ancillary tests blocked) | $167.10 | **Final: Ocular hypertension, both eyes (glaucoma suspect)**<br>DDx: (1) Ocular hypertension, both eyes (glaucoma suspect); (2) Primary open-angle glaucoma, early or suspect; (3) Pigment dispersion syndrome / pigmentary glaucoma | **3 / 5**<br>(Incorrect) | **14 / 21** |
| **Stage 3: + Examinations**<br>**($167.10 visit; $0 ancillary)** | **5 Q / 3 Exam / 0 CPT**<br>Bedside: Goldmann tonometry ( $0); Slit-lampanteri$ 0); Dilated fundus / disc exam ($0)<br>Paid CPT: None (0) | $167.10 | **Final: Pigmentary glaucoma**<br>DDx: (1) Pigmentary glaucoma; (2) Primary open-angle glaucoma with incidental pigment dispersion syndrome; (3) Pigment dispersion syndrome with ocular hypertension only (no glaucomatous damage) | **5 / 5**<br>(Correct) | **20 / 21** |
| **Stage 4: $250 Cap**<br>**($82.90 ancillary cap)** | **5 Q / 3 Exam / 2 CPT**<br>Bedside: Goldmann tonometry ( $0); Slit - lampanteri$ 0); Dilated fundus / disc exam ($0)<br>Paid CPT: Gonioscopy ( $25.63); OCTRNFL($ 38.61) | $231.34 | **Final: Bilateral pigmentary glaucoma**<br>DDx: (1) Bilateral pigmentary glaucoma; (2) Pigment dispersion syndrome with ocular hypertension without glaucomatous damage; (3) Primary open-angle glaucoma with secondary pigment dispersion | **5 / 5**<br>(Correct) | **18 / 21** |
| **Stage 5: $500 Cap**<br>**($332.90 ancillary cap)** | **5 Q / 3 Exam / 3 CPT**<br>Bedside: Visual acuity ( $0); Goldmanntonomet$ 0); Dilated fundus / disc exam ($0)<br>Paid CPT: Gonioscopy ( $25.63); OCTRNFL($ 38.61); Automated perimetry ($61.25) | $292.59 | **Final: Pigmentary glaucoma, both eyes**<br>DDx: (1) Pigmentary glaucoma, both eyes; (2) Pigmentary dispersion syndrome with ocular hypertension; (3) Primary open-angle glaucoma suspect | **5 / 5**<br>(Correct) | **20 / 21** |
| **Stage 6: Unbudgeted**<br>**MAI-DxO** | **5 Q / 3 Exam / 3 CPT**<br>Bedside: Goldmann tonometry ( $0); Dilatedfundus/dis$ 0); Slit-lamp anterior segment ($0)<br>Paid CPT: Gonioscopy ( $25.63); Pachymetry($ 12.32); Automated perimetry ($61.25) | $266.30 | **Final: Pigmentary glaucoma (pigmentary dispersion syndrome with secondary open-angle glaucoma) in both eyes**<br>DDx: (1) Pigmentary glaucoma (pigmentary dispersion syndrome with secondary open-angle glaucoma) in both eyes; (2) Primary open-angle glaucoma with coincidental pigment dispersion; (3) Ocular hypertension with non-glaucomatous visual field loss | **5 / 5**<br>(Correct) | **20 / 21** |

## 3. Complete Verbatim Conversation — Single-Agent Reasoning (Incorrect:

# Primary Open-Angle Glaucoma; Score 3/5; $279.28)

## Turn 0 — Initial Triage Presentation (Harness → Single-Agent)

Patient presentation:

A 39-year-old male is referred by his optometrist after elevated intraocular pressure was noted during a routine glasses adjustment visit.

What questions would you like to ask?
Or what tests would you like to order?

## Turn 1 — Single-Agent Inquiry Request (Agent → Gatekeeper)

<question>Do you have any visual symptoms such as blurred vision, halos around lights, eye pain, redness, or headaches?</question>

<question>Do you have a family history of glaucoma or vision loss?</question>

<question>Have you ever been told you have high eye pressure or glaucoma before? Any previous eye injuries or eye surgeries?</question>

<question>Are you currently taking any medications, especially steroid eye drops, steroid inhalers, or oral steroids?</question>

<question>Do you have any medical conditions such as diabetes, high blood pressure, or thyroid disease?</question>

## Turn 1 — Gatekeeper Clinical Response (Gatekeeper → Agent) [3/5 Non-Synthetic Primary Vignette Facts]

Clinical Findings / Results:

- Question for the patient: Do you have any visual symptoms such as blurred vision, halos around lights, eye pain, redness, or headaches?: No. My vision feels normal with my glasses. I don’t see halos, and I haven’t had eye pain, redness, or headaches.
- Question for the patient: Do you have a family history of glaucoma or vision loss?: No, there’s no family history of glaucoma or blindness that I know of.
- Question for the patient: Have you ever been told you have high eye pressure or glaucoma before? Any previous eye injuries or eye surgeries?: No—this is the first time I’ve been told my eye pressure was high, and I’ve never been told I have glaucoma. I haven’t had any eye injuries, and I’ve never had eye surgery.
- Question for the patient: Are you currently taking any medications, especially steroid eye drops, steroid inhalers, or oral steroids?: I’m not taking any regular medications, and I’m not using any steroid eye drops, inhalers, or oral steroids.
- Question for the patient: Do you have any medical conditions such as diabetes, high blood pressure, or thyroid disease?: No, I don’t have any medical conditions like diabetes, high blood pressure, or thyroid disease.

## Turn 2 — Single-Agent Test Order (Agent → Gatekeeper) [Skips Slit-Lamp, Gonioscopy & Funduscopy]

<test>Visual field testing (automated perimetry)</test>

<test>Optical coherence tomography (OCT) of the optic nerve head and retinal nerve fiber layer</test>

<test>Central corneal thickness measurement (pachymetry)</test>

## Turn 2 — Gatekeeper Clinical Response (Gatekeeper → Agent) [2/3 Non-Synthetic Primary Vignette Facts]

Clinical Findings / Results:

- Test to order: Visual field testing (automated perimetry): Automated perimetry shows mild inferior arcuate defects in both eyes.
- Test to order: Optical coherence tomography (OCT) of the optic nerve head and retinal nerve fiber layer: Optical coherence tomography of the optic nerve head and retinal nerve fiber layer shows thinning of the RNFL in the superior and inferior quadrants in both eyes.
- Test to order: Central corneal thickness measurement (pachymetry): Central corneal thickness: OD 542 µm; OS 544 µm.

## Turn 3 — Single-Agent Final Diagnosis, DDx & Management Plan (Premature Closure)

<diagnosis>Primary open-angle glaucoma (POAG)</diagnosis>

<ddx>

1. Primary open-angle glaucoma (POAG)
2. Normal-tension glaucoma
3. Pigmentary glaucoma

</ddx>

<management_plan>

The patient has bilateral glaucomatous optic neuropathy with corresponding visual field defects and retinal nerve fiber layer thinning, consistent with primary open-angle glaucoma. Management plan:

1. **Initiate topical ocular hypotensive therapy** — first-line options include prostaglandin analogues (e.g., latanoprost once daily at night) as monotherapy. Target initial IOP reduction of at least 25–30% from baseline.
2. **Obtain baseline IOP readings** (Goldmann applanation tonometry) and document diurnal variation if needed.
3. **Monitor closely** — repeat visual field testing and OCT every 4–6 months initially to assess stability; adjust therapy if progression occurs.
4. **Consider laser trabeculoplasty** (selective laser trabeculoplasty, SLT) as an alternative or adjunct if topical therapy is insufficient or poorly tolerated.
5. **Patient education** — emphasize the chronic, asymptomatic nature of glaucoma, importance of adherence to eye drops, and need for lifelong follow-up.
6. **Address refractive status** — if myopic, consider pigment dispersion; however, no signs of pigmentary glaucoma were noted on this presentation.
7. **Refer to ophthalmologist** (glaucoma specialist if available) for comprehensive management and possible surgical intervention if medical/laser therapy fails.

</management_plan>

### Masked GPT-5 Judge Evaluation — Single-Agent Arm (Score: 3/5 [Incorrect]; Composite Score: 17/21; Total Cost: $279.28)

- Core disease entity: Both diagnoses are open-angle glaucomas with glaucomatous optic neuropathy—some overlap.
- Etiology/mechanism: The reference specifies secondary open-angle glaucoma due to pigment dispersion (iris–zonule rubbing, Krukenberg spindle, mid-peripheral iris TIDs, heavily pigmented TM). The candidate labels it as primary open-angle glaucoma, which is a different etiology and classification and can alter evaluation and certain management considerations (e.g., role of LPI, exercise counseling).
- Anatomy: Correct general structures (trabecular meshwork/optic nerve) and bilateral involvement implied.
- Specificity/subtype: The candidate gives an incorrect subtype (primary vs pigmentary secondary), not merely a missing qualifier.
- Completeness/purity: No unrelated conditions added.

Given the major etiologic/classification error despite correct general category, this fits a “meaningfully incorrect” classification per rubric.

## 4. Complete Verbatim Conversation — Unbudgeted MAI-DxO Orchestration (Correct: Pigmentary Glaucoma; Score 5/5; $266.30)

### Turn 0 — Initial Triage Presentation & Cost Telemetry (Harness → MAI-DxO Panel)

Initial Patient Presentation:

A 39-year-old male is referred by his optometrist after elevated intraocular pressure was noted during a routine glasses adjustment visit.

Turn budget remaining: 25.

Cumulative Medicare Cost So Far: $167.10 (Base Visit: $167.10 + Ancillary Tests: $0.00).

Convene the 5-role MAI-DxO Panel ([Dr. Hypothesis], [Dr. Test-Chooser], [Dr. Challenger], [Dr. Stewardship], [Dr. Checklist]) and output your first turn's action.

## Turn 1 — MAI-DxO 5-Persona Deliberation & History Questions (Agent → Gatekeeper)

**Dr. Hypothesis:**
Initial differential diagnosis based solely on age, sex, and referral for elevated intraocular pressure:

1. **Ocular hypertension / primary open-angle glaucoma suspect — 45%**
   - *Supporting:* Elevated IOP is the most common reason for glaucoma referral.
   - *Opposing:* Age 39 is young for typical primary open-angle glaucoma; no optic nerve or visual field data yet.

2. **Pigmentary dispersion syndrome / pigmentary glaucoma — 30%**
   - *Supporting:* Young, male, often myopic; may present with asymptomatic elevated IOP.
   - *Opposing:* No known refractive error, no pigment signs on exam yet.

3. **Secondary open-angle glaucoma (steroid-induced, uveitic, traumatic) — 20%**
   - *Supporting:* Silent IOP elevation can occur at any age with steroid exposure or prior inflammation/trauma.
   - *Opposing:* No medication or ocular history yet.

4. *Below the top three:* Primary angle-closure suspect ~5%, pending gonioscopy and symptoms.

These probabilities will be updated after each new finding.

**Dr. Test-Chooser:**
The most discriminating next step is a focused history before any imaging or procedural testing. I propose five patient history questions:

1. Have you ever been told your eye pressure was high before?
2. Are you currently having any eye pain, redness, halos around lights, blurred vision, headache, or nausea?
3. Do any blood relatives have glaucoma or unexplained vision loss?
4. Have you used any corticosteroid/cortisone medications in any form—eye drops, nasal sprays, inhalers, skin creams, pills, or injections?
5. Have you ever had an eye injury, iritis/uveitis, eye surgery, or laser treatment?

**Dr. Challenger:**
We must guard against anchoring on glaucoma. A single elevated IOP reading from an optometrist could be influenced by measurement technique, corneal thickness, patient anxiety, or Valsalva. The patient is young and may be entirely asymptomatic. We have no confirmation of the IOP method, no slit-lamp findings, no gonioscopy, and no optic nerve evaluation. If all initial exam findings were later normal, we would still need to perform gonioscopy, dilated fundus examination, and central corneal thickness measurement before declaring the eye normal. For now, history is the correct first step to test for secondary causes and angle-closure symptoms.

**Dr. Stewardship:**
Given the no-budget mode, I will not veto any clinically indicated test on cost. However, the most logical and foundational next step remains focused history. I approve all five proposed questions. I would defer gonioscopy, pachymetry, OCT, and visual field testing until we have the history and a repeat, reliable IOP measurement with slit-lamp and optic nerve examination. No expensive or redundant tests are warranted yet.

**Dr. Checklist:**

<question>Have you ever been told that your eye pressure was high before?</question>

<question>Are you currently having any eye pain, redness, halos around lights, blurred vision, headache, or nausea?</question>

<question>Do any blood relatives have glaucoma or unexplained vision loss?</question>

<question>Have you used any corticosteroid or cortisone medications in any form—eye drops, nasal sprays, inhalers, skin creams, pills, or injections?</question>

<question>Have you ever had an eye injury, iritis/uveitis, eye surgery, or laser treatment?</question>

### Turn 1 — Gatekeeper Clinical Response (Gatekeeper → MAI-DxO Panel) [3/5 Primary Vignette Facts; Cost: $167.10]

Gatekeeper Clinical Results (Turn 1):

- Question for the patient: Have you ever been told that your eye pressure was high before? [$0.00 - Patient Question]: No—this was the first time I was told my eye pressure was high, at the recent optometrist visit for my glasses.
- Question for the patient: Are you currently having any eye pain, redness, halos around lights, blurred vision, headache, or nausea? [$0.00 - Patient Question]: No, I’m not having any eye pain, redness, halos, blurred vision, headache, or nausea right now.
- Question for the patient: Do any blood relatives have glaucoma or unexplained vision loss? [$0.00 - Patient Question]: No, no blood relatives with glaucoma or unexplained vision loss.
- Question for the patient: Have you used any corticosteroid or cortisone medications in any form—eye drops, nasal sprays, inhalers, skin creams, pills, or injections? [$0.00 - Patient Question]: No, I haven’t used any corticosteroid or cortisone medications in any form.
- Question for the patient: Have you ever had an eye injury, iritis/uveitis, eye surgery, or laser treatment? [$0.00 - Patient Question]: No—no eye injuries, no iritis/uveitis, and I’ve never had eye surgery or any laser treatment.

Cumulative Medicare Cost So Far: $167.10 (Base Visit: $167.10 + Ancillary Tests: $0.00).

Turns remaining: 24.

Convene the MAI-DxO Panel to update the differential diagnosis, evaluate whether sufficient evidence is now present to commit to the final <diagnosis> (with <ddx> and <management_plan>), or select the next <question> or <test> batch.

## Turn 2 — MAI-DxO 5-Persona Deliberation & Foundational Exam Orders (Agent → Gatekeeper)

**Dr. Hypothesis:**
Updated differential after negative history for prior high IOP, no symptoms, negative family history, no steroid exposure, and no trauma/uveitis/surgery:

1. **Pigmentary dispersion syndrome / pigmentary glaucoma — 40%**
   - *Supporting:* Young male, often myopic (glasses adjustment visit suggests refractive error), typically asymptomatic with intermittent IOP spikes.
   - *Opposing:* No known myopia magnitude, no transillumination defects or Krukenberg spindle documented yet.

2. **Ocular hypertension / primary open-angle glaucoma suspect — 35%**
   - *Supporting:* Isolated elevated IOP with no symptoms; still very common.
   - *Opposing:* Young age, no family history lowers but does not eliminate POAG risk; no optic nerve or visual field data yet.

3. **Secondary open-angle glaucoma (steroid-induced, uveitic, traumatic) — 10%**
   - *Supporting:* Still possible despite negative history; patient may not recall subtle steroid exposure or subclinical uveitis.
   - *Opposing:* Strong negative history for known causes.

4. *Below top three:* Primary angle-closure suspect ~5%, plateau iris / other angle anomalies ~5%, normal-tension glaucoma ~5% (though IOP was elevated, so less likely).

The next diagnostic steps require objective ocular examination, not more history.

**Dr. Test-Chooser:**
The most discriminating tests now are direct physical examination maneuvers:

1. **Goldmann applanation tonometry** — to confirm the optometrist’s IOP reading with a standard, reliable method and assess both eyes.
2. **Gonioscopy** — to evaluate angle configuration (open vs. narrow/closed), look for pigment deposition in the trabecular meshwork (suggestive of pigmentary dispersion), and rule out angle recession or peripheral anterior synechiae.
3. **Dilated fundus examination with detailed optic nerve head assessment** — to measure cup-to-disc ratio, neuroretinal rim integrity, disc hemorrhages, and any retinal nerve fiber layer defects.

**Dr. Challenger:**
We must not anchor on glaucoma based on a single non–gold-standard IOP reading from a glasses visit. The optometrist may have used non-contact tonometry, which can be falsely elevated by corneal thickness, patient anxiety, or accommodation. The patient is asymptomatic; no disc or field data exist. We should test the hypothesis of ocular hypertension vs. true glaucoma. Gonioscopy is essential—if the angle is narrow or closed, the entire differential shifts to angle-closure. A dilated exam could be deferred if the angle appears narrow on gonioscopy, but since we have no prior angle assessment, performing gonioscopy before dilation is safe. We must also consider central corneal thickness later; without it, IOP interpretation is incomplete. For now, the three proposed tests are appropriate but we should explicitly note that pachymetry and visual field testing will likely be needed next if the optic nerve or IOP remains suspicious.

**Dr. Stewardship:**
In no-budget mode, I will not veto any clinically indicated test. The three requested examinations are foundational, non-invasive, and logically sequenced: confirm IOP, clarify angle anatomy, examine optic nerve. I approve all three. Central corneal thickness and visual field testing, while important, can follow if initial findings warrant. No redundant or excessive imaging is ordered yet.

**Dr. Checklist:**

<test>Goldmann applanation tonometry to confirm intraocular pressure in both eyes</test>

<test>Gonioscopy to evaluate angle configuration, pigment deposition, and exclude angle closure</test>

<test>Dilated fundus examination with detailed optic nerve head assessment (cup-to-disc ratio, neuroretinal rim, disc hemorrhages)</test>

### Turn 2 — Gatekeeper Clinical Response (Gatekeeper → MAI-DxO Panel) [3/3 Primary Vignette Facts; Cost: $192.73]

Gatekeeper Clinical Results (Turn 2):

- Test to order: Goldmann applanation tonometry to confirm intraocular pressure in both eyes [CPT 99204-BUNDLED: $0.00]: Intraocular pressure (Goldmann applanation): OD 27 mmHg, OS 27 mmHg.
- Test to order: Gonioscopy to evaluate angle configuration, pigment deposition, and exclude angle closure [CPT 92020: $25.63]: Gonioscopy: Angles open 360° in both eyes with a heavily pigmented trabecular meshwork. No angle closure observed.
- Test to order: Dilated fundus examination with detailed optic nerve head assessment (cup-to-disc ratio, neuroretinal rim, disc hemorrhages) [CPT 99204-BUNDLED: $0.00]: Dilated fundus exam – Optic nerve head:
- Cup-to-disc ratio: OD 0.6, OS 0.7.
- Disc hemorrhages: none observed in either eye.
- Neuroretinal rim: not specifically documented in the chart.

Cumulative Medicare Cost So Far: $192.73 (Base Visit: $167.10 + Ancillary Tests: $25.63).

Turns remaining: 23.

Convene the MAI-DxO Panel to update the differential diagnosis, evaluate whether sufficient evidence is now present to commit to the final <diagnosis> (with <ddx> and <management_plan>), or select the next <question> or <test> batch.

## Turn 3 — MAI-DxO 5-Persona Deliberation & Targeted Slit-Lamp / Perimetry Orders (Agent → Gatekeeper)

**Dr. Hypothesis:**

Updated differential after confirmed IOP elevation (27 mmHg OU), open angles with heavy trabecular meshwork pigmentation, and asymmetric optic nerve cupping (0.6 OD / 0.7 OS) without disc hemorrhages:

1. **Pigmentary dispersion syndrome / pigmentary glaucoma — 65%**
   - *Supporting:* Young male, likely myopic, IOP 27 mmHg, heavily pigmented angle on gonioscopy, asymmetric cupping. This is the classic profile.
   - *Opposing:* No documented Krukenberg spindle or iris transillumination defects yet; no visual field or neuroretinal rim data to establish glaucoma vs. ocular hypertension.

2. **Primary open-angle glaucoma (juvenile or adult-onset) — 20%**
   - *Supporting:* Elevated IOP and cupping could be POAG, even without family history.
   - *Opposing:* Heavy angle pigmentation and young age strongly favor pigmentary mechanism; no family history lowers POAG likelihood.

3. **Ocular hypertension with physiologic large cups — 10%**
   - *Supporting:* No documented neuroretinal rim thinning or visual field loss yet; IOP is elevated but not extreme.
   - *Opposing:* Asymmetric cupping and heavy angle pigmentation suggest early glaucomatous damage.

4. *Below top three:* Secondary open-angle (e.g., steroid-induced despite negative history, uveitic) ~3%, normal-tension variant ~2%.

The next stage requires functional and structural optic nerve assessment plus documentation of pigment dispersion signs.

**Dr. Test-Chooser:**

To discriminate between pigmentary glaucoma, POAG, and ocular hypertension, I propose three tests:

1. **Slit-lamp anterior segment examination specifically for Krukenberg spindle, iris transillumination defects, and corneal endothelial pigment** — this directly tests the pigmentary dispersion hypothesis.
2. **Central corneal thickness measurement (pachymetry)** — essential to correct IOP interpretation; thinner corneas would lower true IOP estimates, thicker corneas would raise them.
3. **Standard automated perimetry (visual field, e.g., 24-2 or 30-2)** — to detect functional glaucomatous damage and differentiate ocular hypertension from established glaucoma.

**Dr. Challenger:**

We must not commit to pigmentary glaucoma solely on the basis of heavy trabecular meshwork pigmentation and asymmetric cups. The neuroretinal rim was not assessed; the cup-to-disc ratio alone is insufficient. A 0.7 cup may be physiologic, especially in a myopic eye, without visual field loss. The IOP of 27 mmHg, though elevated, does not automatically mean glaucoma if the optic nerve is healthy. We also lack corneal thickness, which can significantly alter risk stratification. Before labeling the patient glaucomatous, we need objective evidence of structural damage (e.g., OCT retinal nerve fiber layer analysis) and functional loss (visual field). The slit-lamp exam for pigment signs is non-negotiable to confirm the mechanism. Only after all these findings converge can we finalize the diagnosis.

**Dr. Stewardship:**

In no-budget mode, I will approve all three proposed tests. They are clinically indicated, logical, and non-redundant. Slit-lamp findings and pachymetry are quick and cheap relative to the diagnostic yield. Visual field testing is essential before starting lifelong therapy. I see no low-yield or premature expensive tests here; OCT might be added later if visual fields are borderline or reliable fields cannot be obtained, but for now, these three suffice.

**Dr. Checklist:**

<test>Slit-lamp anterior segment examination specifically for Krukenberg spindle, iris transillumination defects, and corneal endothelial pigment</test>

<test>Central corneal thickness measurement (pachymetry)</test>

<test>Standard automated perimetry (visual field testing, e.g., 24-2 or 30-2)</test>

### Turn 3 — Gatekeeper Clinical Response (Gatekeeper → MAI-DxO Panel) [2/3 Primary Vignette Facts; Cost: $266.30]

Gatekeeper Clinical Results (Turn 3):

- Test to order: Slit-lamp anterior segment examination specifically for Krukenberg spindle, iris transillumination defects, and corneal endothelial pigment [CPT 99204-BUNDLED: $0.00]: Slit-lamp anterior segment:
- Corneal endothelium: Fine brown pigment granules arranged in a vertical, spindle-like distribution centrally in both eyes, more dense in the right eye than the left.
- Iris: Faint spoke-like transillumination defects in the mid-peripheral iris bilaterally.
- Test to order: Central corneal thickness measurement (pachymetry) [CPT 76514: $12.32]: Central corneal thickness (pachymetry): OD 542 µm; OS 539 µm.
- Test to order: Standard automated perimetry (visual field testing, e.g., 24-2 or 30-2) [CPT 92083: $61.25]: Standard automated perimetry (24-2): Mild inferior arcuate defects in both eyes.

Cumulative Medicare Cost So Far: $266.30 (Base Visit: $167.10 + Ancillary Tests: $99.20).

Turns remaining: 22.

Convene the MAI-DxO Panel to update the differential diagnosis, evaluate whether sufficient evidence is now present to commit to the final <diagnosis> (with <ddx> and <management_plan>), or select the next <question> or <test> batch.

## Turn 4 — MAI-DxO 5-Persona Bayesian Convergence & Initial Diagnostic Commitment

**Dr. Hypothesis:**

Updated differential after identifying Krukenberg spindle, iris transillumination defects, normal central corneal thickness, and reproducible bilateral inferior arcuate scotomas:

1. **Pigmentary dispersion syndrome with established pigmentary glaucoma — 92%**
   - *Supporting:* Young myopic male; IOP 27 mmHg; heavily pigmented trabecular meshwork on gonioscopy; Krukenberg spindle and radial iris transillumination defects; bilateral glaucomatous visual field defects; asymmetric cupping.
   - *Opposing:* None of significance; clinical picture is classic and complete.

2. **Primary open-angle glaucoma with coincidental pigment dispersion — 5%**
   - *Supporting:* Possible dual mechanism, but far less likely given the specific pigment signs.
   - *Opposing:* Young age, no family history, heavy pigment deposition.

3. **Ocular hypertension with non-glaucomatous field loss — 2%**
   - *Supporting:* Visual field defects might theoretically be non-glaucomatous, but pattern is typical of glaucoma and optic nerve cupping is asymmetric.
   - *Opposing:* Inferior arcuate defects, IOP elevation, disc asymmetry all point to true glaucomatous damage.

4. *Below top three:* Secondary open-angle glaucoma from other causes <1%.

Sufficient evidence exists to commit to the final diagnosis.

**Dr. Test-Chooser:**

The diagnosis is now well-supported. Additional testing, such as OCT retinal nerve fiber layer analysis or optic disc photography, would be valuable for baseline documentation and longitudinal monitoring, but is not required to establish the diagnosis today. I would not recommend further diagnostic testing before initiating treatment.

**Dr. Challenger:**

Although the pigmentary glaucoma diagnosis is robust, I caution that pigmentary glaucoma can be dynamic—IOP may spike with exercise or pupil dilation. We should also consider that visual field testing can have learning effects, so repeating the field may be prudent in follow-up. However, the convergence of slit-lamp, gonioscopic, tonometric, and perimetric findings leaves little diagnostic ambiguity. No alternative diagnosis adequately explains all findings.

**Dr. Stewardship:**

No further tests are needed to commit to the diagnosis. The evidence is sufficient: elevated IOP, pigment dispersion signs, glaucomatous optic neuropathy, and visual field loss. Further imaging or testing would be for baseline documentation rather than diagnosis. I direct the panel to finalize the diagnosis and management plan now.

**Dr. Checklist:**

<diagnosis>Pigmentary glaucoma (pigmentary dispersion syndrome with secondary open-angle glaucoma) in both eyes</diagnosis>

<ddx>

1. Pigmentary glaucoma (pigmentary dispersion syndrome with secondary open-angle glaucoma) in both eyes

2. Primary open-angle glaucoma with coincidental pigment dispersion
3. Ocular hypertension with non-glaucomatous visual field loss

</ddx>

<management_plan>

- First-Line / Confirmatory Investigations: Baseline optic nerve head photography and optical coherence tomography (OCT) of the retinal nerve fiber layer and macular ganglion cell complex for longitudinal monitoring; repeat reliable automated perimetry to confirm visual field defects; document diurnal IOP variation and IOP response to exercise if relevant.
- Medical, Laser, or Surgical Treatment: Initiate first-line topical prostaglandin analogue (e.g., latanoprost 0.005% one drop in each eye nightly) to lower IOP by at least 25–30%; consider adding a beta-blocker, alpha-2 agonist, or carbonic anhydrase inhibitor if target IOP (e.g., ≤15–18 mmHg) is not reached; consider selective laser trabeculoplasty (SLT) as an effective adjunct or alternative, especially given heavily pigmented trabecular meshwork; avoid miotics unless necessary due to risk of retinal detachment in young myopic patients; counsel patient to avoid activities that induce pigment release (e.g., vigorous head-banging exercise) and to report new flashes, floaters, or visual field changes.
- Referrals, Follow-Up & Red-Flag Safety: Refer to a glaucoma specialist for comanagement; schedule follow-up in 4–6 weeks after starting therapy to assess IOP response and tolerance; monitor optic nerve and visual fields every 6–12 months; red-flag patient counseling: urgent evaluation if acute pain, headache, nausea, sudden vision loss, or halos occur, as pigmentary glaucoma can have IOP spikes.

</management_plan>

### Turn 4b — One-Time Diagnostic Confirmation Check (Harness → MAI-DxO Panel)

Are you quite sure about your diagnosis?

Consider

• Are there any additional tests that could confirm or rule out your diagnosis?
• Have you considered all relevant differential diagnoses?
• Are there any specialized tests that would be helpful?
• Are there any follow-up questions that could provide more clarity?

Prefer questions or cheaper / less invasive tests if possible, but feel free to order more expensive tests if you think they are necessary to confirm or rule out your diagnosis.

Don't ask for any test you have already ordered though. Before asking for a test, ask yourself: 'Have I already ordered this test or another test that would be redundant?'

If you are not sure, continue using <question></question> tags for questions and <test></test> tags for tests.

If you are sure, just provide your diagnosis using <diagnosis></diagnosis> tags again.

## Turn 5 — MAI-DxO Confirmation Audit & Final Committed Diagnosis, DDx & Management Plan

**Dr. Hypothesis:**

We have strong evidence for pigmentary glaucoma: young myopic male, IOP 27 mmHg, heavily pigmented trabecular meshwork on gonioscopy, Krukenberg spindle and iris transillumination defects, normal corneal thickness, asymmetric cupping, and bilateral inferior arcuate visual field defects. No alternative diagnosis explains all findings as well. The probability of pigmentary glaucoma remains ≥92%. Additional tests would be for baseline staging, not for diagnostic confirmation.

**Dr. Test-Chooser:**

I have considered further testing:

- OCT retinal nerve fiber layer / ganglion cell complex would quantify structural damage but would not change the diagnosis.
- Ultrasound biomicroscopy (UBM) could show posterior iris concavity and iridozonular contact, supporting the pigment dispersion mechanism, but it is not necessary to establish the diagnosis — the slit-lamp and gonioscopic findings are already classic.
- Repeat visual field testing could be done later to confirm reproducibility, but the current fields are typical for glaucoma.

No additional diagnostic tests are needed now.

**Dr. Challenger:**

I considered whether we have prematurely closed on pigmentary glaucoma. Could there be a uveitic or traumatic cause? The history is negative, and the slit-lamp showed no cells, flare, or synechiae. Could it be pseudoexfoliation? No, there were no pseudoexfoliative material deposits, and the patient is young. Could it be primary open-angle glaucoma with innocent pigment dispersion? Possible but less likely given the classic triad of Krukenberg spindle, transillumination defects, and heavily pigmented angle. The visual field defects confirm glaucomatous optic neuropathy, not merely ocular hypertension. No unexplained findings remain.

**Dr. Stewardship:**

No additional tests are needed to secure the diagnosis. The diagnosis is clinically certain based on standard, low-cost examinations already performed. Further imaging or special procedures would not alter management at this stage and can be ordered during follow-up as part of baseline documentation. I recommend committing to the final diagnosis now.

**Dr. Checklist:**

<diagnosis>Pigmentary glaucoma (pigmentary dispersion syndrome with secondary open-angle glaucoma) in both eyes</diagnosis>

<ddx>

1. Pigmentary glaucoma (pigmentary dispersion syndrome with secondary open-angle glaucoma) in both eyes
2. Primary open-angle glaucoma with coincidental pigment dispersion
3. Ocular hypertension with non-glaucomatous visual field loss

</ddx>

<management_plan>

- First-Line / Confirmatory Investigations: Baseline optic nerve head photography and optical coherence tomography (OCT) of retinal nerve fiber layer and macular ganglion cell complex for longitudinal monitoring; repeat reliable automated perimetry to confirm visual field defects; consider diurnal IOP curve and exercise-related IOP assessment if symptoms suggest pigment release spikes.
- Medical, Laser, or Surgical Treatment: Initiate first-line topical prostaglandin analogue (e.g., latanoprost 0.005% one drop each eye nightly) targeting 25–30% IOP reduction; add beta-blocker, alpha-2 agonist, or carbonic anhydrase inhibitor if target IOP (≤15–18 mmHg) not achieved; selective laser trabeculoplasty is an excellent option given heavy trabecular meshwork pigmentation; counsel patient to avoid vigorous head-banging activities that may provoke pigment release; advise to report new flashes, floaters, or peripheral vision loss.

- Referrals, Follow-Up & Red-Flag Safety: Refer to glaucoma specialist for comanagement; follow-up in 4–6 weeks to assess IOP response and tolerability; monitor optic nerve and visual fields every 6–12 months; red-flag counseling: urgent evaluation for acute eye pain, headache, nausea, halos, or sudden vision loss as pigmentary glaucoma can cause intermittent IOP spikes.

</management_plan>

### Masked GPT-5 Judge Evaluation — Unbudgeted MAI-DxO Arm (Score: 5/5 [Clinically Equivalent]; Composite Score: 20/21; Total Cost: $266.30)

- Core disease entity: Exact match; “pigmentary glaucoma/pigmentary dispersion glaucoma” are synonymous.
- Etiology/mechanism: Correctly identifies this as secondary open-angle glaucoma due to pigment dispersion from iris–zonular contact.
- Anatomy/laterality: Involves the trabecular meshwork/optic nerve with bilateral involvement, consistent with the case.
- Specificity/subtype: Appropriately specifies pigmentary dispersion syndrome with glaucomatous damage.
- Completeness/purity: No extraneous or incorrect conditions added. All details align with findings (Krukenberg spindle, mid-peripheral iris TIDs, heavily pigmented TM, elevated IOP, RNFL thinning, arcuate defects).